\documentclass[10pt,twocolumn,letterpaper]{article}

\usepackage{cvpr}

\usepackage{tabularx}
\usepackage{booktabs}
\usepackage{array}
\usepackage{multirow}

\usepackage{booktabs}
\usepackage{float}
\usepackage{tikz}
\usepackage[most]{tcolorbox}
\usetikzlibrary{positioning, arrows.meta, calc, backgrounds, fit, shapes.geometric}
\usepackage{chngcntr} 
\usepackage{adjustbox}
\usepackage{xcolor}
\usepackage{colortbl}
\definecolor{best}{RGB}{170,35,35}

\definecolor{scriptblue}{RGB}{78,121,167}
\definecolor{videoteal}{RGB}{77,144,133}

\definecolor{taskonebg}{RGB}{230,217,239}
\definecolor{taskonenode}{RGB}{189,168,211}
\definecolor{taskoneborder}{RGB}{117,100,160}

\definecolor{tasktwobg}{RGB}{243,217,198}
\definecolor{tasktwonode}{RGB}{232,181,143}
\definecolor{tasktwoborder}{RGB}{198,135,92}

\definecolor{outputgold}{RGB}{230,202,124}
\definecolor{outputborder}{RGB}{180,141,50}

\definecolor{rejectrose}{RGB}{227,182,186}
\definecolor{rejectborder}{RGB}{183,111,120}

\definecolor{neutralgray}{RGB}{217,222,227}
\definecolor{slate}{RGB}{85,85,85}

\definecolor{fullbetter}{RGB}{105,105,105}

\newcommand{\ybox}{\tcbox[on line, arc=2mm, colback=green!60!black, colframe=green!60!black, before upper=\strut, top=1pt, bottom=1pt]{\textcolor{white}{\textbf{\small Y}}}}
\newcommand{\nbox}{\tcbox[on line, arc=2mm, colback=gray!60, colframe=gray!60, before upper=\strut, top=1pt, bottom=1pt]{\textcolor{white}{\textbf{\small N}}}}
\definecolor{sluggreen}{RGB}{227, 244, 229}
\definecolor{textgreen}{RGB}{58, 148, 74}
\definecolor{slugblue}{RGB}{221, 238, 254}
\definecolor{textblue}{RGB}{68, 114, 196}
\definecolor{bordergray}{RGB}{210, 210, 210}

\newcommand{\slugline}[2]{
    \begin{tcolorbox}[
        enhanced,
        colback=#1,
        colframe=#1,
        arc=1mm,
        boxrule=0mm,
        left=6pt, right=6pt, top=5pt, bottom=5pt,
        width=\linewidth, 
        nobeforeafter
    ]
        {\fontfamily{pcr}\selectfont #2}
    \end{tcolorbox}%
}

\newcommand{\datasetname}{{\tt SbS}}
\newcommand{\datasetnamelong}{{\tt Scene-by-Scene}}

\newcommand{\crossline}[1]{%
  \begin{tikzpicture}[x=\linewidth, y=1cm, baseline]
    \draw[line width=0.5pt] (0,0) -- (1,0);
    \foreach \s in {#1} {%
      \pgfmathsetmacro{\p}{(\s-0.5)/4}
      \draw[line width=0.5pt] (\p,0.12) -- ++(-0.015,-0.24);
      \draw[line width=0.5pt] (\p,-0.12) -- ++(-0.015,0.24);
    }%
  \end{tikzpicture}%
}

\usepackage{graphicx}
\usepackage{xcolor}

\newlength{\shotheight}
\newlength{\shotgap}
\newlength{\shotwidth}
\newcommand{\cutmark}{%
  \hspace{0.5\shotgap}%
  \makebox[0pt][c]{%
    \textcolor{red!85!black}{%
      \rule[-0.15\shotheight]{2pt}{1.3\shotheight}%
    }%
  }%
  \hspace{0.5\shotgap}%
}

\newcommand{\nocut}{%
  \hspace{\shotgap}%
}

\newcommand{\paneltitle}[1]{%
  \par\vspace{3pt}%
  \noindent{\small\textbf{#1}}%
  \par
}

\usepackage{amsmath,amssymb}   
\usepackage{tikz}
\usetikzlibrary{positioning,calc,arrows.meta,backgrounds,fit,shapes.misc}
 
\definecolor{visC}{HTML}{4A63E7}   \definecolor{visF}{HTML}{E9ECFD}
\definecolor{audC}{HTML}{1C9C8C}   \definecolor{audF}{HTML}{E1F4F1}
\definecolor{fusC}{HTML}{E58A1F}   \definecolor{fusF}{HTML}{FDF0DF}
\definecolor{neuC}{HTML}{6B7280}   \definecolor{neuF}{HTML}{F3F4F6}
\definecolor{earC}{HTML}{7C4DCC}   \definecolor{earF}{HTML}{F6F2FD}
\definecolor{latC}{HTML}{2F74B5}   \definecolor{latF}{HTML}{EFF5FB}
\definecolor{figtxt}{HTML}{1F2937}
 
\tikzset{
  >={Stealth[length=5pt,width=4pt]},
  every node/.style={text=figtxt, font=\small\sffamily},
  box/.style={draw=#1!80!black, fill=#1!12, rounded corners=3pt, line width=0.7pt,
              align=center, minimum height=9mm, inner sep=3pt},
  vis/.style={box=visC, fill=visF, draw=visC},
  aud/.style={box=audC, fill=audF, draw=audC},
  fus/.style={box=fusC, fill=fusF, draw=fusC},
  neu/.style={box=neuC, fill=neuF, draw=neuC},
  vline/.style={draw=visC, line width=0.9pt, ->},
  aline/.style={draw=audC, line width=0.9pt, ->},
  nline/.style={draw=neuC!90!black, line width=0.9pt, ->},
  dline/.style={draw=neuC, line width=0.9pt, dashed, ->},
  dot/.style={circle, fill=#1, inner sep=0pt, minimum size=4pt},
  panel/.style={draw=#1, dashed, line width=0.8pt, rounded corners=6pt, fill=#1!4,
                inner sep=8pt},
  pill/.style={fill=#1, text=white, rounded corners=6pt, font=\sffamily\small\bfseries,
               inner xsep=7pt, inner ysep=3pt},
  sub/.style={font=\sffamily\footnotesize, text=figtxt!75},
}
 
\newcommand{\figSnow}[2]{
  \begin{scope}[shift={#1}, line width=0.75pt, line cap=round]
    \foreach \a in {0,60,...,300}{
      \draw[#2] (0,0) -- (\a:0.17);
      \draw[#2] (\a:0.10) -- ++(\a+40:0.06);
      \draw[#2] (\a:0.10) -- ++(\a-40:0.06);
    }
  \end{scope}}
\newcommand{\figFilm}[3]{%
  \begin{scope}[shift={#1}]
    \fill[figtxt!85] (0,0) rectangle (#2*0.42+0.06,0.52);
    \foreach \i [count=\k from 0] in {#3}{
      \fill[\i] (0.06+\k*0.42,0.10) rectangle ++(0.36,0.32);
    }
    \pgfmathtruncatemacro{\nh}{2*#2}\foreach \x in {0,...,\nh}{
      \fill[white] (0.06+\x*0.21,0.025) rectangle ++(0.09,0.045);
      \fill[white] (0.06+\x*0.21,0.45) rectangle ++(0.09,0.045);
    }
  \end{scope}}
\newcommand{\figWave}[2]{%
  \begin{scope}[shift={#1}, xscale=0.7, yscale=0.85, draw=#2, line width=0.7pt, line cap=round]
    \foreach \x/\h in {0/0.04,0.07/0.10,0.14/0.06,0.21/0.16,0.28/0.09,0.35/0.20,
                       0.42/0.12,0.49/0.07,0.56/0.15,0.63/0.05,0.70/0.11,0.77/0.04}
      \draw (\x,-\h) -- (\x,\h);
  \end{scope}}
\newcommand{\figFlame}[2]{%
  \begin{scope}[shift={#1}]
    \fill[#2] (0,-0.15) .. controls (-0.15,-0.15) and (-0.17,0.0) .. (-0.07,0.12)
      .. controls (-0.05,0.05) and (-0.02,0.05) .. (0,0.19)
      .. controls (0.05,0.08) and (0.15,0.03) .. (0.12,-0.05)
      .. controls (0.10,-0.13) and (0.05,-0.15) .. (0,-0.15);
    \fill[white] (0,-0.11) .. controls (-0.06,-0.11) and (-0.07,-0.03) .. (-0.02,0.03)
      .. controls (0,0) and (0.03,0) .. (0.03,0.05)
      .. controls (0.07,0) and (0.06,-0.11) .. (0,-0.11);
  \end{scope}}
\newcommand{\icoSnow}[1]{\tikz[baseline=-0.6ex]{\figSnow{(0,0)}{#1}}}
\newcommand{\icoFlame}[1]{\tikz[baseline=-0.6ex]{\figFlame{(0,0)}{#1}}}
\newcommand{\figTokens}[4]{%
  \foreach \i in {1,...,#4}
    \draw[fill=#2, draw=#3, line width=0.6pt, rounded corners=1pt]
      ($#1+(\i*0.24-0.24,0)$) rectangle ++(0.2,0.26);}

\usepackage{listings}
\usepackage{multicol}
\usepackage{enumitem}

\definecolor{sysblue}{HTML}{0072B2}    
\definecolor{userorange}{HTML}{E69F00} 
\definecolor{exgrey}{HTML}{555555}

\tcbset{
  promptbox/.style={enhanced, breakable=false, boxrule=0.6pt, arc=2pt,
    left=5pt, right=5pt, top=4pt, bottom=4pt, fonttitle=\bfseries\footnotesize,
    fontupper=\scriptsize},
}
\lstdefinestyle{promptex}{basicstyle=\ttfamily\tiny, breaklines=true, breakindent=6pt,
  columns=fullflexible, keepspaces=true, aboveskip=1pt, belowskip=1pt,
  literate={—}{{---}}1}

\definecolor{cvprblue}{rgb}{0.21,0.49,0.74}
\usepackage[pagebackref,breaklinks,colorlinks,allcolors=cvprblue]{hyperref}

\def\confName{CVPR}
\def\confYear{2027}

\title{Scene by Scene: A Dataset and \\ Novel Multimodal Models for Movie Scene Segmentation}

\author{Manshika Charvi Bissessur\\
University of Oxford\\
{\tt\small manshika@robots.ox.ac.uk}
\and
Mangal Prakash\\
Ellison Institute of Technology\\
{\tt\small mangal.prakash@eit.org}
\and
Cheng Zhang\\
Ellison Institute of Technology\\
{\tt\small cheng.zhang@eit.org}
\and
Andrew Zisserman\\
University of Oxford\\
{\tt\small az@robots.ox.ac.uk}
}

\begin{document}
\maketitle

\begin{abstract}
Scene segmentation, the task of partitioning a movie into coherent narrative units, is an important step in film analysis and benefits various downstream tasks. However, existing datasets for training and evaluating scene segmentation are limited in scale and often contain noisy annotations that favour local visual changes over narrative coherence, providing misleading signals for assessing research progress.

In this paper we make four
contributions on scene segmentation: first, we propose an automated
language-based scene segmentation pipeline that uses LLMs to segment
scripts into scenes based on slug lines. Second, we use this pipeline
to curate a large scale dataset, \datasetnamelong\ (\datasetname), consisting of 460 full-length films with scene segmentations covering a diverse set of
genres. We also provide the script to video alignment for this
dataset, and a subset of the test partition that is
independently annotated by three
humans and is used to assess
the  \datasetname\ quality. Third, we show that, in contrast to previous findings,
non-speech audio can be used to improve the quality of scene
segmentation models
by exploiting acoustic cues that help capture continuity across
visually distinct shots.
We show that state-of-the-art scene segmentation
performance is obtained across six models by training on \datasetname\, and also
by augmenting the model architectures to ingest audio. Finally, we show that
downstream applications, including long-form video understanding, have improved performance 
for models trained on \datasetname. Dataset annotations and models will be publicly released. Project page: \url{https://manshikabissessur.github.io/Scene-by-Scene/}

\end{abstract}
    
\section{Introduction}
\label{sec:intro}

\begin{figure*}[t]
\centering

\noindent
\includegraphics[width=\shotwidth,height=\shotheight,trim=5 5 5 5,clip]{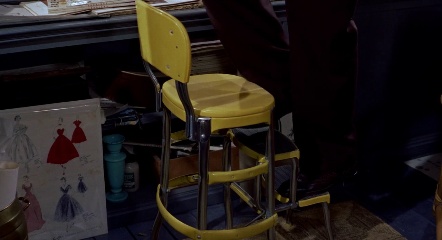}\nocut
\includegraphics[width=\shotwidth,height=\shotheight,trim=5 5 5 5,clip]{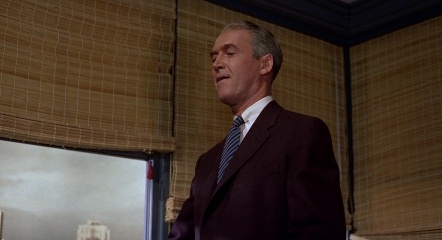}\nocut
\includegraphics[width=\shotwidth,height=\shotheight,trim=5 5 5 5,clip]{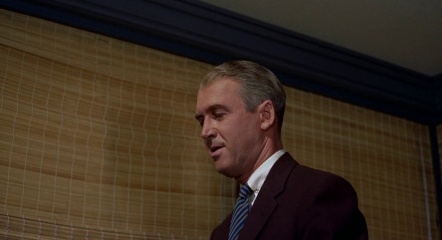}\nocut
\includegraphics[width=\shotwidth,height=\shotheight,trim=5 5 5 5,clip]{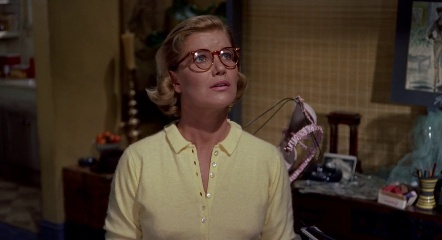}\nocut
\includegraphics[width=\shotwidth,height=\shotheight,trim=5 5 5 5,clip]{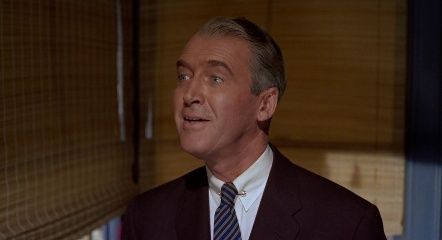}\cutmark
\includegraphics[width=\shotwidth,height=\shotheight,trim=5 5 5 5,clip]{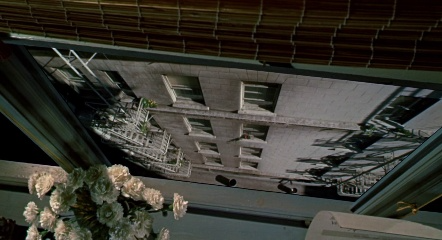}\cutmark
\includegraphics[width=\shotwidth,height=\shotheight,trim=5 5 5 5,clip]{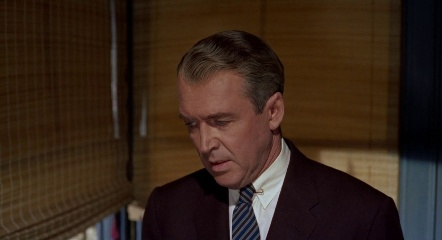}\nocut
\includegraphics[width=\shotwidth,height=\shotheight,trim=5 5 5 5,clip]{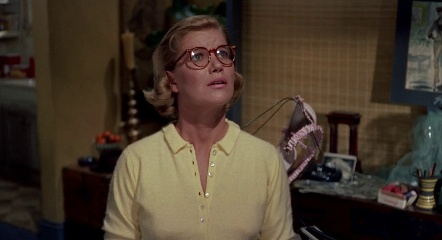}

\paneltitle{(a) A single scene is incorrectly split into three scenes due to limited temporal context.}

\vspace{8pt}

\noindent
\includegraphics[width=\shotwidth,height=\shotheight,trim=5 5 5 5,clip]{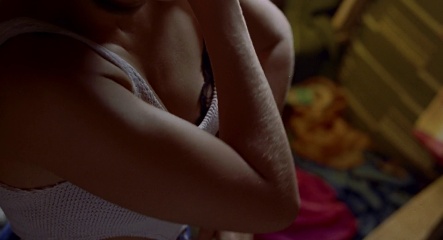}\nocut
\includegraphics[width=\shotwidth,height=\shotheight,trim=5 5 5 5,clip]{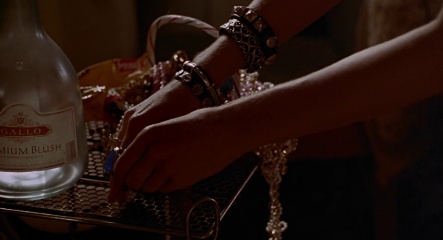}\cutmark
\includegraphics[width=\shotwidth,height=\shotheight,trim=5 5 5 5,clip]{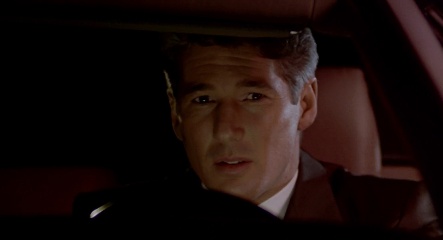}\cutmark
\includegraphics[width=\shotwidth,height=\shotheight,trim=5 5 5 5,clip]{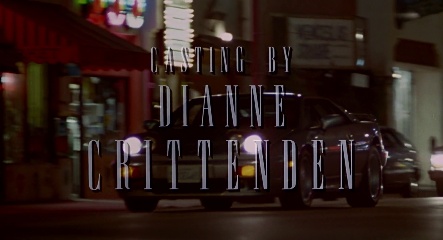}\nocut
\includegraphics[width=\shotwidth,height=\shotheight,trim=5 5 5 5,clip]{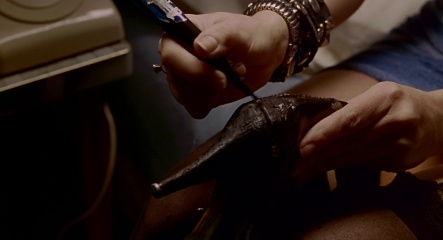}\nocut
\includegraphics[width=\shotwidth,height=\shotheight,trim=5 5 5 5,clip]{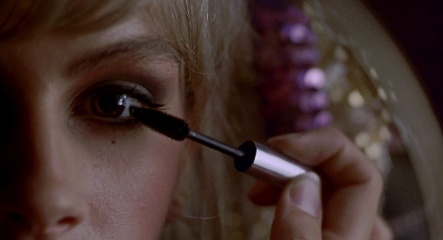}\cutmark
\includegraphics[width=\shotwidth,height=\shotheight,trim=5 5 5 5,clip]{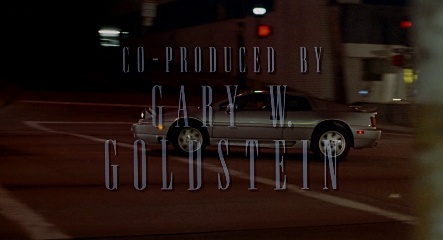}\cutmark
\includegraphics[width=\shotwidth,height=\shotheight,trim=5 5 5 5,clip]{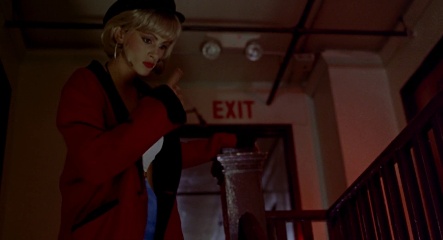}%

\paneltitle{(b) Intercuts between two characters
within the same introductory montage scene are incorrectly
annotated as scene boundaries.}



\caption{
\textbf{Examples of problematic scene-boundary annotations
in MovieNet-SSeg.}
Each row is a single scene, and each image represents a shot, arranged in temporal order from left to right. Red vertical lines indicate
annotated scene boundaries between adjacent shots.
Examples are drawn from
\textbf{(a)} \textit{Vertigo},and
\textbf{(b)} \textit{Pretty Woman}.
}
\label{fig:dataset_analysis}

\end{figure*}

Despite rapid advances in foundation models, understanding movies and other long-form
videos remains a significant challenge~\cite{wu2024longvideobench, Zhou_2025_CVPR}. Films contain story arcs, where the repercussions of events unfold over long temporal horizons, requiring models to reason
about narrative structure.  Scenes decompose films into coherent narrative units, forming a higher level of abstraction than shots in the film hierarchy. For film scholars, scenes support the analysis and visualisation
of narrative structure, revealing patterns in storytelling, character
interaction, and thematic
development~\cite{cutting2018temporal,storyribbons}; for video
understanding models, they enable the retrieval of relevant narrative
segments and reasoning over extended temporal
contexts~\cite{chen2023movies2scenesusingmoviemetadata,wang2024videollamb,yin2026hierarchicallongvideounderstanding}.


So what is a scene? 
Traditionally, a scene in theatre is defined by
a single location, continuous time, and a fixed set of
characters~\citep{polking1992writing}. However, this definition is too restrictive for cinema where
there may be cross-cutting between parallel actions, among other forms of montage. We adopt the definition
from Bordwell and Thompson ``Film Art: An Introduction''~\cite{alma991027748666607026} that {\em a scene is a segment of a narrative film
that takes place in one time and space, or that uses cross-cutting to
show two or more simultaneous actions}. For example, a phone call intercut between two different apartments comprises one
scene despite containing two locations, because the action is continuous and
simultaneous. Other definitions such as from Robert McKee's ``Story''~\cite{mckee}, define a scene by {\em what it does}, not just where it happens, e.g.\ as ``an action through conflict in more or less continuous time and space that turns the value-charged condition of a character's life'' so stressing its contribution as a unit to the narrative. Previous definitions used in 
computer vision papers also stress this {\em semantic} aspect, but have been looser, such as ``a series of consecutive shots that are semantically related, typically sharing location, characters, and an ongoing event'' (Rao et al.~\citep{rao2020localtoglobalapproachmultimodalmovie}). 

Even one of the most widely used movie scene segmentation benchmarks, MovieNet-SSeg~\cite{huang2020movie}, suffers  from serious problems in the
{\em consistency} of scene segmentation annotations.  It frequently places scene boundaries at location transitions despite continued narrative coherence, violating the
cross-cutting inclusion in the scene definition. This behaviour occurs
in establishing shots, intercut sequences, montages, and brief visual
deviations, leading to significant over-segmentation. Indeed,
approximately 40\% of annotated boundaries occur within one shot of
another boundary, indicating a substantial number of very short scene
segments. This is possibly a consequence of how the dataset was
annotated, since annotators determine scene transitions between adjacent
shots using very limited surrounding visual
context~\citep{huang2020movie}. This results in
annotations that favour visual discontinuities over narrative coherence -- see \Cref{fig:dataset_analysis}.
We provide a detailed analysis and qualitative examples in the Supplementary.

This lack of consistent training and test annotations has a knock on effect on models trained on the datasets.
BaSSL~\cite{mun2022boundary} exhibits
over-segmentation similar to the annotations, with over two-thirds of its false
positives occurring adjacent to another false positive (around local visual
transitions), and  similarly around one-third of SceneVLM~\cite{chen2026seeingscenemattersrevealing}'s false negatives
occur immediately after another ground-truth boundary (splitting coherent narrative sequences). In the latter case, predictions that
preserve narrative continuity are penalised by the
benchmark.

{\em Progress on scene segmentation is limited in the absence of high quality data and improved scene segmentation models.} To this end we curate a new, large scale, movie dataset with high quality scene annotations
(according to the precise definition above), called \datasetnamelong\ (\datasetname\ for short). We achieve this by first using an LLM to segment the movie script into scenes. This is an ideal task for an LLM as it is (i) a reasoning task (on narrative structure), and (ii) only requires text (so is efficient). We then also use an LLM to align the script to the video of the movie. The novelty here is that we  eschew the standard dynamic programming solution to alignment~\cite{oliveira2026storymoviedatasetsemanticalignment,huang2020movie}
and instead build on the LLM's ability to align dialogue between the script and movie as well as its ability for video captioning where there is no dialogue.  
We show that  multiple existing scene segmentation models   trained on \datasetname, exhibit far greater consistency on an evaluation set annotated independently by three human annotators,
than training the same models on MovieNet-SSeg.

We further improve scene segmentation models with the introduction of audio as an input modality.
Audio contains
information relevant to narrative boundaries: dialogue provides
semantic context, while music, ambience, and sound effects can signal
transitions or continuity in dramatic situation.
Previous studies report conflicting results on the effectiveness of audio
for movie scene segmentation~\cite{netflix,sadoughi2023megamultimodalalignmentaggregation}. 
We show that introducing audio at the right point in  models indeed brings an improvement.

In summary, we make the following contributions:

\begin{itemize}

    \item We introduce a fully automatic annotation pipeline combining LLM-based narrative reasoning over screenplays with multimodal script--video alignment to identify and localise scene boundaries without manual labelling.

    \item We use this pipeline to construct, a dataset of 460 full-length films, \datasetnamelong,
alongside a reference set of 24 films independently annotated by three human annotators. 

\item We demonstrate improved agreement with human judgements, segmentation performance, and downstream video understanding over six established scene segmentation models when trained on
\datasetname. We also demonstrated  cross-domain generalisation to other datasets MovieChat-SSeg ~\cite{cho2026video},
LVU ~\cite{lvu2021} and LVBench ~\cite{wang2024lvbench}.

    \item We establish the complementary value of audio for movie scene segmentation, demonstrating consistent improvements in average precision across six established models under both MovieNet-SSeg and \datasetname\  supervision, with larger gains under \datasetname.

\end{itemize}

Overall, this work highlights two complementary factors in
narrative scene segmentation: the importance of high-quality
narrative-oriented supervision, and the value of acoustic cues for
capturing continuity across visually distinct shots. 

\section{Related Work}

\paragraph{Film grammar.} 
Films are organised hierarchically into frames, shots, scenes, and acts, and are assembled according to editing convention, referred to as film grammar ~\citep{arijon,alma991027748666607026}. Quantitative film analysis has measured shot structures at scale: average shot length vary systematically with genre and production era~\citep{bordwell,cutting2016,cutting2018temporal}. Scene-level structure remains largely unmeasured; the most detailed study of scene durations relies on only 24 manually annotated films~\citep{cutting2018temporal}. Computer vision work has exploited these structural cues for genre classification~\citep{rasheed}, and camera movement recognition~\citep{rao2020unifiedframeworkshottype}, and video editing prediction~\citep{pardo2021learning,ArgawDawitMureja2022TAoV}.

\paragraph{Scene segmentation datasets.}
MovieNet-SSeg~\citep{huang2020movie} pioneered large-scale movie scene segmentation with manually annotated boundaries for full-length films. However, its annotation process provided limited temporal context for boundary decisions. BBC Planet Earth~\citep{bbcplabetearth} covers long-form documentary footage but contains only 11 videos. MovieChat-SSeg~\citep{cho2026video} spans movies, TV shows, and documentaries with multiple annotators per video, but its videos are short (7.4 minutes on average) and its reported inter-annotator agreement is only 38\%~\citep{cho2026video}. Existing scene segmentation benchmarks remain limited in scale, video duration, or annotation consistency (Table~\ref{tab:dataset_comparison}). 
\begin{table}[t]
    \centering
   \caption{
\textbf{Comparison of scene segmentation datasets.}
We report domain, total duration, number of clips, and distinct source videos.
M: movies; D: documentaries; TV: TV shows.
}
    \label{tab:dataset_comparison}
    \resizebox{\columnwidth}{!}{
    \begin{tabular}{lcccc}
        \toprule
        Dataset & Domain & \shortstack{Total Dur.\\(h)}
        & \# Clips & \shortstack{\# Source\\Videos} \\
        \midrule
        MovieNet-SSeg~\cite{huang2020movie}
            & M & 661 & 318 & 318 \\
        BBC Planet Earth~\cite{bbcplabetearth}
            & D & 9 & 11 & 11 \\
        MovieChat-SSeg~\cite{cho2026video}
            & M/D/TV & 124 & 1,000 & 143 \\
        \datasetname\
            & M & 899 & 460 & 460 \\
        \bottomrule
    \end{tabular}
    }
\end{table}

 \paragraph{Scene segmentation methods.} Early scene segmentation methods clustered shots using low-level visual descriptors~\citep{Baraldi2015ShotAS}. The introduction of MovieNet-SSeg enabled supervised approaches with learned representations and sequential modelling (LGSS~\citep{rao2020localtoglobalapproachmultimodalmovie}). Subsequent work advanced shot representations through contrastive (ShotCoL~\citep{SHOTCol}) and boundary-aware (BaSSL~\citep{mun2022boundary}) self-supervision, longer-range temporal modelling (TranS4mer~\citep{islam2023efficient}), and fusion of visual representations (MEGA~\citep{sadoughi2023megamultimodalalignmentaggregation}). SceneVLM~\citep{berman2026scenevlmmultimodalvideoscene} extends beyond visual features by incorporating subtitles and character information, but omits acoustic cues such as music, ambience, and vocal delivery. Evidence for audio remains mixed: Netflix~\cite{netflix} reports improvements on proprietary datasets, whereas \citet{sadoughi2023megamultimodalalignmentaggregation} report degraded performance when incorporating audio into existing models on MovieNet-SSeg. Thus, the potential of audio for scene segmentation remains underexplored.

\section{Scene-by-Scene Dataset}
\label{dataset}

\begin{figure}[t]
    \centering

    \includegraphics[width=0.59\columnwidth]
    {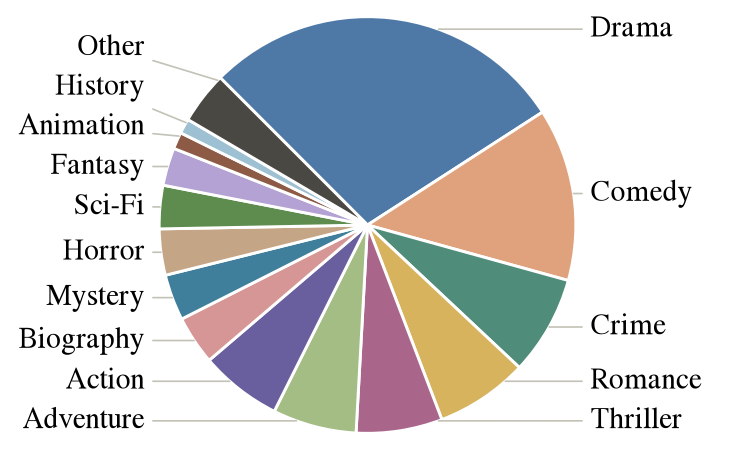}\hfill
    \includegraphics[width=0.4\columnwidth]
    {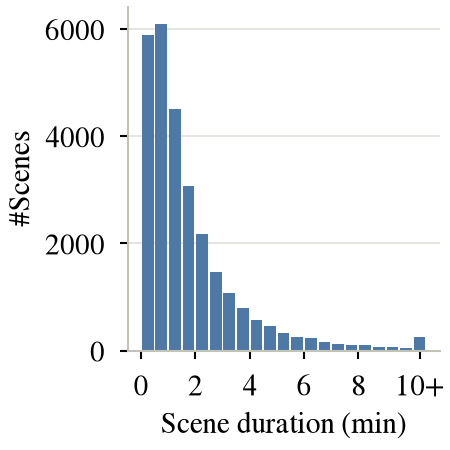}

    \vspace{0.5em}

    \includegraphics[width=0.4\columnwidth]
    {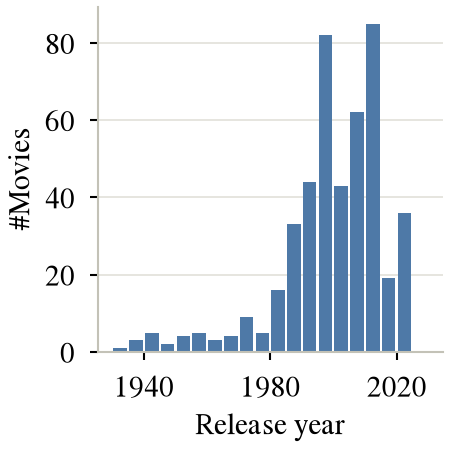}\hfill
    \includegraphics[width=0.4\columnwidth]
    {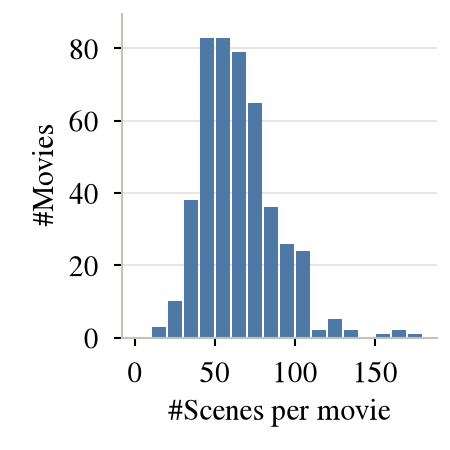}

    \caption{
        \textbf{The Scene-by-Scene dataset:}
        Distributions of movie genres, scene durations,
        release years, and scenes per movie.
    }
    \label{fig:dataset_statistics}
\end{figure}

We present a new high quality dataset which is a significant improvement with respect to its alignment with human judgment and scene definition. \datasetname\ comprises 460 films, containing approximately 625K shots, 30K scenes, and 900 hours of video (\Cref{tab:dataset_stats}). It is divided into 335 training, 50 validation, and 75 test films. For a subset of 24 test films, we additionally provide three independent human annotations, and a reconciled annotation that resolves disagreements among annotators. These annotations serve as a reference for evaluating annotation quality and scene segmentation performance. The films span release years from 1932 to 2024, and cover 21 IMDb genres (\Cref{fig:dataset_analysis}).

\begin{table}[ht]
\centering
\caption{{\bf Statistics of training, validation, and test sets of \datasetname.}
Test-Human denotes the 24-film test subset with scene
boundaries reconciled from three independent human annotations.}
\label{tab:dataset_stats}

\resizebox{\columnwidth}{!}{
\begin{tabular}{lrrrr}
\toprule
Split & Films & Duration (h) & Shots & Scenes \\
\midrule
Train      & 335 & 652.0 & 463,202 & 21,469 \\
Val        & 50  & 97.9  & 59,111  & 3,204  \\
Test       & 75  & 148.4 & 100,210 & 4,851  \\
Test-Human & 24  & 53.5  & 36,319  & 1,497  \\
\bottomrule
\end{tabular}
}
\end{table}

\subsection{Scene-by-Scene automated curation}
\label{sec:endscene_curation}

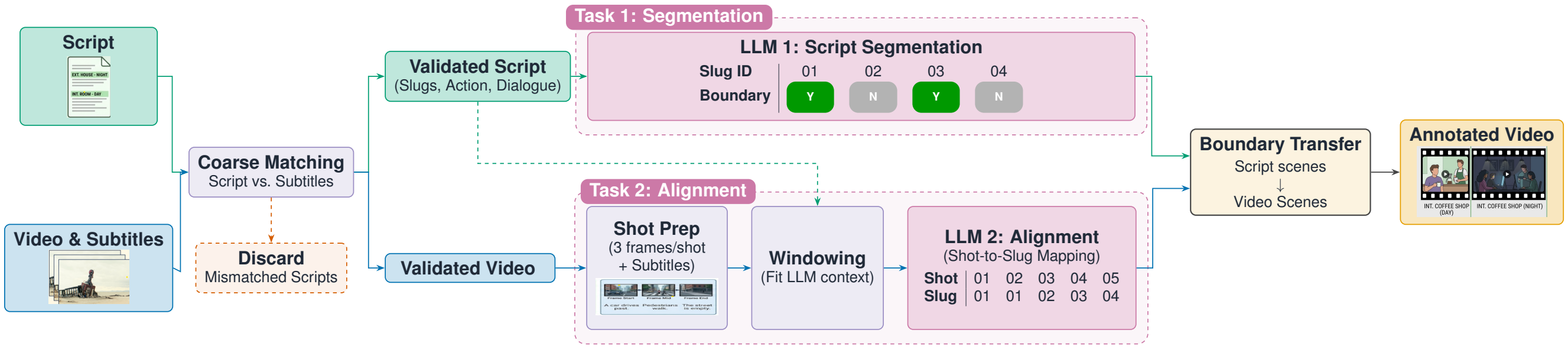
\begin{figure*}[t]
\centering

\definecolor{scriptC}{HTML}{009E73}
\definecolor{videoC}{HTML}{0072B2}
\definecolor{llmC}{HTML}{CC79A7}
\definecolor{rejectC}{HTML}{D55E00}
\definecolor{accentC}{HTML}{E69F00}
\definecolor{procC}{HTML}{9B8EC4}
\definecolor{inkC}{HTML}{444444}

\newcommand{\ttl}[1]{{\Large\bfseries #1}}
\newcommand{\subfont}{\large}
\newcommand{\tablefont}{\large}

\resizebox{\textwidth}{!}{%
\begin{tikzpicture}[
    >=Stealth,
    base/.style={
        rectangle,
        rounded corners=1.5mm,
        thick,
        align=center,
        inner xsep=7pt,
        inner ysep=6pt,
        font=\sffamily\subfont
    },
    scriptnode/.style={
        base, draw=scriptC, fill=scriptC!25
    },
    videonode/.style={
        base, draw=videoC, fill=videoC!20
    },
    processnode/.style={
        base, draw=procC, fill=procC!18
    },
    llmnode/.style={
        base, draw=llmC, fill=llmC!30
    },
    discardnode/.style={
        base, draw=rejectC,
        fill=rejectC!8, dashed
    },
    finalnode/.style={
        base, draw=accentC, fill=accentC!25
    },
    transfernode/.style={
        base, draw=inkC, fill=accentC!12,
        line width=1pt
    },
    arrow/.style={->, thick, draw=inkC},
    scriptarrow/.style={->, thick, draw=scriptC},
    videoarrow/.style={->, thick, draw=videoC},
    dashedarrow/.style={
        ->, thick, dashed, draw=inkC
    },
    group/.style={
        rectangle,
        rounded corners=3mm,
        draw=llmC,
        fill=llmC!7,
        thick,
        dashed,
        inner xsep=9pt,
        inner ysep=11pt
    },
    badge/.style={
        rectangle,
        rounded corners=2mm,
        fill=llmC,
        text=white,
        font=\sffamily\Large\bfseries,
        inner xsep=7pt,
        inner ysep=3pt
    }
]

\def\R{2.65cm}
\def\gap{0.85cm}

\node[scriptnode, minimum width=3.8cm]
    (scriptin) at (0,\R) {
    \ttl{Script}\\[2pt]
    \includegraphics[
        height=1.7cm,
        keepaspectratio
    ]{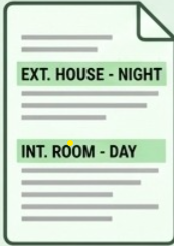}
};

\node[videonode, minimum width=3.8cm]
    (videoin) at (0,-\R) {
    \ttl{Video \& Subtitles}\\[2pt]
    \includegraphics[
        width=3cm,
        height=1.5cm,
        keepaspectratio
    ]{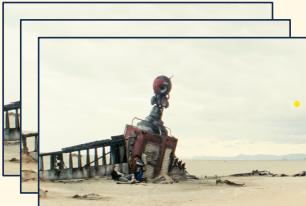}
};

\node[processnode, anchor=west]
    (lcs1) at
    ($(scriptin.east |- 0,0)+(\gap,0)$) {
    \ttl{Coarse Matching}\\
    Script vs.\ Subtitles
};

\node[discardnode]
    (discard) at
    (lcs1.center |- videoin.center) {
    \ttl{Discard}\\
    Mismatched Scripts
};

\node[
    scriptnode,
    anchor=west,
    minimum width=4.7cm
] (val_script) at
    ($(lcs1.east |- 0,\R)+(\gap,0)$) {
    \ttl{Validated Script}\\
    (Slugs, Action, Dialogue)
};

\node[
    videonode,
    anchor=west,
    minimum width=4.7cm
] (val_video) at
    ($(lcs1.east |- 0,-\R)+(\gap,0)$) {
    \ttl{Validated Video}
};

\node[
    processnode,
    anchor=west,
    minimum height=3.4cm
] (prep) at
    ($(val_video.east)+(\gap,0)$) {
    \ttl{Shot Prep}\\
    (3 frames/shot\\
    + Subtitles)\\[3pt]
    \includegraphics[
        width=3.4cm,
        height=1.0cm
    ]{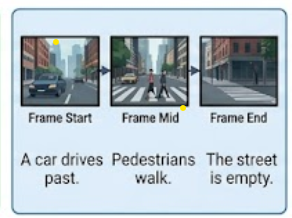}
};

\node[
    processnode,
    anchor=west,
    minimum height=3.4cm
] (windowing) at
    ($(prep.east)+(0.65cm,0)$) {
    \ttl{Windowing}\\
    (Fit LLM context)
};

\node[
    llmnode,
    anchor=west,
    minimum height=3.4cm
] (task2_merged) at
    ($(windowing.east)+(0.65cm,0)$) {
    \ttl{LLM 2: Alignment}\\
    (Shot-to-Slug Mapping)\\[4pt]
    {\tablefont
    \begin{tabular}{l|ccccc}
    \textbf{Shot}
        & 01 & 02 & 03 & 04 & 05 \\
    \textbf{Slug}
        & 01 & 01 & 02 & 03 & 04
    \end{tabular}}
};

\begin{scope}[on background layer]
    \node[
        group,
        fit=(prep) (windowing) (task2_merged)
    ] (bg_align) {};
\end{scope}

\node[badge] at
    ([xshift=2.6cm]bg_align.north west) {
    Task 2: Alignment
};

\path let
    \p1 = ($(bg_align.east)-(bg_align.west)$)
in
    node[
        llmnode,
        minimum width=\x1-20pt-1.2pt
    ] (task1_merged)
    at (bg_align.center |- val_script.center) {
        \ttl{LLM 1: Script Segmentation}\\[4pt]
        {\tablefont
        \begin{tabular}{l|cccc}
        \textbf{Slug ID}
            & 01 & 02 & 03 & 04 \\
        \textbf{Boundary}
            & \ybox & \nbox & \ybox & \nbox
        \end{tabular}}
    };

\begin{scope}[on background layer]
    \node[group, fit=(task1_merged)]
        (bg_seg) {};
\end{scope}

\node[badge] at
    ([xshift=2.6cm]bg_seg.north west) {
    Task 1: Segmentation
};


\node[
    transfernode,
    anchor=west,
    minimum width=4.5cm,
    minimum height=2.2cm
] (transfer) at
    ($(bg_align.east |- 0,0)+(1.15cm,0)$) {

\ttl{Boundary Transfer}\\[3pt]
Script scenes\\
$\downarrow$\\
Video Scenes

};

\node[
    finalnode,
    anchor=west
] (final) at
    ($(transfer.east)+(0.8cm,0)$) {
    \ttl{Annotated Video}\\[3pt]
    \includegraphics[
        width=3.6cm,
        height=2.2cm,
        keepaspectratio
    ]{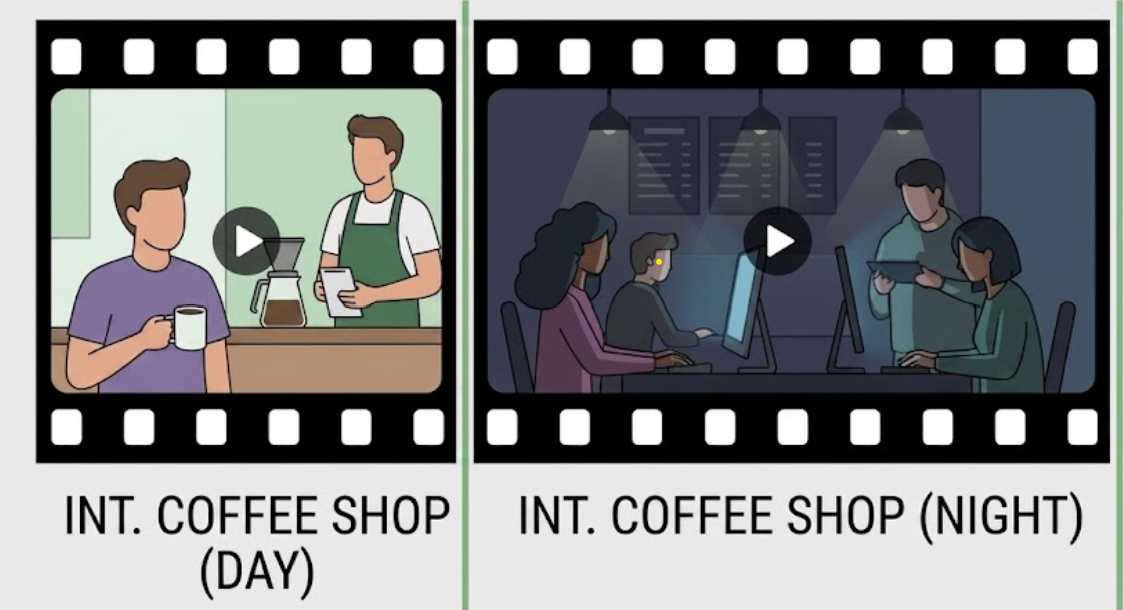}
};


\draw[scriptarrow]
    (scriptin.east) -- +(0.4,0)
    |- (lcs1.west);

\draw[videoarrow]
    (videoin.east) -- +(0.2,-0.1)
    |- (lcs1.west);

\draw[
    dashedarrow,
    draw=rejectC
] (lcs1.south) -- (discard.north);

\draw[scriptarrow]
    (lcs1.east) -- +(0.4,0)
    |- (val_script.west);

\draw[videoarrow]
    (lcs1.east) -- +(0.4,0)
    |- (val_video.west);

\draw[scriptarrow]
    (val_script.east)
    -- (task1_merged.west);

\draw[videoarrow]
    (val_video.east) -- (prep.west);

\draw[videoarrow]
    (prep.east) -- (windowing.west);

\draw[videoarrow]
    (windowing.east) -- (task2_merged.west);

\coordinate (midY) at
    ($(bg_seg.south)!0.5!(bg_align.north)$);

\draw[
    dashedarrow,
    draw=scriptC
]
    (val_script.south)
    |- (midY -| windowing.north)
    -- (windowing.north);


\draw[
    ->,
    thick,
    draw=scriptC
]
    (task1_merged.east)
    -- +(0.45cm,0)
    |- ([yshift=0.45cm]transfer.west);

\draw[
    ->,
    thick,
    draw=videoC
]
    (task2_merged.east)
    -- +(0.45cm,0)
    |- ([yshift=-0.45cm]transfer.west);

\draw[arrow]
    (transfer.east) -- (final.west);

\end{tikzpicture}%
}

\caption{
\textbf{Overview of the \datasetname\ annotation pipeline.}
Our fully automatic pipeline generates shot-level scene
annotations from screenplay structure, avoiding direct
boundary detection across thousands of video shots.
After filtering mismatched script--video pairs,
we perform two LLM-based tasks:
\textbf{(1) Script segmentation} identifies narrative
scene boundaries between screenplay units;
\textbf{(2) Script--video alignment} maps video shots
to screenplay units using dialogue and visual evidence.
}

\label{fig:pipeline}
\end{figure*}
We introduce a fully automatic annotation pipeline that identifies scene boundaries through LLM-based narrative reasoning over screenplays and localises them in video through multimodal script--video alignment. Although we use the pipeline to curate \datasetname, it is general and can annotate any film dataset for which screenplays are available.

We formulate scene segmentation as shot-level boundary prediction.
Given the sequence of shots $V = (s_1, \ldots, s_T)$ of a film, we assign
a binary label $y_t \in \{0,1\}$ to each shot, where $y_t = 1$ indicates
that a scene ends at shot $s_t$.

\paragraph{From shots to slug lines.}
Films contain thousands of
shots and visual transitions that do not necessarily
correspond to narrative boundaries. Screenplays offer a complementary view of the same
narrative. A screenplay is divided into units, each introduced by a
\emph{slug line} (\eg \textsc{int.\ police station -- night}) and followed by its action and dialogue. Slug
lines typically mark a change of location or time. While not every slug-line
transition is a scene boundary, slug lines
form a much sparser set of candidate boundaries than shot transitions, and
each comes with rich textual context for reasoning about narrative
continuity. Scene segmentation therefore reduces to two tasks (\Cref{fig:pipeline}):
\begin{enumerate}[label=(\roman*), nosep]
    \item \textbf{Script segmentation:} identify scene
    boundaries between screenplay units using textual evidence alone.
    \item \textbf{Script--video alignment:} align each video shot
    with a screenplay unit, thereby transferring script-level
    scenes to the film.
\end{enumerate}

To ensure reliable transfer of scene boundaries from screenplays to films, we exclude script--video pairs with substantial narrative discrepancies due to production revisions. We assess correspondence by matching subtitle sentences to screenplay dialogue using multiset Jaccard similarity, retaining only order-consistent matches. Pairs are kept if these matches cover at least 25\% of subtitle words. 

\paragraph{Scene segmentation from scripts.}
GPT-5.5 \cite{singh2026openaigpt5card} receives a screenplay with numbered slug lines and predicts whether each slug-line unit begins a new narrative scene. The default rule marks changes in location, time, or immediate dramatic situation as scene boundaries. However, this can over-segment narratively continuous sequences, such as montages, intercuts, and action sequences spanning multiple locations. To account for these cases, the model first classifies each unit by structure, then applies category-specific continuity rules. Each unit is assigned one of six structural categories, in priority order: \emph{Montage} (brief events compressed across time or space), \emph{Intercut} (alternating threads of a connected dramatic situation), \emph{Action} (fights, chases, and other physical sequences), \emph{Dialogue} (conversation-driven units), \emph{Transition} (flashbacks or dreams), or \emph{Narrative} (default).

\begin{figure*}[t]
\centering

\def\imgdir{image/marigold_montage_keyframes/marigold_montage_keyframes}

\definecolor{slugcol}{RGB}{33,102,172}       
\definecolor{categorycol}{RGB}{20,125,85}    
\definecolor{justcol}{RGB}{155,90,20}        
\definecolor{boundarycol}{RGB}{200,30,30}    

\newlength{\fw}
\setlength{\fw}{\dimexpr\textwidth/7\relax}

\newcommand{\slugtext}[2]{%
  \textcolor{slugcol}{\textbf{#1.}~\textbf{\textsc{#2}}}}

\newcommand{\catmontage}{%
  \textcolor{categorycol}{\textbf{Montage:}}}

\newcommand{\catdialogue}{%
  \textcolor{categorycol}{\textbf{Dialogue:}}}

\newcommand{\justification}[1]{%
  \textcolor{justcol}{\emph{#1}}}

\newcommand{\newscene}{%
  \textcolor{boundarycol}{\textbf{New scene.}}~}

\begin{tikzpicture}[
  x=\fw,
  above text/.style={
    anchor=south west,
    inner sep=0,
    align=left,
    font=\scriptsize
  },
  below text/.style={
    anchor=north west,
    inner sep=0,
    align=left,
    font=\scriptsize
  }
]


  \node[
    inner sep=0,
    draw=categorycol,
    line width=1pt
  ] (f1) at (1-0.5,0)
  {
    \includegraphics[
      width=0.96\fw
    ]{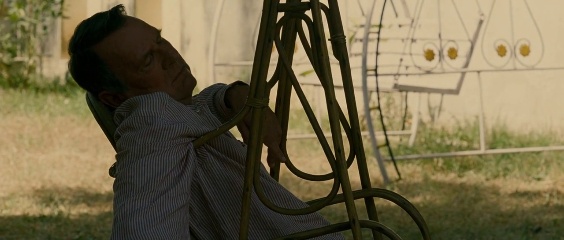}
  };

  \node[
    anchor=north west,
    fill=black,
    text=white,
    inner sep=1.5pt,
    font=\tiny\bfseries
  ] at (f1.north west) {1};
  \node[
    inner sep=0,
    draw=categorycol,
    line width=1pt
  ] (f2) at (2-0.5,0)
  {
    \includegraphics[
      width=0.96\fw
    ]{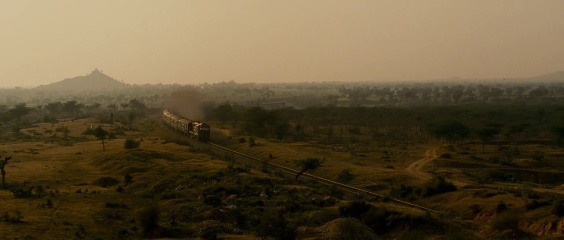}
  };

  \node[
    anchor=north west,
    fill=black,
    text=white,
    inner sep=1.5pt,
    font=\tiny\bfseries
  ] at (f2.north west) {2};
  \node[
    inner sep=0,
    draw=categorycol,
    line width=1pt
  ] (f3) at (3-0.5,0)
  {
    \includegraphics[
      width=0.96\fw
    ]{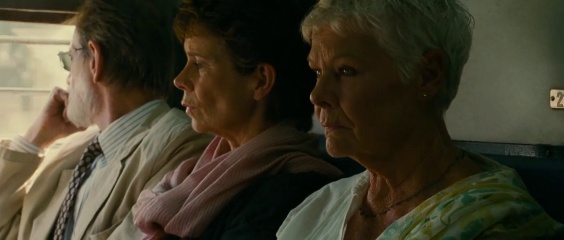}
  };

  \node[
    anchor=north west,
    fill=black,
    text=white,
    inner sep=1.5pt,
    font=\tiny\bfseries
  ] at (f3.north west) {3};
  \node[
    inner sep=0,
    draw=categorycol,
    line width=1pt
  ] (f4) at (4-0.5,0)
  {
    \includegraphics[
      width=0.96\fw
    ]{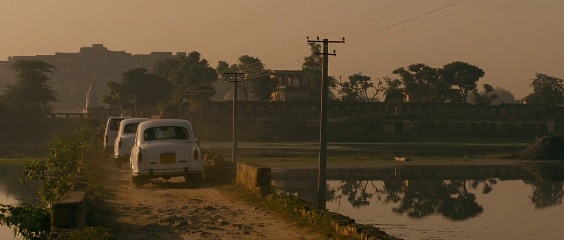}
  };

  \node[
    anchor=north west,
    fill=black,
    text=white,
    inner sep=1.5pt,
    font=\tiny\bfseries
  ] at (f4.north west) {4};
  \node[
    inner sep=0,
    draw=categorycol,
    line width=1pt
  ] (f5) at (5-0.5,0)
  {
    \includegraphics[
      width=0.96\fw
    ]{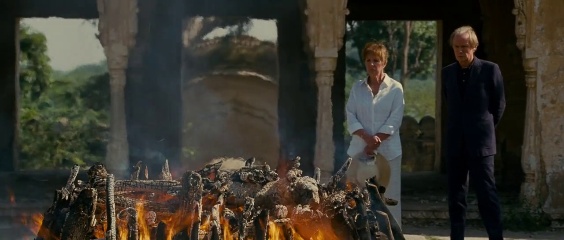}
  };

  \node[
    anchor=north west,
    fill=black,
    text=white,
    inner sep=1.5pt,
    font=\tiny\bfseries
  ] at (f5.north west) {5};
  \node[
    inner sep=0,
    draw=categorycol,
    line width=1pt
  ] (f6) at (6-0.5,0)
  {
    \includegraphics[
      width=0.96\fw
    ]{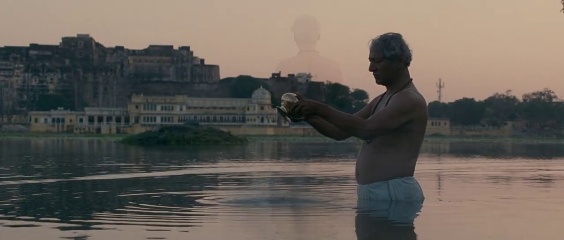}
  };

  \node[
    anchor=north west,
    fill=black,
    text=white,
    inner sep=1.5pt,
    font=\tiny\bfseries
  ] at (f6.north west) {6};
  \node[
    inner sep=0,
    draw=boundarycol,
    line width=1pt
  ] (f7) at (7-0.5,0)
  {
    \includegraphics[
      width=0.96\fw
    ]{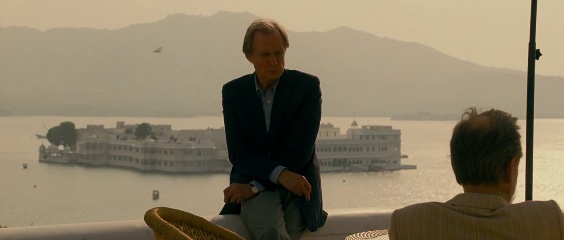}
  };

  \node[
    anchor=north west,
    fill=black,
    text=white,
    inner sep=1.5pt,
    font=\tiny\bfseries
  ] at (f7.north west) {7};


\node[
  above text,
  text width=1.42\fw
] at ([yshift=3pt]f1.north west)
{
  \newscene
  \slugtext{1}{ext. courtyard.
  marigold hotel -- day}\\[1pt]
  \catmontage~
  \justification{Evelyn's Day Forty-Five
  narration begins a funeral-aftermath
  montage after Graham's death.}
};

\node[
  above text,
  text width=1.9\fw
] at ([xshift=-0.5\fw,yshift=3pt]f3.north west)
{
  \slugtext{3}{int. train -- day}\\[1pt]
  \catmontage~
  \justification{The mourners on the train
  continue the same narrated
  funeral montage.}
};

\node[
  above text,
  text width=1.9\fw
] at ([xshift=-0.5\fw,yshift=3pt]f5.north west)
{
  \slugtext{5}{ext. funeral pyre,
  ruins -- day}\\[1pt]
  \catmontage~
  \justification{The funeral pyre is a
  central image in the same extended
  funeral montage.}
};

\node[
  above text,
  text width=1.45\fw
] at ([xshift=-0.5\fw,yshift=3pt]f7.north west)
{
  \newscene
  \slugtext{7}{ext. rooftop bar,
  bharatpur palace hotel.
  udaipur -- evening}\\[1pt]
  \catdialogue~
  \justification{The Udaipur rooftop bar
  changes location and begins a new
  post-funeral reflection with
  Madge and Norman.}
};


\node[
  below text,
  text width=1.9\fw
] at ([xshift=-0.5\fw,yshift=-3pt]f2.south west)
{
  \slugtext{2}{ext. countryside -- day}\\[1pt]
  \catmontage~
  \justification{The train crossing the
  countryside is part of the same
  funeral journey montage.}
};

\node[
  below text,
  text width=1.9\fw
] at ([xshift=-0.5\fw,yshift=-3pt]f4.south west)
{
  \slugtext{4}{ext. lake -- dawn}\\[1pt]
  \catmontage~
  \justification{The vehicles crossing
  the lake causeway remain within
  the same funeral montage.}
};

\node[
  below text,
  text width=1.9\fw
] at ([xshift=-0.5\fw,yshift=-3pt]f6.south west)
{
  \slugtext{6}{ext. lakeside -- sunset}\\[1pt]
  \catmontage~
  \justification{Manoj scattering
  Graham's ashes completes the
  same funeral montage.}
};

\end{tikzpicture}
\caption{
Example of screenplay scene segmentation in
\emph{The Best Exotic Marigold Hotel}.
\textbf{\textcolor{slugcol}{Input to model:}} Numbered slug lines describing changes in location
and time, with accompanying action and dialogue.
\textbf{\textcolor{categorycol}{Model predictions (categories):}}
The model assigns a structural category to each slug line.
\textbf{\textcolor{justcol}{Model explanations (justifications):}}
The model explains whether each slug line marks a scene
boundary.
\textbf{\textcolor{boundarycol}{Segmentation decision:}}
The model groups headings 1--6 into one scene and
identifies heading 7 as a new scene, matching human
annotation. A location-based rule would instead
incorrectly split the montage at each location change.
}
\label{fig:sceneseg}

\end{figure*}
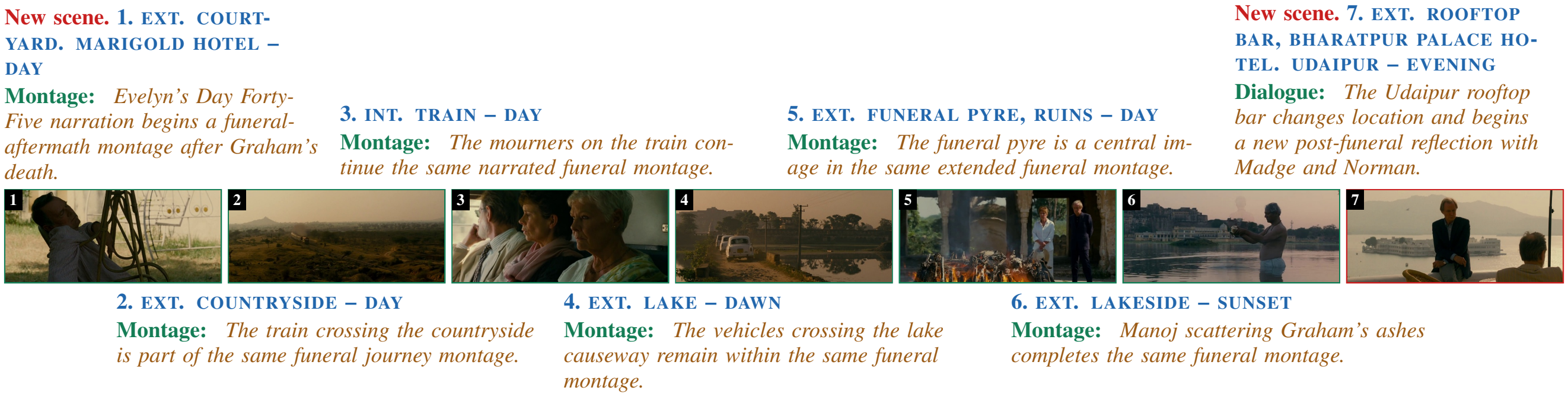

Continuity rules then guide boundary decisions. Montage and intercut sequences remain single scenes until they end, regardless of changes in location or time. In action sequences, brief returns to earlier threads preserve continuity unless a thread develops into a sustained dramatic unit, signalled by extended dialogue, an independent objective or a meaningful development. Dialogue-driven units within action sequences therefore typically mark new scenes, as do transitions in narrative framing. 
As illustrated in \Cref{fig:sceneseg}, for each unit, the model outputs its category, a one-sentence justification, and a binary boundary decision, in that order, encouraging explicit reasoning before boundary prediction.

\paragraph{Alignment of scripts and videos.}
\label{sec:alignment}
We use GPT-5.5 to align video shots with screenplay units based on dialogue correspondence and visual-semantic agreement in characters, locations, and actions. Unlike conventional dynamic-programming approaches that primarily align screenplay dialogue with subtitles, our approach also handles dialogue-free sequences and dialogue altered or omitted in the final film. We represent each shot using subtitles and one- to two-sentence visual descriptions of three keyframes generated by MiniCPM-V 2.6~\citep{yao2024minicpmvgpt4vlevelmllm}, and each screenplay unit using its slug line, action text, and dialogue. To accommodate full-length films within the LLM context limit, we partition script--video pairs into overlapping windows anchored by high-confidence dialogue matches between scripts and subtitles (multiset Jaccard similarity $\geq 0.8$). The model then assigns shots to screenplay units within each window.

We transfer script-level scene boundaries to video using the shot-to-slug alignment. For each slug line identified as the beginning of a new scene, we locate the first shot aligned to that slug line and mark the preceding shot as the end of the previous scene. A subsequent post-processing step enforces a single contiguous interval per scene. Further details on script--video filtering, post-processing, and prompts used, are provided in the Supplementary.

\section{Multimodal Scene Segmentation}
\label{sec:multimodal}

\begin{figure}[h]
\centering
\setlength{\tabcolsep}{2pt}
\begin{tabular}{@{}cc@{}}
  \includegraphics[width=0.24\textwidth]
  {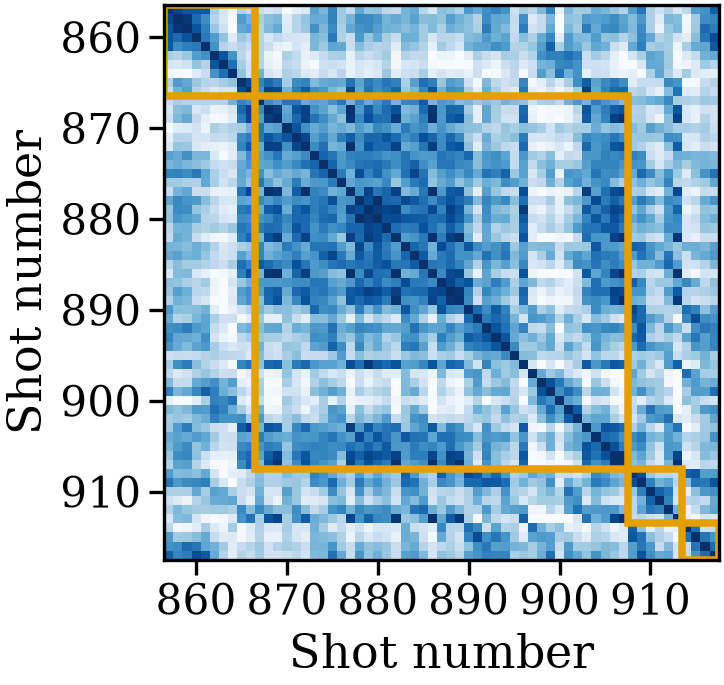} &
  \includegraphics[width=0.24\textwidth]
  {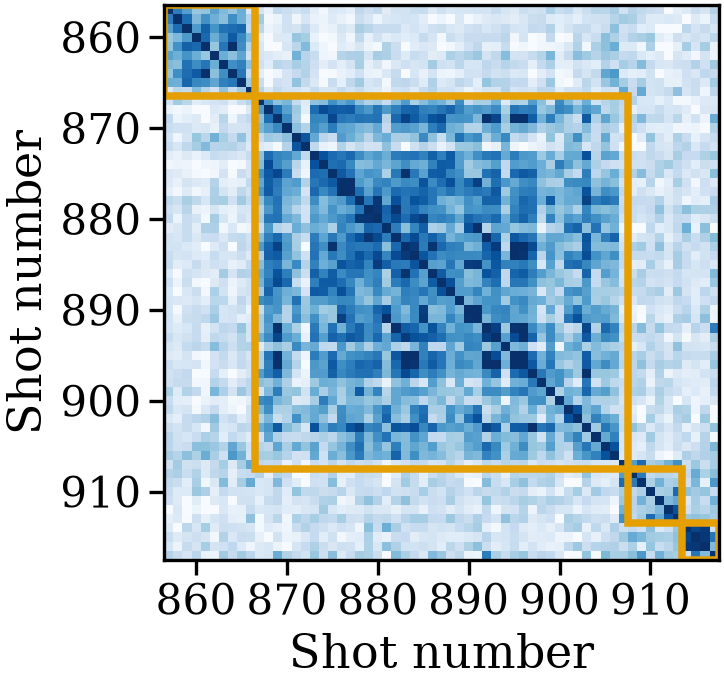} \\

  \small (a) Visual Similarity &
  \small (b) Audio Similarity \\[4pt]

\end{tabular}

\caption{
Shot self-similarity matrices for the montage in
\emph{L.A. Confidential}, using
(a) visual (BaSSL) and (b) audio (PE-AV) embeddings.
The orange box marks the ground-truth scene.
The fragmented visual similarity in (a) suggests
multiple scene boundaries, whereas the coherent
audio-similarity block in (b) reflects the continuous
soundtrack, supporting the montage as a single scene.
}

\label{fig:montage-similarity-matrix}
\end{figure}

We introduce a lightweight, model-agnostic audiovisual fusion module that incorporates dialogue, music, and sound effects into existing scene segmentation models without retraining their original components. These auditory cues provide information about narrative continuity and transitions, particularly when substantial visual changes do not mark scene boundaries.~\Cref{fig:montage-similarity-matrix} illustrates this with a montage from \emph{L.A. Confidential}. Following the apparent resolution of the Nite Owl case, the monatge portrays a city returning to normality while corruption persists, intercutting Exley's celebration as a hero, Vincennes' return to Hollywood, Patchett's political blackmail, and Bud White witnessing Smith's brutality. Despite these visual discontinuities, the song \emph{Wheel of Fortune} plays throughout, unifying the montage. Accordingly, the shot self-similarity matrices show fragmented visual similarity suggesting multiple scene boundaries, but a coherent audio-similarity block spanning the montage.

\def\ssmdir{image/montage_fusion_examples}

\subsection{Audiovisual fusion for scene segmentation}

\looseness -1
Each shot is represented by an audio embedding of its soundtrack and a visual embedding extracted from the pretrained scene segmentation model. A lightweight fusion module combines these frozen representations and models temporal context across shots to predict scene boundaries. Grafting audio onto an existing architecture requires selecting an appropriate internal representation and designing how to fuse it with audio. We describe these for BaSSL and SceneVLM here, with details for ShotCoL, TranS4mer, LGSS, and MEGA provided in the Supplementary.

\paragraph{Visual and audio representations.}

We independently encode each shot's audio using the PE-AV audio tower~\citep{vyas2025pushingfrontieraudiovisualperception}, considering either the full soundtrack or a background music stem extracted by removing vocals with Demucs~\citep{rouard2022hybrid,defossez2021hybrid}. Visual embeddings are extracted from frozen, pretrained scene segmentation models: 
in BaSSL, a transformer contextual
relation network (CRN) is applied over windows of 17 shots -- we use the CRN output at the
centre shot as the visual embedding; in SceneVLM a transformer uses a 20-shot
context window to predict for each shot whether it is a scene boundary -- we use the layer 20 latent of the shot as the visual embedding.  The embeddings for each architecture are selected by a search on the validation set performance, as described in the Supplementary.

\paragraph{Fusion and temporal modelling.}

Since scene boundaries reflect changes between shots, a shot's audio is most informative in the context of its neighbours. We therefore incorporate a temporal encoder into the fusion module, followed by a linear classifier that predicts the probability of a boundary after each shot. For BaSSL and SceneVLM, the temporal encoder is a two-layer Transformer whose attention is restricted to $\pm 8$ shots. In BaSSL, audio and visual embeddings are concatenated (\emph{early fusion}) and passed through a single encoder. In SceneVLM, each modality has its own encoder, and their outputs are combined by a Gated Multimodal Unit~\citep{arevalo2017gatedmultimodalunitsinformation}, which learns per-shot, per-channel modality weights (\emph{late fusion}). In both cases, the underlying model remains frozen and only the fusion module is trained, with a weighted binary cross-entropy loss. The fusion strategy and encoder are selected per model and dataset on validation AP; this procedure and its application to ShotCoL, TranS4mer, LGSS and MEGA are described in the Supplementary.

\section{Downstream Tasks of Scene Segmentation}
\label{sec:downstream}

\paragraph{Hierarchical long-video reasoning.}
Scenes provide a coherent narrative structure for organising information in long-video question answering. We investigate their impact using HAVEN~\citep{yin2026hierarchicallongvideounderstanding}, which organises videos into a hierarchy of segments, entities, scenes, and global summaries, navigated by an LLM agent through retrieval tools. HAVEN divides videos into uniform 30-second segments, generates captions, and groups consecutive segments into narratively coherent scenes using an LLM with overlapping 24-segment windows. Scene summaries contribute to the global representation and support retrieval. We replace the LLM-based grouping with scenes predicted by SceneVLM and BaSSL trained on \datasetname\ or MovieNet-SSEg. All other components, including segment captions, scene summarisation, and the agent, remain fixed, isolating the effect of scene partitioning. We report accuracy on LVBench~\citep{wang2024lvbench}, comprising 1,549 four-way multiple-choice questions across 103 videos averaging 67 minutes. Implementation details are provided in the Supplementary.

\paragraph{Clip classification.}
We consider four tasks from LVU~\citep{lvu2021}: classifying location, speaking style, writer, and genre. LVU clips last a few minutes and often span multiple scenes, providing a setting to test whether representations learned from \datasetname\ transfer beyond scene boundary prediction more effectively than those learned from existing scene segmentation datasets. Such representations capture relationships among shots that share a setting, conversation, or narrative thread. We use each scene segmentation model as a frozen feature extractor for each shot. Following Movies2Scenes~\citep{chen2023movies2scenesusingmoviemetadata}, we then sample the embeddings of nine evenly spaced shots and average them into a clip-level representation, which is classified by a two-hidden-layer MLP with hyperparameters tuned separately for each encoder, training set, and task. Further details are provided in the Supplementary.

\paragraph{Computational film analysis.}
Scene annotations enable large-scale analysis of narrative pacing across film history. We use \datasetname\ to examine how scene durations vary with release year. Unlike prior work~\citep{cutting2018temporal}, which analysed 24 manually annotated films and combined scenes with finer-grained subscenes, our dataset enables analysis at scale using narratively coherent scene boundaries.

\section{Experiments}

We evaluate the quality and utility of \datasetname\ in three stages.
First, we assess annotation quality by evaluating
screenplay--video alignment accuracy and agreement with
human-annotated scene boundaries (\Cref{sec:exp_quality}).
Second, we investigate its effectiveness as supervision
for training six scene segmentation models, examining the impact
of annotation quality, the contribution of audio and
music cues, and cross-domain generalisation
(\Cref{sec:exp_baselines}).
Finally, we evaluate the benefits of \datasetname\ for
downstream video understanding and long-video reasoning
tasks, as well as large-scale computational film analysis
(\Cref{sec:downstream_results}).

\noindent \textbf{Datasets and splits.}
We compare \datasetname\ with MovieNet-SSeg~\cite{huang2020movie}
(hereafter MN-SSeg), the standard benchmark for scene
segmentation.
To isolate the effect of annotation quality, we construct MN-SSeg-100 and \datasetname-100 from 100 shared films, using identical 60/16/24 train/validation/test splits and differing only in scene annotations. We also train on the full datasets (318 and 460 films, respectively), which additionally differ in content and scale.

We evaluate on two test sets. \emph{Test-Human} comprises 24 films, independently annotated by three annotators with full-film context. The reconciled reference retains boundaries identified by at least two annotators and treats single-annotator boundaries as ambiguous. The second is the 75-film \datasetname\ test set with automatically generated annotations. Annotation protocol is detailed in the Supplementary.

\noindent \textbf{Metrics.}
We evaluate scene segmentation at both boundary and segment levels.
Each shot receives a binary label indicating whether it ends a
scene.
 At the boundary level, we report average precision (AP) across confidence thresholds and boundary $F_1$ with a $\pm1$-shot tolerance. At the segment level, we report symmetric mean intersection-over-union (mIoU), averaging the best IoU of each predicted scene with any reference scene and vice versa.

\subsection{Evaluation of \datasetname\ Annotation Quality}
\label{sec:exp_quality}

\paragraph{Script--video alignment.}
Our alignment pipeline achieves state-of-the-art performance on Script-to-Shot~\citep{cho2026scripttoshot}, a benchmark of manually annotated screenplay--video correspondences across 50 films. 
Following the benchmark protocol, we report mean scene IoU
(mSIoU), which compares predicted and reference shot sets
for corresponding screenplay scenes, unlike the symmetric
mIoU used for scene segmentation. Our method achieves 0.697 mean scene IoU (mSIoU) and 0.810 boundary $F_1$, surpassing the strongest prior method, Qwen3-VL+BM25 \cite{li2026qwen3vlembeddingqwen3vlrerankerunifiedframework} (0.599 mSIoU, 0.690 $F_1$), with gains for scenes both with and without dialogue.
\paragraph{Agreement with human annotations.}

\begin{figure*}
    \centering
    \includegraphics[width=\linewidth]{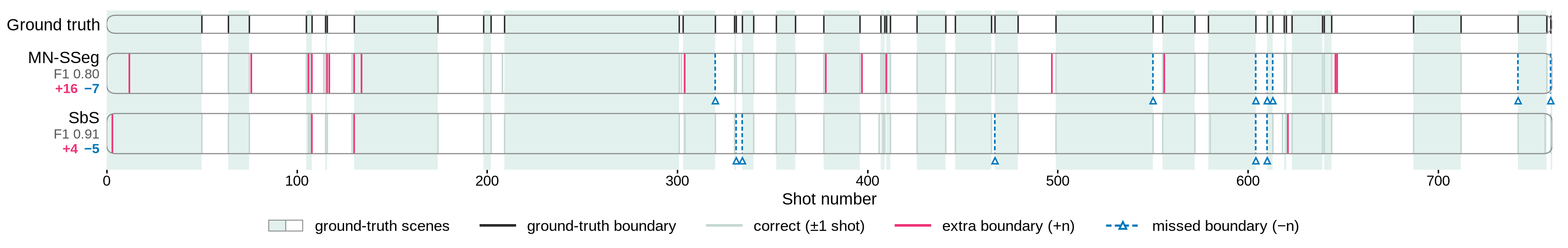}

\caption{
\textbf{Comparison of MN-SSeg and SbS scene annotations against \textit{Test-Human} for the entire film \textit{Fargo} (1996).}
Shaded blocks represent ground-truth scenes, with black vertical lines marking boundaries. Solid pink lines indicate extra boundaries, while dashed blue lines indicate missed boundaries. MN-SSeg tends to oversegment, producing more extra boundaries and a lower $F_1$ score than SbS.}

    \label{fig:placeholder}
\end{figure*}

\datasetname\ achieves higher agreement with human scene annotations than MN-SSeg on \textit{Test-Human}, outperforming it against all three independent annotators and the reconciled reference (\Cref{tab:evalonreannotatedsetcondensed}). Against the latter, boundary $F_1$ improves from 0.619 to 0.775 and mIoU from 0.617 to 0.748, approaching human inter-annotator agreement. Pairwise boundary $F_1$ between annotators ranges
from 0.772 to 0.846, reflecting the inherent ambiguity
of scene segmentation. \datasetname\ reduces over-segmentation, with a median of 69 scenes per film, near the human range (61--68) and below MN-SSeg (108).

\begin{table}[ht]
\centering
\caption{
\textbf{Scene annotation evaluation on \textit{Test-Human} demonstrating higher alignment of \datasetname\ with human annotations}. $F_1$ and mIoU against three independent annotators and a reconciled majority-vote reference across 24 films. Inter-annotator agreement averages the scores of the other two annotators against each reference annotator. 
}

\label{tab:evalonreannotatedsetcondensed}
\setlength{\tabcolsep}{4pt}
\resizebox{\columnwidth}{!}{%
\begin{tabular}{lcccccccc}
\toprule
& \multicolumn{2}{c}{Annotator 1}
& \multicolumn{2}{c}{Annotator 2}
& \multicolumn{2}{c}{Annotator 3}
& \multicolumn{2}{c}{Reconciled} \\
\cmidrule(lr){2-3}
\cmidrule(lr){4-5}
\cmidrule(lr){6-7}
\cmidrule(l){8-9}
& $F_1$ & mIoU & $F_1$ & mIoU
& $F_1$ & mIoU & $F_1$ & mIoU \\
\midrule
Inter-annotator
& 0.809 & 0.810 & 0.813 & 0.816 & 0.776 & 0.775
& -- & -- \\
\midrule
MovieNet-SSeg
& 0.556 & 0.568 & 0.560 & 0.577 & 0.581 & 0.598
& 0.619 & 0.617 \\

\datasetname
& \textbf{0.685} & \textbf{0.692}
& \textbf{0.702} & \textbf{0.711}
& \textbf{0.775} & \textbf{0.768}
& \textbf{0.775} & \textbf{0.748} \\

\bottomrule
\end{tabular}%
}
\end{table}

\subsection{Evaluation of Scene Segmentation Models}
\label{sec:exp_baselines}

We evaluate \datasetname\ as supervision for six scene segmentation architectures: SceneVLM, TranS4mer, BaSSL, ShotCoL, MEGA, and LGSS. Each is trained on MN-SSeg-100 and \datasetname-100 to isolate annotation quality, and on the full datasets to assess the combined effects of annotation quality, content, and scale. We also evaluate the contribution of audio using PE-AV fusion of either the full soundtrack or separated music. Results are reported in \Cref{tab:baseline_endscene}.

\begin{table}[ht]
\centering
\caption{
 \textbf{Scene segmentation performance across datasets and modalities, with the best results achieved using \datasetname\ and audio fusion.}
AP (higher is better) for six architectures trained on MN-SSeg-100, \datasetname-100, and their full counterparts. +A denotes PE-AV fusion with the full soundtrack, while +A$_{\mathrm{music}}$ uses music only. Best results per architecture within each panel are bolded. $F_1$ and mIoU results are provided in the Supplementary.}

\label{tab:baseline_endscene}

\small
\setlength{\tabcolsep}{1.5pt}
\renewcommand{\arraystretch}{1.12}
\resizebox{\columnwidth}{!}{%
\begin{tabular}{clcccccc}
\toprule
Row& Training data
& BaSSL & ShotCoL & TranS4mer & MEGA & LGSS & SceneVLM \\
\midrule

\multicolumn{7}{l}{A: \textit{Test-Human (24 films): Matched-film training (100)}} \\
\midrule
A1 & MN-SSeg-100
& 58.2 & 37.8 & 51.9 & 36.3 & 32.0 & 55.1 \\
A2& MN-SSeg-100 (+A)
& 61.7 & 44.2 & 61.6 & 39.4 & 42.6 & 59.2 \\

A3& \datasetname\ -100
& 62.6 & 38.4 & 55.9 & 35.4 & 43.2 & 64.4 \\
A4& \datasetname\ -100 (+A$_{\mathrm{music}}$)
& 65.9 & 45.3 & \textbf{64.1} & \textbf{40.4 }& 52.6 & 65.5 \\
A5& \datasetname\ -100 (+A)
& \textbf{67.2} & \textbf{48.6} & 63.9
& 38.4 & \textbf{54.7} & \textbf{66.1} \\

\midrule
\multicolumn{7}{l}{B:\textit{Test-Human (24 films): Full-dataset training}} \\
\midrule
B1&MN-SSeg
& 59.7 & 49.3 & 57.4 & 48.8 & 37.6 & 49.4 \\

B2&\datasetname
& 65.9 & 57.8 & 61.9 & 55.7 & 50.4 & 65.2 \\
B3&\datasetname (+A)
& \textbf{70.5} & \textbf{61.2} & \textbf{70.3}
& \textbf{60.5} & \textbf{60.5} & \textbf{66.9} \\

\midrule
\multicolumn{7}{l}{C:\textit{Automatically annotated \datasetname\ test set (75 films): Full-dataset training}} \\
\midrule
C1&\datasetname
& 52.0 & 47.0 & 49.3 & 	48.9 & 44.5 & 61.8 \\
C2&\datasetname (+A)
& \textbf{57.6} & \textbf{51.3} & \textbf{57.3}
& 	\textbf{52.8} & \textbf{54.3} & \textbf{62.8} \\

\bottomrule
\end{tabular}%
}
\end{table}

 \looseness -1
\paragraph{\datasetname\ annotations improve all scene segmentation models.}
Training on \datasetname-100 improves AP for five of six architectures over MN-SSeg-100 (\Cref{tab:baseline_endscene}; Row A3 vs A1), isolating the benefit of annotation quality. Training on the full \datasetname\ improves all six architectures by up to 15.8 AP points (\Cref{tab:baseline_endscene}; Row B2 vs B1).

\paragraph{Annotation quality changes model rankings.}
Prior work \cite{islam2023efficient,sadoughi2023megamultimodalalignmentaggregation} reported TranS4mer and MEGA outperforming BaSSL on the MN-SSeg test set. In contrast, BaSSL becomes more competitive when trained on \datasetname\ and evaluated on \textit{Test-Human} (\Cref{tab:baseline_endscene}, Row B2). This highlights how annotation quality can alter conclusions about relative architectural performance. Results reported on the MN-SSeg test set are provided in the Supplementary.

\paragraph{Annotation quality can outweigh scale.}
Training on \datasetname-100, which contains one-third as many films as the full MN-SSeg dataset, still outperforms training on the full MN-SSeg dataset for BaSSL, LGSS, and SceneVLM (\Cref{tab:baseline_endscene}, Row A3 vs B1).

\paragraph{Audio improves scene segmentation across architectures.}
Full-soundtrack PE-AV fusion improves AP across all architectures, supervision sources, and test sets. On \textit{Test-Human}, gains under \datasetname-100 supervision range from +1.7 (SceneVLM) to +11.5 (LGSS) AP points (\Cref{tab:baseline_endscene}, Row A5 vs A3). With full-dataset supervision and audio fusion, BaSSL (70.5) and TranS4mer (70.3) achieve the highest AP (\Cref{tab:baseline_endscene}, Row B3). Improvements also hold on the 75-film automatically annotated \datasetname\ test set (Row C2 vs C1).

\paragraph{Music provides meaningful scene-boundary cues.}
Music-only PE-AV features improve scene segmentation across all architectures, demonstrating that music carries useful information about scene transitions. Although the full soundtrack generally performs best, music-only fusion achieves comparable performance and surpasses it for TranS4mer and MEGA (\Cref{tab:baseline_endscene}, Row A4 vs A5). 

\paragraph{\datasetname\ supervision improves cross-domain generalisation.}
We evaluate SceneVLM zero-shot on MovieChat-SSeg (documentaries and TV
shows), without target-domain fine-tuning. Trained on \datasetname-100,
it outperforms the model trained on the full MN-SSeg dataset, improving
AP from 39.3 to 51.6 and boundary $F_1$ from 54.1 to 57.3. Full results across architectures are provided in the Supplementary.

\subsection{Results on Downstream Applications}
\label{sec:downstream_results}

\paragraph{Hierarchical long-video understanding with agentic search.}
We evaluate HAVEN with different scene segmentation backbones on LVBench~\citep{wang2024lvbench}. Scene structure is particularly relevant to event understanding and temporal grounding, which require identifying and locating events, and to reasoning and summarisation, which benefit from coherent narrative context. Key information retrieval relies more on fine-grained visual details, while entity recognition is supported by HAVEN's dedicated entity-search tool. As shown in \Cref{tab:haven_lvbench}, SceneVLM trained on \datasetname-100 improves accuracy across all six tasks relative to MN-SSeg-100. Consistent gains in temporal grounding, reasoning, and summarisation suggest that improved scene boundaries facilitate temporal localisation and retrieval of coherent narrative context. The mixed results on key information retrieval and entity recognition are consistent with their weaker dependence on scene structure.

\begin{table}[ht]
\centering
\small
\setlength{\tabcolsep}{3pt}
\renewcommand{\arraystretch}{1.05}

\caption{
\textbf{Long-video understanding on LVBench with different
scene segmentation backbones.}
Accuracy (\%; higher is better) across event understanding
(EU), temporal grounding (TG), reasoning (Rea),
summarisation (Sum), key information retrieval (KIR),
and entity recognition (ER).
HAVEN uses its original LLM-based scene grouping (Ref.),
while BaSSL and SceneVLM provide boundaries learned from
MN-SSeg-100 or \datasetname-100.
Best results per backbone and task are bolded.
\datasetname-100 improves TG, Rea, and Sum for both
backbones, while results on KIR and ER are mixed,
consistent with their greater reliance on fine-grained
perception and entity retrieval.
}

\label{tab:haven_lvbench}
\resizebox{\columnwidth}{!}{%
\begin{tabular}{llcccccc}
\toprule
Method & Train &
EU$\uparrow$ &
TG$\uparrow$ &
Rea$\uparrow$ &
Sum$\uparrow$ &
KIR$\uparrow$ &
ER$\uparrow$ \\
\midrule
HAVEN
& Ref.
& 63.9
& 65.0
& 56.6
& 67.2
& 70.7
& 66.2 \\
\midrule
BaSSL
& MN-SSeg-100
& \textbf{65.6}
& 69.2
& 56.1
& 56.9
& \textbf{74.9}
& \textbf{66.5} \\

& \datasetname-100
& 63.6
& \textbf{71.0}
& \textbf{60.1}
& \textbf{65.5}
& 70.4
& 65.2 \\
\midrule
SceneVLM
& MN-SSeg-100
& 65.0
& 68.7
& 58.1
& 51.7
& 69.3
& 63.8 \\

& \datasetname-100
& \textbf{68.1}
& \textbf{71.5}
& \textbf{62.6}
& \textbf{62.1}
& \textbf{72.5}
& \textbf{65.6} \\
\bottomrule
\end{tabular}%
}
\end{table}

\paragraph{Clip classification}
\datasetname\ supervision improves performance over MN-SSeg on several LVU video classification tasks, including scene location, way of speaking, writer prediction, and genre classification. Writer prediction shows the most consistent gains across all architectures, while SceneVLM improves on all four tasks, with accuracy gains of 11.4 percentage points in scene location and 8.2 in writer prediction. These gains may arise because scene segmentation encourages models to capture changes in setting and dialogue, as well as narrative and stylistic patterns that help distinguish writers and genres. Full results are provided in the Supplementary Material.

\paragraph{Computational film analysis.}
Using \datasetname, we find that mean scene duration declines from approximately 200 seconds in the 1930s to 100 seconds in the 2020s. This agrees with Cutting~\citep{cutting2018temporal}, but extends their analysis of 24 films to a larger collection with narrative scene boundaries. Results are visualised in the Supplementary Material.

\section{Discussion}
Progress in movie scene segmentation has been limited by the lack of high quality datasets for training and evaluation. We introduce \datasetname, a large-scale dataset with scene boundaries that better align with human judgements. Training on \datasetname\ consistently improves six established models and enhances generalisation to downstream tasks. By incorporating audio into existing architectures, we achieve further gains and state-of-the-art segmentation performance. Our annotation pipeline relies on the availability of screenplays that faithfully reflect the final film, limiting its coverage. Future work could extend our dataset to other scripted long-form content, such as television series, and explore richer audiovisual fusion scene segmentation.

\section*{LLM Usage Statement}
We used LLMs for data annotation, coding assistance, and manuscript refinement. GPT-5.5 was used for script segmentation and script--video alignment, with prompts and model settings detailed in the corresponding sections. Claude Code \cite{anthropic2026claudecode} was used to write and debug parts of the codebase, which the authors reviewed and tested. The authors wrote the first draft of the manuscript. We then used GPT-5.6 \cite{openai2026chatgpt} and Claude Opus 5.5 \cite{anthropic2026claudeopus} to polish the writing, iterating on individual sentences to improve clarity and flow and incorporate feedback from human colleagues. The authors decided which suggestions to accept and checked every revised passage. The research ideas, experimental design, analysis, and conclusions are the authors' own, and the authors take full responsibility for all content.

\section*{Acknowledgements}

We thank Aaron Manning and Zhongrui Gui for their support in processing the videos. 
We are also grateful to Aaron, Aravind, Aruna, Claas, Dev, Helen, 
Jakob, Priyal, Shreeya, Tracey, Tobias, and Yashna for insightful 
discussions on on film analysis.

This research was supported by the UK EPSRC Programme Grant VisualAI 
(EP/T028572/1) and a Royal Society Research Professorship 
(RSRP\textbackslash{}R\textbackslash{}241003).
This work was conducted as part of the EIT CDT in Fundamentals of AI, 
with funding provided by the Ellison Institute of Technology.
\clearpage
\setcounter{page}{1}
\setcounter{section}{0}
\renewcommand{\thesection}{\Alph{section}}
\renewcommand{\thesubsection}{\thesection.\arabic{subsection}}
\renewcommand{\thesubsubsection}{\thesubsection.\arabic{subsubsection}}

\counterwithin{figure}{section}
\counterwithin{table}{section}
\maketitlesupplementary


\graphicspath{{image/}}
\section{Scene Annotation Examples}

We additionally provide a supplementary HTML file featuring video clips from eight films, enabling side-by-side comparisons of scene annotations from human annotators, MovieNet-SSeg, and \datasetname. After extracting the ZIP archive, readers can access an HTML interface which also contains a toggle to display the corresponding screenplay slug lines. This allows them to examine the alignment between screenplay structure and video content, as well as compare scene boundaries across the three annotation sources.

\section{Analysis of the MovieNet-SSeg Dataset}
\label{app:movienetanalysis}
MovieNet-SSeg~\citep{huang2020movie} is the most widely used benchmark for movie scene segmentation. We characterise recurring errors in its ground-truth annotations (\Cref{sec:annotationerrors}), and show how these errors shape the behaviour and evaluation of two strong baselines trained on it, BaSSL~\citep{mun2022boundary} and SceneVLM~\citep{berman2026scenevlmmultimodalvideoscene}.

\subsection{Annotation Errors}
\label{sec:annotationerrors}
We identify five recurring error types, illustrated in \Cref{fig:movienet_qualitative}. The first three produce spurious boundaries, the fourth reflects difficulty with complex narrative structure, and the fifth concerns omitted boundaries.

\paragraph{Limited temporal context.}
Annotations appear to rely on local visual cues. Visually distinct shots, such as brief close-up inserts, are labelled as boundaries despite belonging to the same event (\Cref{fig:movienet_qualitative}(a)).

\paragraph{Unjustified boundaries.}
Some boundaries coincide with no change in narrative, location, or time, e.g.\ within a continuous restaurant sequence in \textit{Vertigo} (\Cref{fig:movienet_qualitative}(b)).

\paragraph{Consecutive boundary inflation.}
When a transition spans an exterior establishing shot and an interior shot of the same location, both cuts are often labelled (\Cref{fig:movienet_qualitative}(c)). This creates spurious single-shot scenes, distorts overlap-based metrics such as IoU, and biases models towards low-level visual change.

\paragraph{Intercutting and montage.}
Sequences that alternate between locations but form a single narrative unit are over-segmented. Examples include intercuts between onlookers and the Penguin's vehicle in \textit{Batman Returns} (\Cref{fig:movienet_qualitative}(d)), and the baptism montage in \textit{The Godfather}, which is split at nearly every parallel cut despite continuous music and voiceover (\Cref{fig:movienet_qualitative}(e)).

\paragraph{Missed boundaries.}
Conversely, genuine boundaries are omitted, such as the transitions from car to hotel lobby in \textit{Pretty Woman} (\Cref{fig:movienet_qualitative}(f, g)) despite the change in atmosphere and theme.

\subsection{Failure Analysis of Scene Segmentation Methods trained on Movienet-SSeg}
\label{sec:failureanalysisbaselines}
Annotation inconsistencies affect scene segmentation models in two ways: during training, they encourage models to learn incorrect scene boundaries, while during evaluation, they penalise predictions that better preserve narrative continuity. We examine these effects through the failure modes of BaSSL and SceneVLM trained and evaluated on MovieNet-SSeg. 

\begin{figure*}[t]
\centering

\noindent
\includegraphics[width=\shotwidth,height=\shotheight,trim=5 5 5 5,clip]{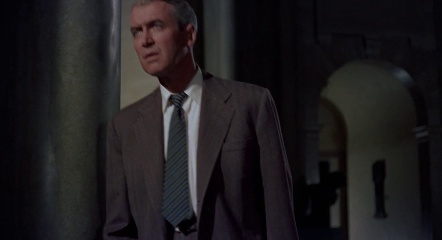}\nocut
\includegraphics[width=\shotwidth,height=\shotheight,trim=5 5 5 5,clip]{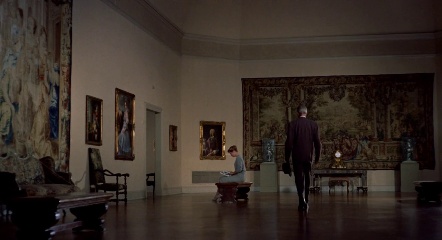}\cutmark
\includegraphics[width=\shotwidth,height=\shotheight,trim=5 5 5 5,clip]{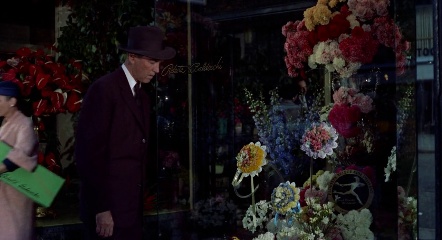}\nocut
\includegraphics[width=\shotwidth,height=\shotheight,trim=5 5 5 5,clip]{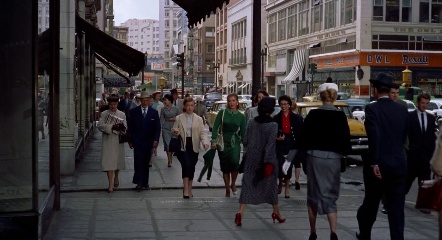}\nocut
\includegraphics[width=\shotwidth,height=\shotheight,trim=5 5 5 5,clip]{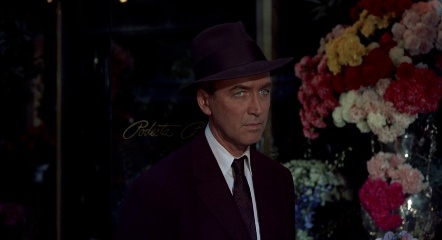}\nocut
\includegraphics[width=\shotwidth,height=\shotheight,trim=5 5 5 5,clip]{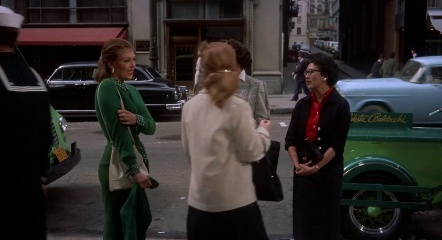}\nocut
\includegraphics[width=\shotwidth,height=\shotheight,trim=5 5 5 5,clip]{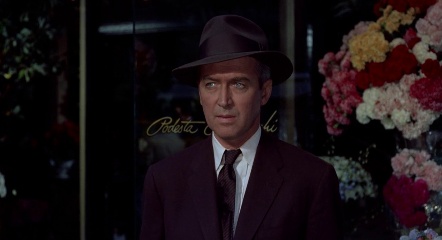}\nocut
\includegraphics[width=\shotwidth,height=\shotheight,trim=5 5 5 5,clip]{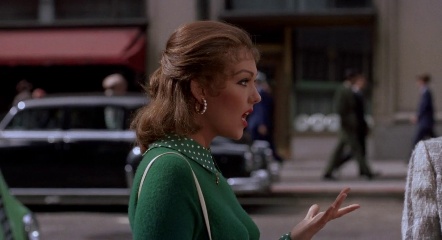}%

\paneltitle{(a) Clustered false positives: BaSSL predicts a boundary at every cut, driven by high visual variation.}

\vspace{8pt}

\noindent
\includegraphics[width=\shotwidth,height=\shotheight,trim=5 5 5 5,clip]{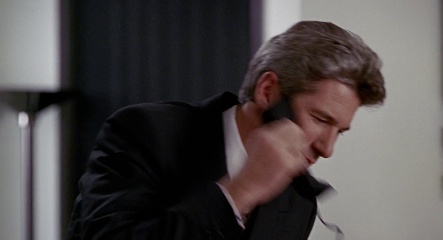}\nocut
\includegraphics[width=\shotwidth,height=\shotheight,trim=5 5 5 5,clip]{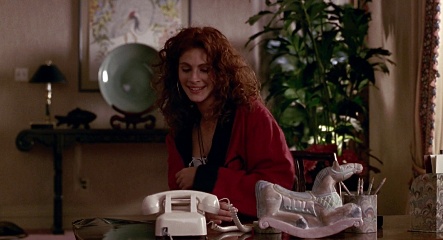}\cutmark
\includegraphics[width=\shotwidth,height=\shotheight,trim=5 5 5 5,clip]{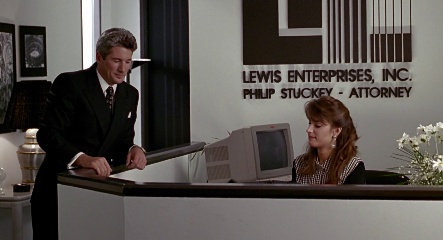}\cutmark
\includegraphics[width=\shotwidth,height=\shotheight,trim=5 5 5 5,clip]{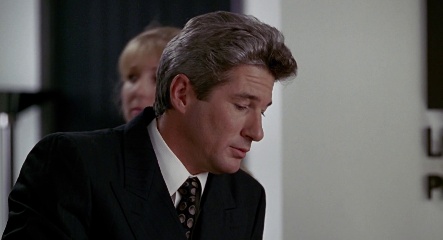}\nocut
\includegraphics[width=\shotwidth,height=\shotheight,trim=5 5 5 5,clip]{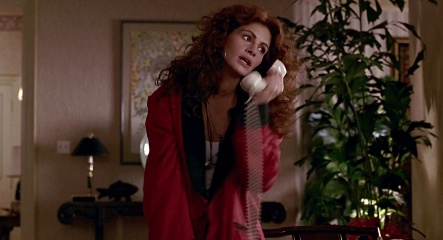}\nocut
\includegraphics[width=\shotwidth,height=\shotheight,trim=5 5 5 5,clip]{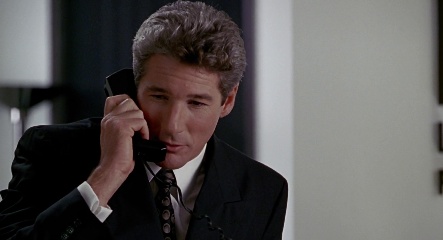}\nocut
\includegraphics[width=\shotwidth,height=\shotheight,trim=5 5 5 5,clip]{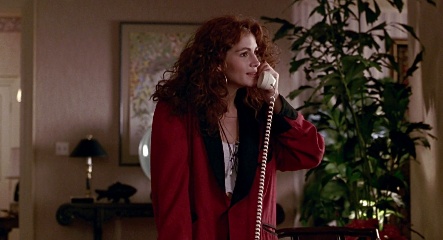}\nocut
\includegraphics[width=\shotwidth,height=\shotheight,trim=5 5 5 5,clip]{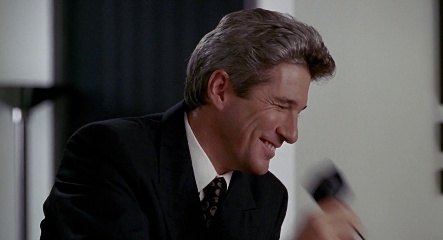}%

\paneltitle{(b) Apparent false negatives: BaSSL predicts no boundary, correctly ignoring spurious annotations.}

\vspace{3pt}

\caption{
\textbf{Qualitative failure analysis of BaSSL.}
Each image is one shot, in chronological order; red lines mark MovieNet-SSeg boundaries.
(a)~\textit{Vertigo}; (b)~\textit{Pretty Woman}.
}
\label{fig:bassl_qualitative}

\end{figure*}

\paragraph{BaSSL.}
Consistent with \citet{mun2022boundary}, BaSSL over-segments, and its false positives are clustered rather than isolated: 73.1\% are adjacent to another false positive. These clusters typically coincide with large visual changes between consecutive shots, suggesting that the model relies on local appearance variation (\Cref{fig:bassl_qualitative}(a)). Conversely, several apparent false negatives are correct predictions that expose annotation errors: the model ignores spurious ground-truth boundaries and preserves narrative continuity (\Cref{fig:bassl_qualitative}(b)).

\begin{figure*}[t]
\centering

\noindent
\includegraphics[width=\shotwidth,height=\shotheight,trim=5 5 5 5,clip]{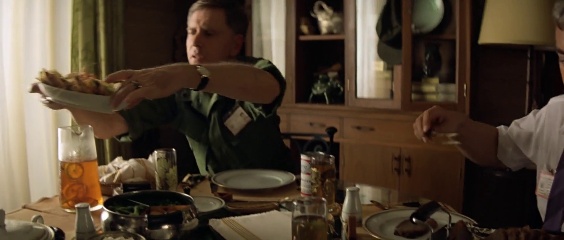}\nocut
\includegraphics[width=\shotwidth,height=\shotheight,trim=5 5 5 5,clip]{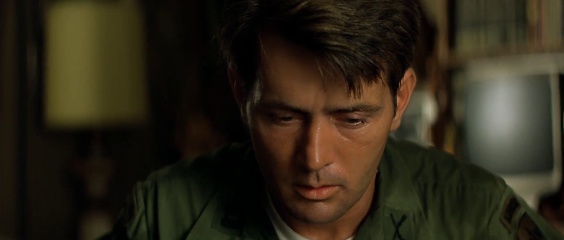}\nocut
\includegraphics[width=\shotwidth,height=\shotheight,trim=5 5 5 5,clip]{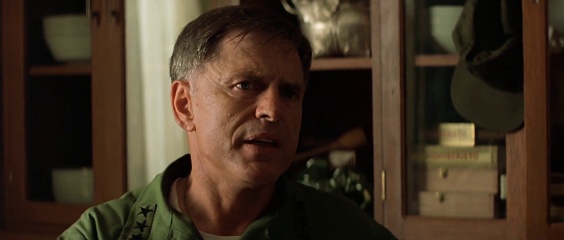}\nocut
\includegraphics[width=\shotwidth,height=\shotheight,trim=5 5 5 5,clip]{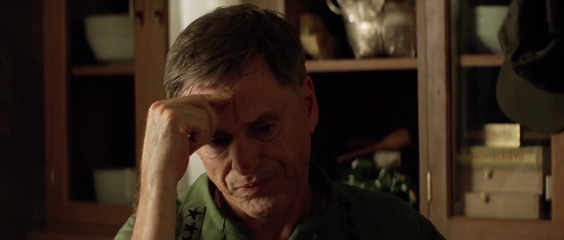}\nocut
\includegraphics[width=\shotwidth,height=\shotheight,trim=5 5 5 5,clip]{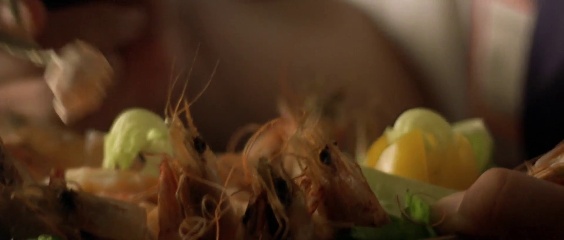}\cutmark
\includegraphics[width=\shotwidth,height=\shotheight,trim=5 5 5 5,clip]{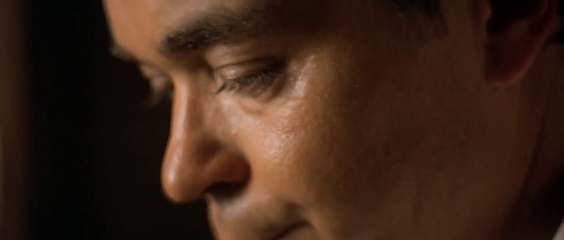}\nocut
\includegraphics[width=\shotwidth,height=\shotheight,trim=5 5 5 5,clip]{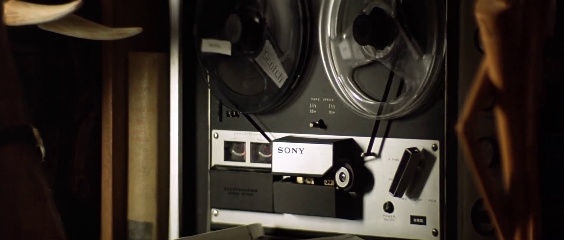}\nocut
\includegraphics[width=\shotwidth,height=\shotheight,trim=5 5 5 5,clip]{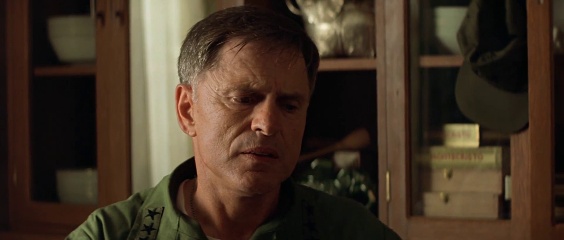}%

\paneltitle{(a) A brief close-up insert is annotated as a scene
transition despite belonging to a continuous scene.}

\vspace{8pt}

\noindent
\includegraphics[width=\shotwidth,height=\shotheight,trim=5 5 5 5,clip]{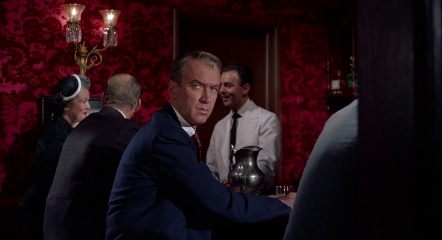}\nocut
\includegraphics[width=\shotwidth,height=\shotheight,trim=5 5 5 5,clip]{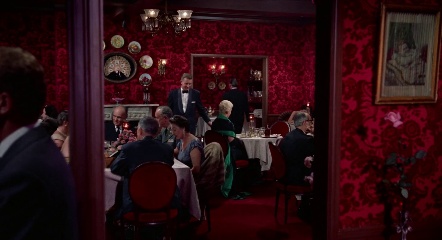}\nocut
\includegraphics[width=\shotwidth,height=\shotheight,trim=5 5 5 5,clip]{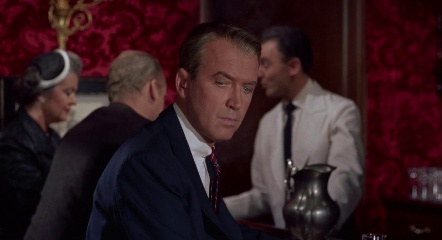}\cutmark
\includegraphics[width=\shotwidth,height=\shotheight,trim=5 5 5 5,clip]{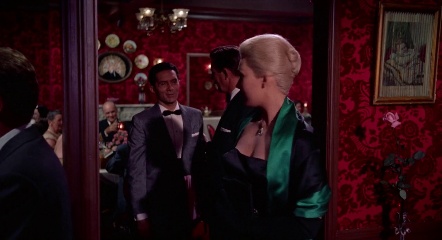}\nocut
\includegraphics[width=\shotwidth,height=\shotheight,trim=5 5 5 5,clip]{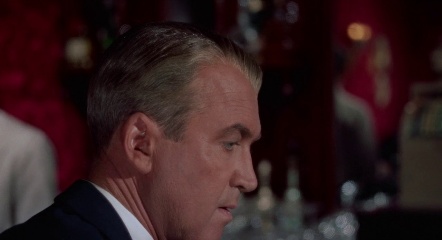}\nocut
\includegraphics[width=\shotwidth,height=\shotheight,trim=5 5 5 5,clip]{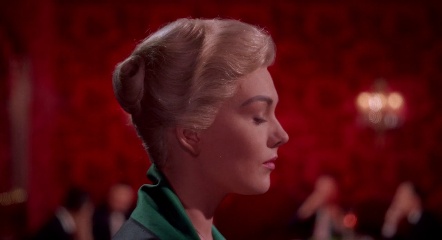}\nocut
\includegraphics[width=\shotwidth,height=\shotheight,trim=5 5 5 5,clip]{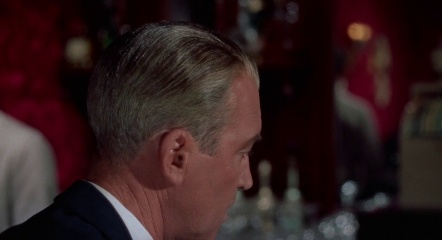}\nocut
\includegraphics[width=\shotwidth,height=\shotheight,trim=5 5 5 5,clip]{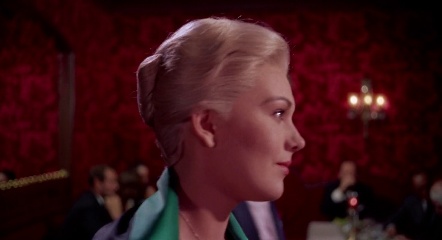}%

\paneltitle{(b) A continuous restaurant sequence is split without
any narrative, spatial, or temporal transition.}

\vspace{8pt}

\noindent
\includegraphics[width=\shotwidth,height=\shotheight,trim=5 5 5 5,clip]{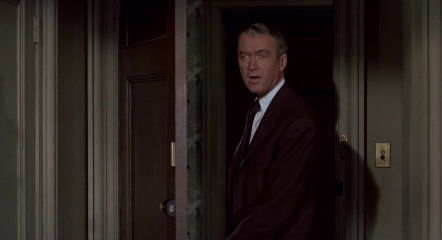}\nocut
\includegraphics[width=\shotwidth,height=\shotheight,trim=5 5 5 5,clip]{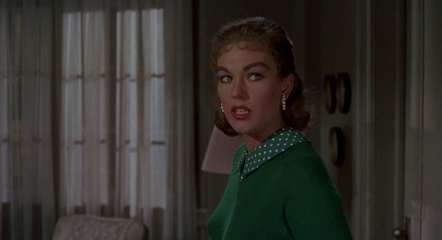}\nocut
\includegraphics[width=\shotwidth,height=\shotheight,trim=5 5 5 5,clip]{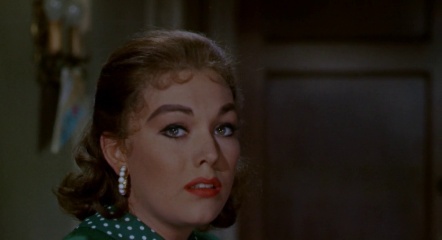}\cutmark
\includegraphics[width=\shotwidth,height=\shotheight,trim=5 5 5 5,clip]{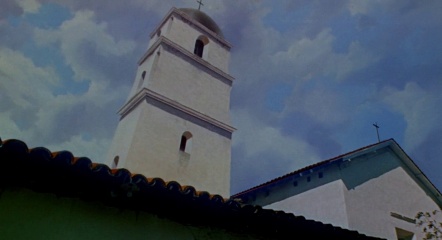}\cutmark
\includegraphics[width=\shotwidth,height=\shotheight,trim=5 5 5 5,clip]{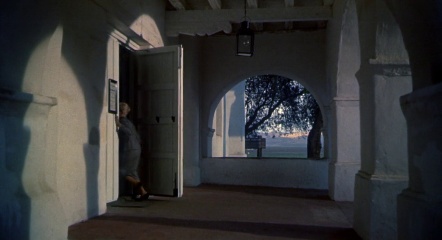}\nocut
\includegraphics[width=\shotwidth,height=\shotheight,trim=5 5 5 5,clip]{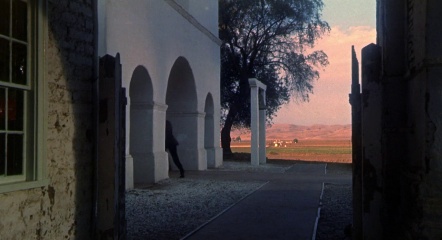}\nocut
\includegraphics[width=\shotwidth,height=\shotheight,trim=5 5 5 5,clip]{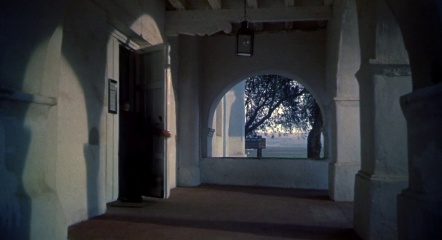}\nocut
\includegraphics[width=\shotwidth,height=\shotheight,trim=5 5 5 5,clip]{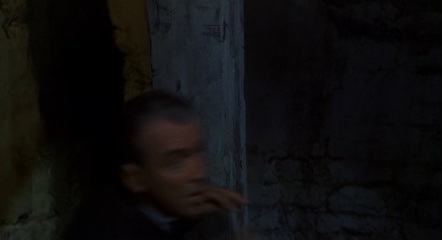}%

\paneltitle{(c) A single transition through an exterior establishing
shot is annotated as two consecutive boundaries.}

\vspace{8pt}

\noindent
\includegraphics[width=\shotwidth,height=\shotheight,trim=5 5 5 5,clip]{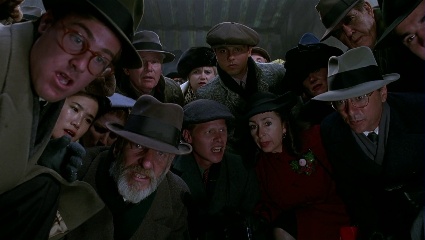}\nocut 
\includegraphics[width=\shotwidth,height=\shotheight,trim=5 5 5 5,clip]{image/batmanreturns/shot_0393_img_2.jpg}\nocut
\includegraphics[width=\shotwidth,height=\shotheight,trim=5 5 5 5,clip]{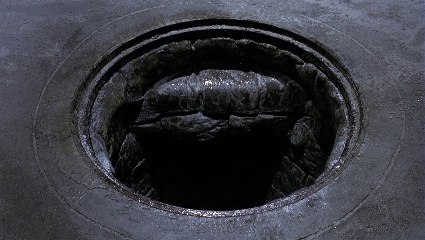}\nocut
\includegraphics[width=\shotwidth,height=\shotheight,trim=5 5 5 5,clip]{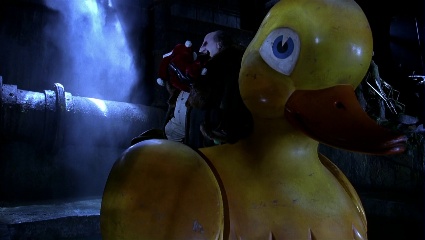}\nocut
\includegraphics[width=\shotwidth,height=\shotheight,trim=5 5 5 5,clip]{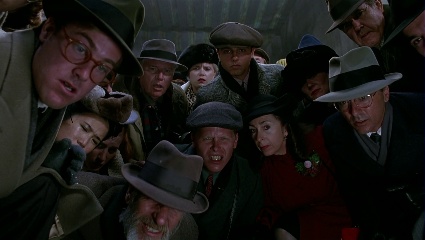}\nocut
\includegraphics[width=\shotwidth,height=\shotheight,trim=5 5 5 5,clip]{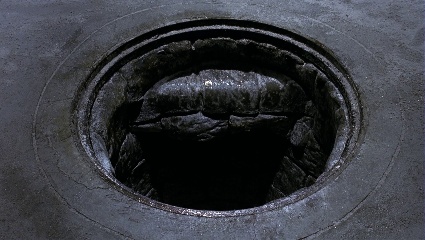}\cutmark
\includegraphics[width=\shotwidth,height=\shotheight,trim=5 5 5 5,clip]{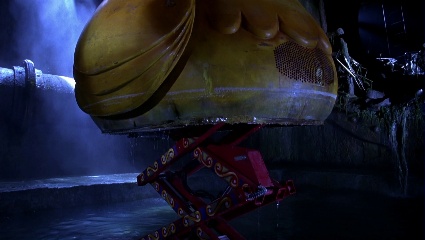}\nocut
\includegraphics[width=\shotwidth,height=\shotheight,trim=5 5 5 5,clip]{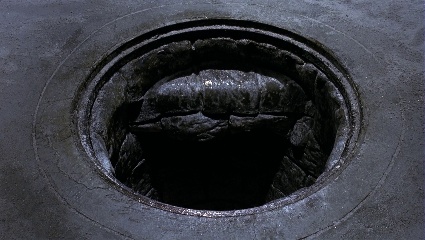}%

\paneltitle{(d) Intercuts between onlookers and the Penguin's vehicle
within one continuous scene are split into separate scenes.}

\vspace{8pt}

\noindent
\includegraphics[width=\shotwidth,height=\shotheight,trim=5 5 5 5,clip]{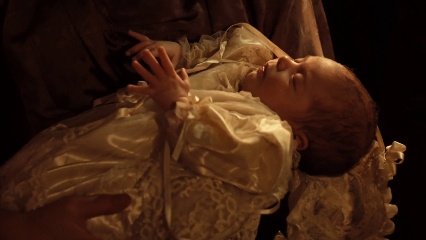}\nocut
\includegraphics[width=\shotwidth,height=\shotheight,trim=5 5 5 5,clip]{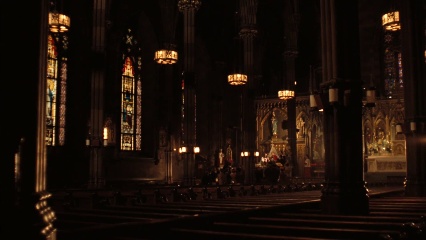}\cutmark
\includegraphics[width=\shotwidth,height=\shotheight,trim=5 5 5 5,clip]{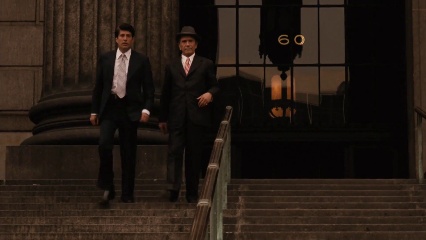}\nocut
\includegraphics[width=\shotwidth,height=\shotheight,trim=5 5 5 5,clip]{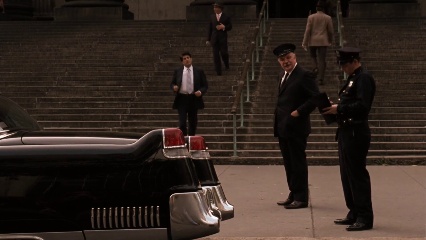}\cutmark
\includegraphics[width=\shotwidth,height=\shotheight,trim=5 5 5 5,clip]{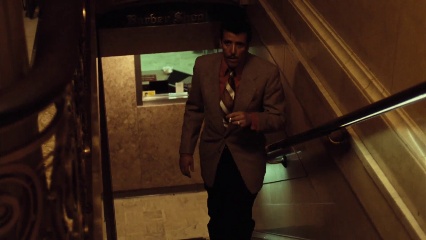}\nocut
\includegraphics[width=\shotwidth,height=\shotheight,trim=5 5 5 5,clip]{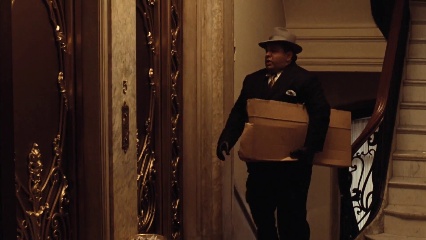}\cutmark
\includegraphics[width=\shotwidth,height=\shotheight,trim=5 5 5 5,clip]{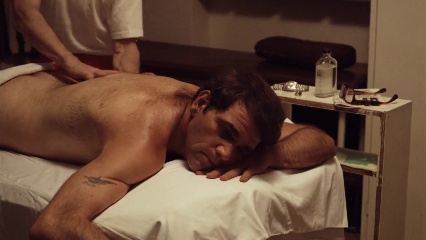}\cutmark
\includegraphics[width=\shotwidth,height=\shotheight,trim=5 5 5 5,clip]{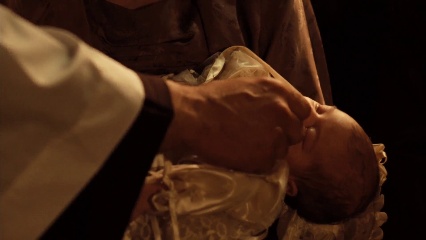}%

\vspace{2pt}
\noindent
\includegraphics[width=\shotwidth,height=\shotheight,trim=5 5 5 5,clip]{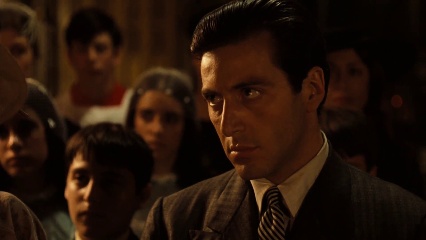}\cutmark
\includegraphics[width=\shotwidth,height=\shotheight,trim=5 5 5 5,clip]{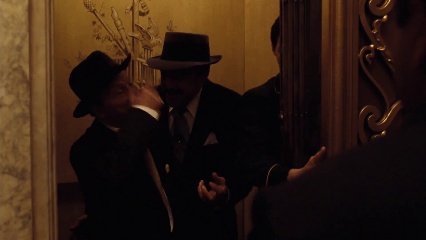}\nocut
\includegraphics[width=\shotwidth,height=\shotheight,trim=5 5 5 5,clip]{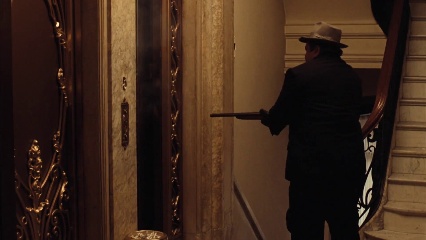}\cutmark
\includegraphics[width=\shotwidth,height=\shotheight,trim=5 5 5 5,clip]{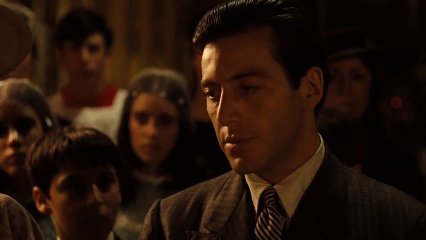}\cutmark
\includegraphics[width=\shotwidth,height=\shotheight,trim=5 5 5 5,clip]{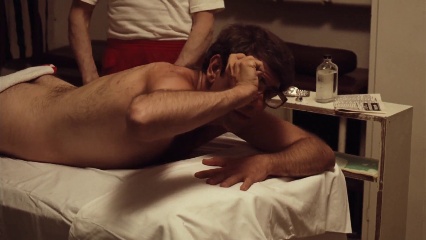}\cutmark
\includegraphics[width=\shotwidth,height=\shotheight,trim=5 5 5 5,clip]{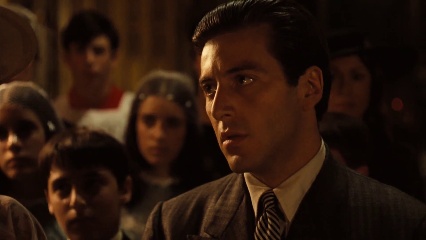}\cutmark
\includegraphics[width=\shotwidth,height=\shotheight,trim=5 5 5 5,clip]{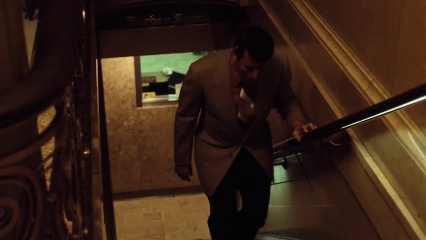}\nocut
\includegraphics[width=\shotwidth,height=\shotheight,trim=5 5 5 5,clip]{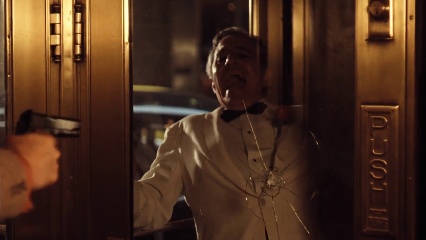}%

\paneltitle{(e) The baptism montage, unified by a continuous soundtrack
and voiceover, is fragmented at nearly every parallel cut.}

\vspace{8pt}

\noindent
\includegraphics[width=\shotwidth,height=\shotheight,trim=5 5 5 5,clip]{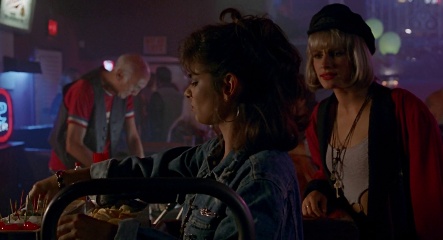}\nocut
\includegraphics[width=\shotwidth,height=\shotheight,trim=5 5 5 5,clip]{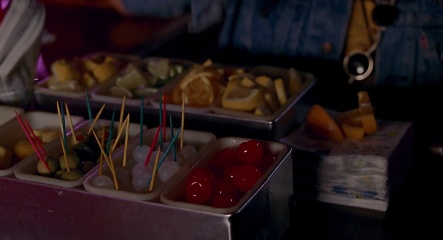}\nocut
\includegraphics[width=\shotwidth,height=\shotheight,trim=5 5 5 5,clip]{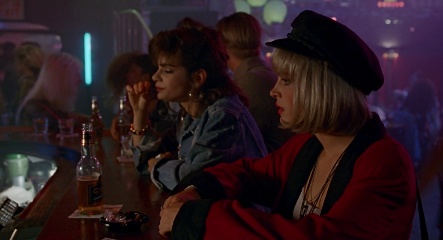}\nocut
\includegraphics[width=\shotwidth,height=\shotheight,trim=5 5 5 5,clip]{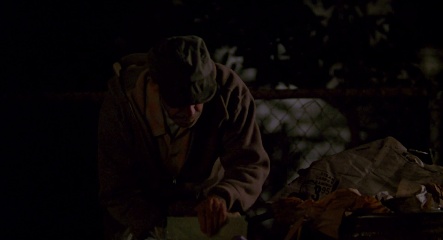}\nocut
\includegraphics[width=\shotwidth,height=\shotheight,trim=5 5 5 5,clip]{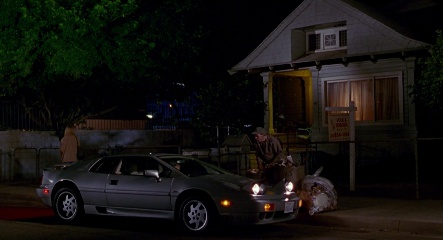}\nocut
\includegraphics[width=\shotwidth,height=\shotheight,trim=5 5 5 5,clip]{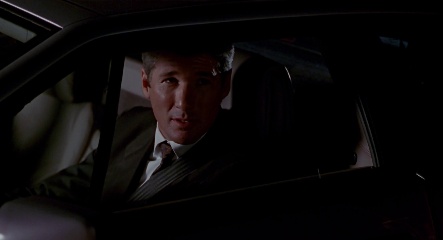}\nocut
\includegraphics[width=\shotwidth,height=\shotheight,trim=5 5 5 5,clip]{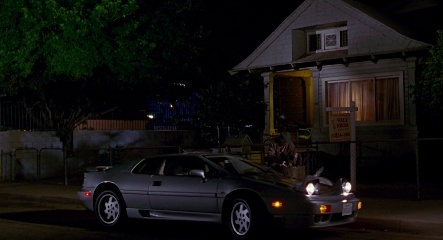}\nocut
\includegraphics[width=\shotwidth,height=\shotheight,trim=5 5 5 5,clip]{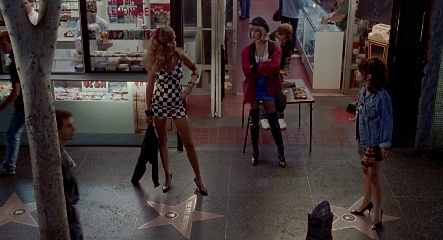}%

\paneltitle{(f) No boundary is annotated at the transition from the bar
interior to Edward's exterior driving sequence.}

\vspace{8pt}

\noindent
\includegraphics[width=\shotwidth,height=\shotheight,trim=5 5 5 5,clip]{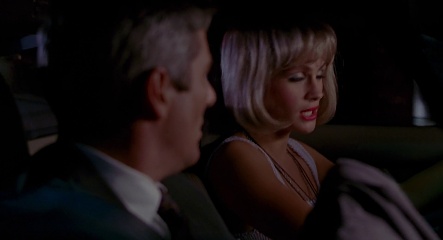}\nocut
\includegraphics[width=\shotwidth,height=\shotheight,trim=5 5 5 5,clip]{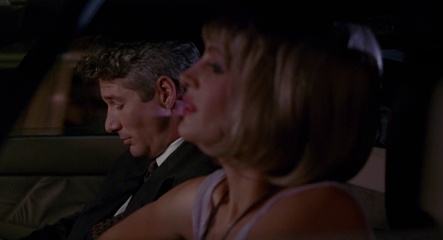}\nocut
\includegraphics[width=\shotwidth,height=\shotheight,trim=5 5 5 5,clip]{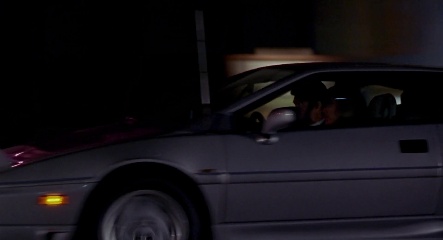}\nocut
\includegraphics[width=\shotwidth,height=\shotheight,trim=5 5 5 5,clip]{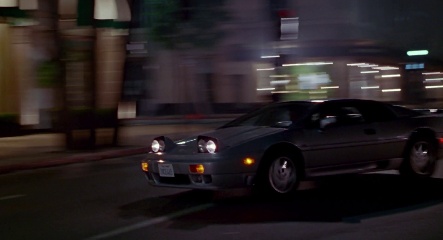}\nocut
\includegraphics[width=\shotwidth,height=\shotheight,trim=5 5 5 5,clip]{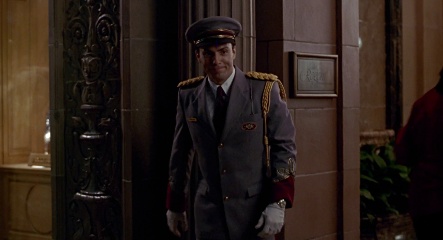}\nocut
\includegraphics[width=\shotwidth,height=\shotheight,trim=5 5 5 5,clip]{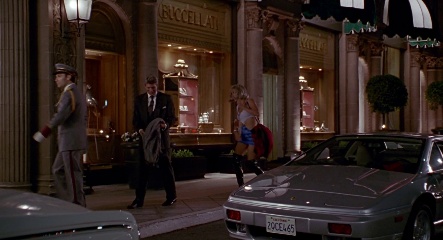}\nocut
\includegraphics[width=\shotwidth,height=\shotheight,trim=5 5 5 5,clip]{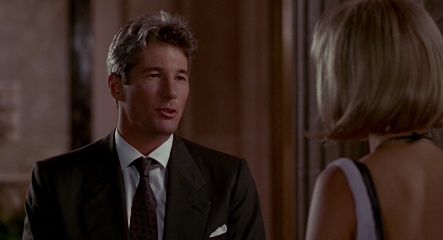}\nocut
\includegraphics[width=\shotwidth,height=\shotheight,trim=5 5 5 5,clip]{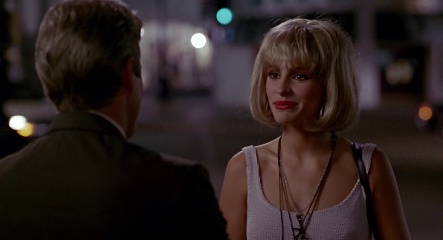}%

\paneltitle{(g) No boundary is annotated where the driving sequence
gives way to the hotel lobby, despite a change in situation and mood.}

\vspace{3pt}

\caption{
\textbf{Qualitative analysis of scene-boundary annotations
in MovieNet-SSeg.} 
Each image represents a shot, arranged in chronological
order from left to right. Red vertical lines indicate
annotated scene boundaries between adjacent shots.
Panels (a)--(c) show false positives and over-segmentation,
(d)--(e) show mishandled complex narrative structures, and
(f)--(g) show missed boundaries.
Examples are drawn from
\textbf{(a)} \textit{Apocalypse Now},
\textbf{(b, c)} \textit{Vertigo},
\textbf{(d)} \textit{Batman Returns},
\textbf{(e)} \textit{The Godfather}, and
\textbf{(f, g)} \textit{Pretty Woman}.
}
\label{fig:movienet_qualitative}

\end{figure*}

\paragraph{SceneVLM.}
Unlike BaSSL, SceneVLM produces few clustered false positives at its F1-optimal threshold but more false negatives. A third of its false negatives immediately follow another ground-truth boundary, a pattern consistent with the consecutive-boundary and short-context errors above. For instance, SceneVLM does not predict the questionable boundaries at the close-up insert in \textit{Apocalypse Now} (\Cref{fig:movienet_qualitative}(a)), the restaurant sequence in \textit{Vertigo} (\Cref{fig:movienet_qualitative}(b)), or the dizziness shot in \textit{Vertigo} (shown in the main paper). Such inconsistencies can therefore unfairly penalise SceneVLM during evaluation.

\section{\datasetnamelong\ Curation}












\begin{figure*}[htbp]
    \centering

\begin{tcolorbox}[
    colback=white,
    colframe=bordergray,
    arc=4mm,
    boxrule=1.2pt,
    top=4pt, bottom=4pt, left=4pt, right=4pt
]
    
    \noindent
    \begin{minipage}[c]{0.75\textwidth}
        \slugline{sluggreen}{EXT. A HOUSE IN THE HOLLYWOOD HILLS - NIGHT}
    \end{minipage}%
    \begin{minipage}[c]{0.25\textwidth}
        \centering
        \color{textgreen}\small\sffamily
        \begin{tikzpicture}[baseline=-0.5ex]
            \draw[-, dashed, line width=0.8pt, textgreen] (0,0) -- (0.8,0);
        \end{tikzpicture}
        \hspace{2pt}\textbf{Slug line}
    \end{minipage}

    \vspace{1.5em}
    
    {\fontfamily{pcr}\selectfont
    \noindent The view of downtown Los Angeles from the enormous, ornate house is extraordinary.  A small outdoor dinner party is in progress.
    
    \vspace{1.5em}
    \noindent A MAGICIAN is entertaining guests.  Playing cards and coins appear and disappear in his nimble hands.
    }

    \vspace{2em}
    \noindent
    \begin{tikzpicture}
        \draw[dashed, color=bordergray, line width=0.8pt] (0,0) -- (\linewidth,0);
    \end{tikzpicture}
    \vspace{2em}

    \noindent
    \begin{minipage}[c]{0.75\textwidth}
        \slugline{slugblue}{INT. HOUSE STUDY - NIGHT}
    \end{minipage}%
    \begin{minipage}[c]{0.25\textwidth}
        \centering
        \color{textblue}\small\sffamily
        \begin{tikzpicture}[baseline=-0.5ex]
            \draw[-, dashed, line width=0.8pt, textblue] (0,0) -- (0.8,0);
        \end{tikzpicture}
        \hspace{2pt}\textbf{Slug line}
    \end{minipage}

    \vspace{1.5em}

    {\fontfamily{pcr}\selectfont
    \noindent EDWARD HARRIS stands at the window, impassively looking down at the party.  Edward is a handsome, well groomed man of around forty.  He looks tired; the kind of fatigue that can't be cured by a night's sleep.
    
    \vspace{1.5em}
    \bgroup
    \centering
    EDWARD\\
    (a murmur)\\
    Left pocket.\par
    \egroup
    \vspace{1.5em}

    \noindent And indeed, down below, the magician pulls the coin from the left pocket of the incredulous WOMAN's silk blazer.  More laughter and applause.
    }

    \vspace{3em}
    
    \noindent
    \sffamily\small
    \begin{tabular}{ll}
        \begin{tikzpicture}[baseline=-0.3ex]
            \filldraw[fill=sluggreen, draw=none, rounded corners=0.5mm] (0,0) rectangle (0.6,0.35);
        \end{tikzpicture} & Scene 1 \\[0.6em]
        \begin{tikzpicture}[baseline=-0.3ex]
            \filldraw[fill=slugblue, draw=none, rounded corners=0.5mm] (0,0) rectangle (0.6,0.35);
        \end{tikzpicture} & Scene  2 
    \end{tabular}

\end{tcolorbox}
\caption{Example of screenplay formatting using slug lines from \textit{Pretty Woman}.}
    \label{fig:script_example}
\end{figure*}

\subsection{Script Collection and Filtering}
\label{app:script-filtering}

We collect publicly available screenplays from the Internet Movie Script Database (IMSDb). Public screenplays do not necessarily reflect the final released versions of films, as scenes may be added, removed, or reordered during production, and dialogue may be revised during filming and editing. In contrast, subtitles generally reflect the dialogue spoken in the released film. We therefore use subtitles as a proxy for the released film and assess script--video consistency by measuring the correspondence between screenplay dialogue and subtitle text. Only screenplay dialogue--subtitle pairs exhibiting sufficient consistency are retained.

\paragraph{Extraction of screenplay dialogue.}
We identify dialogue using character cues, without retaining speaker identities. By default, a cue is a line containing at most 45 characters, with all alphabetic characters uppercase, no commas, no leading parenthesis or trailing colon, and no camera or transition prefix (e.g., \texttt{ANGLE}, \texttt{CLOSE}, \texttt{CUT TO}). For screenplays that do not follow this convention, we select whichever of two alternatives yields more matches: (i)~\emph{inline speech}, consisting of an uppercase character name of at most 31 characters followed by a colon and dialogue (e.g., \texttt{QUI-GON: Tell them we wish to board at once.}); or (ii)~\emph{title-case cues}, consisting of one to three capitalised words (e.g., \textit{Shelby}) that appear as standalone lines at least four times and do not begin with a camera or transition term.

Once a character cue is identified, dialogue begins at the first non-blank line following the cue, or immediately after the colon for inline speech, and continues until the next blank line or a line resembling action text. A line is considered action text if it contains more than twelve words or includes an uppercase word of at least five letters after its first word. The latter condition handles screenplays in which action descriptions immediately follow dialogue without a separating blank line.

\paragraph{Subtitle procurement.}
We pair each screenplay with English subtitles for the corresponding film, obtained from MovieNet~\cite{huang2020movie} when available and from SubDL otherwise.

\paragraph{Dialogue matching.}
To measure the correspondence between screenplay dialogue and subtitles, we first segment subtitle cues and the concatenated dialogue within each screenplay unit into sentences. Sentence boundaries are identified at full stops, question marks, and exclamation marks followed by whitespace. Each sentence is then lowercased, stripped of punctuation, and tokenised using whitespace.

This produces a temporally ordered sequence of subtitle sentences $s_1,\ldots,s_n$ and a sequence of screenplay sentences $c_1,\ldots,c_m$, where each sentence is represented as a multiset of tokens. We quantify sentence similarity using the multiset Jaccard index:
\begin{equation}
    J(s,c) = \frac{|s \cap c|}{|s| + |c| - |s \cap c|},
    \label{eq:jaccard}
\end{equation}
where $|s|$ and $|c|$ denote the respective token counts, and $|s \cap c|$ denotes the number of shared tokens, accounting for multiplicity.

We consider only sentences containing at least three tokens, as shorter utterances are generally too ambiguous to establish reliable correspondences. For each eligible subtitle sentence $s_i$, we identify the screenplay sentence with the highest similarity:
\begin{equation}
    j(i) = \arg\max_j J(s_i,c_j).
\end{equation}
A candidate match is accepted if $J(s_i,c_{j(i)}) \geq 0.25$.

Because independent sentence matching does not preserve temporal order, we subsequently enforce ordering consistency by retaining only the longest strictly increasing subsequence of matched screenplay indices $j(i)$, ordered by subtitle occurrence. This eliminates out-of-order correspondences and prevents multiple subtitle sentences from being assigned to the same screenplay sentence. The retained matches constitute the anchor set $\mathcal{A}$.

\paragraph{Consistency score.}
We quantify script--video consistency using word recall ($\mathrm{WR}$), defined as the proportion of subtitle tokens covered by the retained anchors:
\begin{equation}
    \mathrm{WR} =
    \frac{\sum_{(i,j)\in\mathcal{A}} |s_i \cap c_j|}
         {\sum_{i=1}^{n}|s_i|}.
    \label{eq:wr}
\end{equation}

Based on manual inspection of randomly sampled screenplay--subtitle pairs, we establish three consistency categories:
\begin{itemize}
    \item \emph{Mismatched} ($\mathrm{WR}<0.10$): pairs typically corresponding to an incorrect film or an early screenplay draft;
    \item \emph{Weak} ($0.10\leq\mathrm{WR}<0.25$): pairs generally affected by substantial dialogue revisions or subtitles transcribed from dubbed audio;
    \item \emph{Good} ($\mathrm{WR}\geq0.25$): pairs exhibiting sufficient dialogue correspondence.
\end{itemize}

We retain the 450 films classified as \emph{good} for subsequent processing and use the strong matches between the dialogue in the screenplay and the subtitles as anchors for the alignment as described in \Cref{app:alignment}.

\subsection{Script Parsing and Segmentation}
\label{app:script-parsing}

\paragraph{Slug line parsing.}
We segment each screenplay into an ordered sequence of units using slug lines, which typically specify the location and time of day of a scene (Figure~\ref{fig:script_example}). Each unit comprises a slug line followed by the associated action descriptions and dialogue, extending up to the next detected slug line. Text preceding the first slug line, such as title pages or introductory material, is discarded. Screenplays without detectable slug lines are excluded.

Because screenplay formatting varies considerably across sources, we identify slug lines using the union of several complementary rules:
\begin{enumerate}
    \item Lines beginning with \texttt{INT} or \texttt{EXT}, with or without a trailing period and optionally preceded by a scene number;
    \item Lines containing the spelled-out terms \texttt{INTERIOR} or \texttt{EXTERIOR}, either at the beginning of the line or following a location description (e.g., \texttt{CABIN -- INTERIOR DAY});
    \item Uppercase scene headings preceded by a scene number;
    \item Standalone uppercase lines separated from surrounding text by blank lines.
\end{enumerate}

Transition and continuity markers, such as \texttt{CUT TO:}, \texttt{CONTINUED:}, and \texttt{OMITTED}, are excluded even when accompanied by scene numbers. Since the fourth rule relies primarily on formatting rather than explicit scene-heading terminology, we apply additional constraints to reduce false detections. Specifically, we exclude lines indented to the typical depth of character cues and headings occurring more than six times, as these are more likely to represent character names than scene locations.

For the small number of screenplays in which the preceding rules fail to identify most scene headings, we introduce additional rules to accommodate less common formatting conventions:
\begin{enumerate}
    \setcounter{enumi}{4}
    \item Title-case scene prefixes, such as \texttt{Int.} and \texttt{Ext.};
    \item Combined scene prefixes, such as \texttt{INT./EXT.};
    \item Headings whose final dash-separated component specifies a time of day;
    \item Slug headings appearing immediately after a transition on the same line (e.g., \texttt{Dissolve to: Int.\ office}).
\end{enumerate}

\paragraph{Scene segmentation.}
We use GPT-5.5 with high reasoning effort to group screenplay units into scenes. Each screenplay is presented as an ordered sequence of units, each marked by its index (\texttt{=== SLUG [$i$] ===}) and followed by its full text. Using the prompt in \Cref{fig:seg_prompt}, the model applies the scene definition and boundary rules described above to determine whether each unit begins a new scene or continues the previous one. The prompt guides the model through three steps: assigning a category, applying the default boundary rule, and checking for category-specific overrides. For each unit, the model returns three YAML fields in a fixed order: a category, a one-sentence analysis, and a binary boundary decision. A worked example illustrates montage continuity, uninterrupted dialogue across locations, and a transition to a new scene.

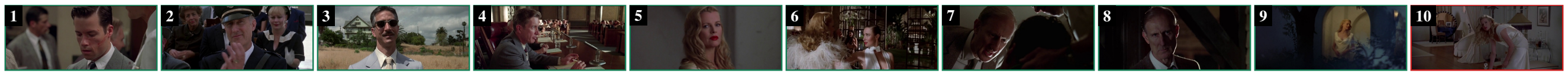
\begin{figure*}[h]
\centering

\def\imgdir{image/montage_fusion_examples/montage_big_fish/frames_one_per_heading}

\definecolor{slugcol}{RGB}{33,102,172}
\definecolor{categorycol}{RGB}{20,125,85}
\definecolor{justcol}{RGB}{155,90,20}
\definecolor{boundarycol}{RGB}{200,30,30}

\ifdefined\fw\else\newlength{\fw}\fi
\setlength{\fw}{\dimexpr\textwidth/7\relax}

\newcommand{\slugtext}[2]{\textcolor{slugcol}{\textbf{#1.}~\textbf{\textsc{#2}}}}
\newcommand{\catmontage}{\textcolor{categorycol}{\textbf{Montage:}}}
\newcommand{\catnarrative}{\textcolor{categorycol}{\textbf{Narrative:}}}
\newcommand{\justification}[1]{\textcolor{justcol}{\emph{#1}}}
\newcommand{\newscene}{\textcolor{boundarycol}{\textbf{New scene.}}~}

\begin{tikzpicture}[
  x=\fw,
  above text/.style={anchor=south west, inner sep=0, align=left, font=\scriptsize},
  below text/.style={anchor=north west, inner sep=0, align=left, font=\scriptsize}
]

  \node[inner sep=0, draw=categorycol, line width=1pt] (f1) at (1-0.5,0)
    {\includegraphics[width=0.96\fw]{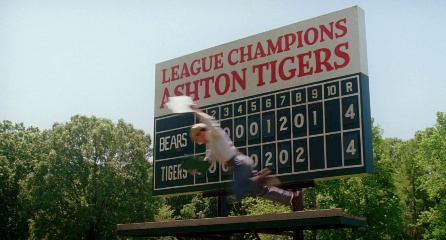}};
  \node[anchor=north west, fill=black, text=white, inner sep=1.5pt, font=\tiny\bfseries]
    at (f1.north west) {1};
  \node[inner sep=0, draw=categorycol, line width=1pt] (f2) at (2-0.5,0)
    {\includegraphics[width=0.96\fw]{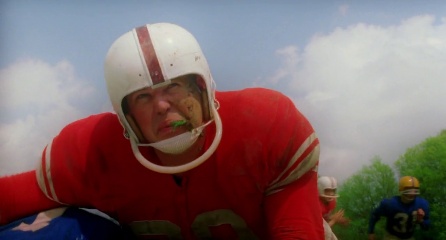}};
  \node[anchor=north west, fill=black, text=white, inner sep=1.5pt, font=\tiny\bfseries]
    at (f2.north west) {2};
  \node[inner sep=0, draw=categorycol, line width=1pt] (f3) at (3-0.5,0)
    {\includegraphics[width=0.96\fw]{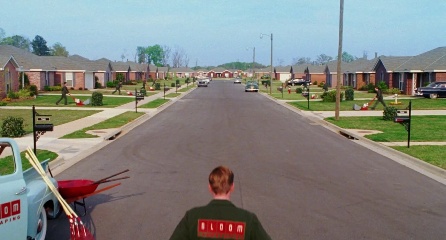}};
  \node[anchor=north west, fill=black, text=white, inner sep=1.5pt, font=\tiny\bfseries]
    at (f3.north west) {3};
  \node[inner sep=0, draw=categorycol, line width=1pt] (f4) at (4-0.5,0)
    {\includegraphics[width=0.96\fw]{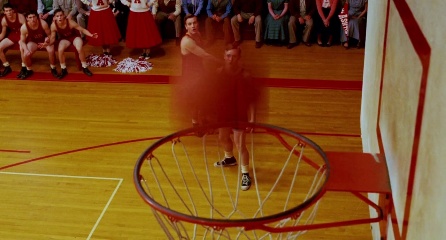}};
  \node[anchor=north west, fill=black, text=white, inner sep=1.5pt, font=\tiny\bfseries]
    at (f4.north west) {4};
  \node[inner sep=0, draw=categorycol, line width=1pt] (f5) at (5-0.5,0)
    {\includegraphics[width=0.96\fw]{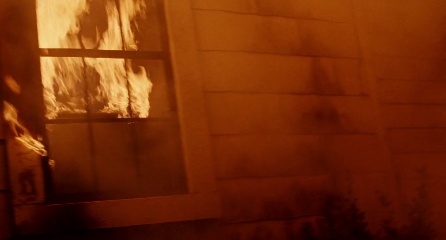}};
  \node[anchor=north west, fill=black, text=white, inner sep=1.5pt, font=\tiny\bfseries]
    at (f5.north west) {5};
  \node[inner sep=0, draw=categorycol, line width=1pt] (f6) at (6-0.5,0)
    {\includegraphics[width=0.96\fw]{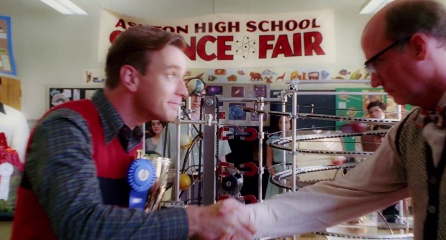}};
  \node[anchor=north west, fill=black, text=white, inner sep=1.5pt, font=\tiny\bfseries]
    at (f6.north west) {6};
  \node[inner sep=0, draw=boundarycol, line width=1pt] (f7) at (7-0.5,0)
    {\includegraphics[width=0.96\fw]{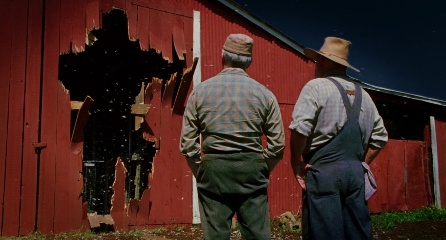}};
  \node[anchor=north west, fill=black, text=white, inner sep=1.5pt, font=\tiny\bfseries]
    at (f7.north west) {7};

\node[above text, text width=1.42\fw] at ([yshift=3pt]f1.north west)
{\newscene\slugtext{1}{ext. baseball field -- day}\\[1pt]
 \catmontage~\justification{This begins a montage of Edward's outsized teenage achievements.}};

\node[above text, text width=1.9\fw] at ([xshift=-0.5\fw,yshift=3pt]f3.north west)
{\slugtext{3}{ext. neighborhood -- day}\\[1pt]
 \catmontage~\justification{Edward's landscaping success is another compressed
 accomplishment within the montage.}};

\node[above text, text width=1.9\fw] at ([xshift=-0.5\fw,yshift=3pt]f5.north west)
{\slugtext{5}{ext. town -- day}\\[1pt]
 \catmontage~\justification{The rescue from a burning house is another brief heroic image
 in the montage.}};

\node[above text, text width=1.45\fw] at ([xshift=-0.5\fw,yshift=3pt]f7.north west)
{\newscene\slugtext{7}{ext. farm -- day}\\[1pt]
 \catnarrative~\justification{The barn damage introduces the new dramatic problem of a giant
 threatening Ashton.}};

\node[below text, text width=1.9\fw] at ([xshift=-0.5\fw,yshift=-3pt]f2.south west)
{\slugtext{2}{ext. school fields -- day}\\[1pt]
 \catmontage~\justification{The football shot continues the same achievement montage.}};

\node[below text, text width=1.9\fw] at ([xshift=-0.5\fw,yshift=-3pt]f4.south west)
{\slugtext{4}{int. basketball court -- day}\\[1pt]
 \catmontage~\justification{The basketball triumph continues the same rapid portrait of
 Edward's local greatness.}};

\node[below text, text width=1.9\fw] at ([xshift=-0.5\fw,yshift=-3pt]f6.south west)
{\slugtext{6}{int. science fair -- day}\\[1pt]
 \catmontage~\justification{The science fair win continues the achievement montage and
 Don's resentment.}};

\end{tikzpicture}

\caption{
Example of screenplay scene segmentation in \emph{Big Fish}.
\textbf{\textcolor{slugcol}{Input (slug lines):}}
Seven numbered screenplay slug lines, each at a different location.
\textbf{\textcolor{categorycol}{Model predictions (categories):}}
The model assigns each slug line a structural category.
\textbf{\textcolor{justcol}{Model explanations (justifications):}}
Headings 2--6 do not start new scenes because each is another image in the montage of
Edward's teenage achievements, whereas heading 7 starts a new scene because it introduces
a new dramatic problem.
\textbf{\textcolor{boundarycol}{Segmentation decision:}}
The model groups slug lines 1--6 into a single scene and identifies slug line 7 as the start
of a new scene, exactly matching human annotation. A location-based rule would split the
montage five times. Two screenplay headings whose scenes are not on screen are omitted, and
the film shows heading 5 after heading 6.
}
\label{fig:sceneseg-bigfish}
\end{figure*}

\begin{figure*}[h]
\centering

\def\imgdir{image/montage_fusion_examples/montage_la_confidential/frames_one_per_heading}

\definecolor{slugcol}{RGB}{33,102,172}
\definecolor{categorycol}{RGB}{20,125,85}
\definecolor{justcol}{RGB}{155,90,20}
\definecolor{boundarycol}{RGB}{200,30,30}

\ifdefined\fw\else\newlength{\fw}\fi
\setlength{\fw}{\dimexpr\textwidth/10\relax}

\newcommand{\slugtext}[2]{\textcolor{slugcol}{\textbf{#1.}~\textbf{\textsc{#2}}}}
\newcommand{\catmontage}{\textcolor{categorycol}{\textbf{Montage:}}}
\newcommand{\catnarrative}{\textcolor{categorycol}{\textbf{Narrative:}}}
\newcommand{\justification}[1]{\textcolor{justcol}{\emph{#1}}}
\newcommand{\newscene}{\textcolor{boundarycol}{\textbf{New scene.}}~}

\begin{tikzpicture}[
  x=\fw,
  above text/.style={anchor=south west, inner sep=0, align=left, font=\scriptsize},
  below text/.style={anchor=north west, inner sep=0, align=left, font=\scriptsize}
]

  \node[inner sep=0, draw=categorycol, line width=1pt] (f1) at (1-0.5,0)
    {\includegraphics[width=0.96\fw]{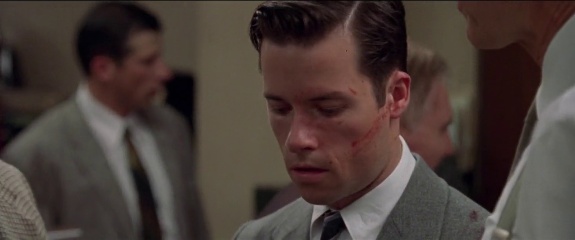}};
  \node[anchor=north west, fill=black, text=white, inner sep=1.5pt, font=\tiny\bfseries]
    at (f1.north west) {1};
  \node[inner sep=0, draw=categorycol, line width=1pt] (f2) at (2-0.5,0)
    {\includegraphics[width=0.96\fw]{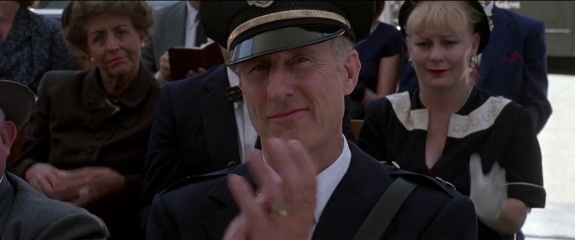}};
  \node[anchor=north west, fill=black, text=white, inner sep=1.5pt, font=\tiny\bfseries]
    at (f2.north west) {2};
  \node[inner sep=0, draw=categorycol, line width=1pt] (f3) at (3-0.5,0)
    {\includegraphics[width=0.96\fw]{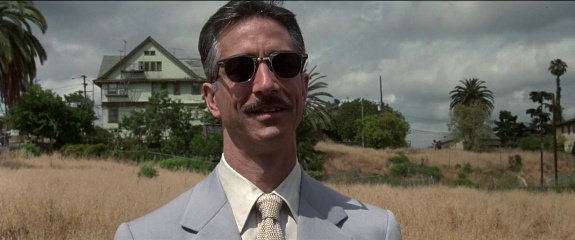}};
  \node[anchor=north west, fill=black, text=white, inner sep=1.5pt, font=\tiny\bfseries]
    at (f3.north west) {3};
  \node[inner sep=0, draw=categorycol, line width=1pt] (f4) at (4-0.5,0)
    {\includegraphics[width=0.96\fw]{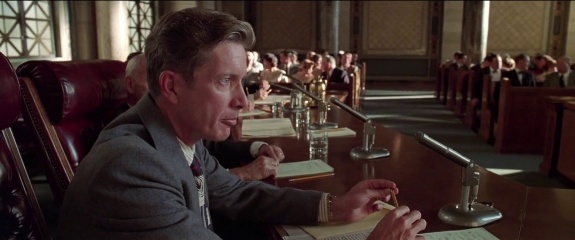}};
  \node[anchor=north west, fill=black, text=white, inner sep=1.5pt, font=\tiny\bfseries]
    at (f4.north west) {4};
  \node[inner sep=0, draw=categorycol, line width=1pt] (f5) at (5-0.5,0)
    {\includegraphics[width=0.96\fw]{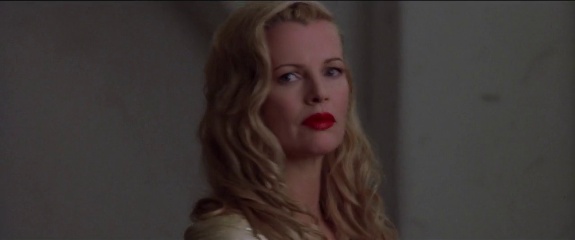}};
  \node[anchor=north west, fill=black, text=white, inner sep=1.5pt, font=\tiny\bfseries]
    at (f5.north west) {5};
  \node[inner sep=0, draw=categorycol, line width=1pt] (f6) at (6-0.5,0)
    {\includegraphics[width=0.96\fw]{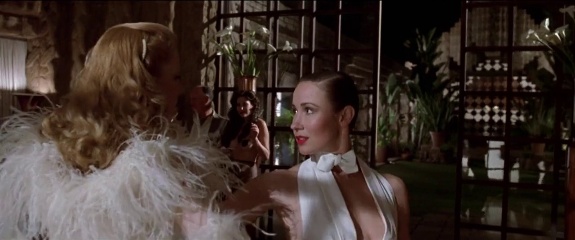}};
  \node[anchor=north west, fill=black, text=white, inner sep=1.5pt, font=\tiny\bfseries]
    at (f6.north west) {6};
  \node[inner sep=0, draw=categorycol, line width=1pt] (f7) at (7-0.5,0)
    {\includegraphics[width=0.96\fw]{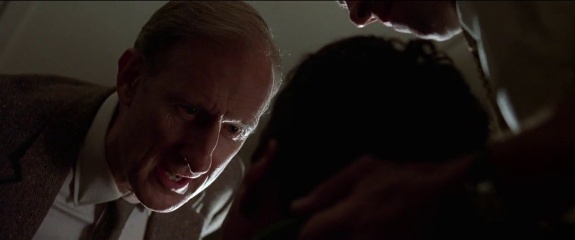}};
  \node[anchor=north west, fill=black, text=white, inner sep=1.5pt, font=\tiny\bfseries]
    at (f7.north west) {7};
  \node[inner sep=0, draw=categorycol, line width=1pt] (f8) at (8-0.5,0)
    {\includegraphics[width=0.96\fw]{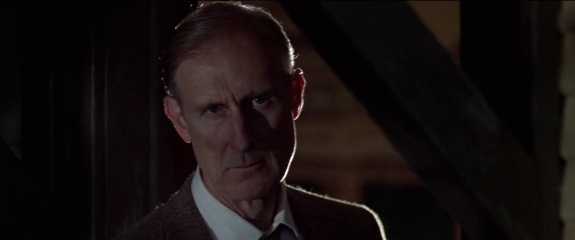}};
  \node[anchor=north west, fill=black, text=white, inner sep=1.5pt, font=\tiny\bfseries]
    at (f8.north west) {8};
  \node[inner sep=0, draw=categorycol, line width=1pt] (f9) at (9-0.5,0)
    {\includegraphics[width=0.96\fw]{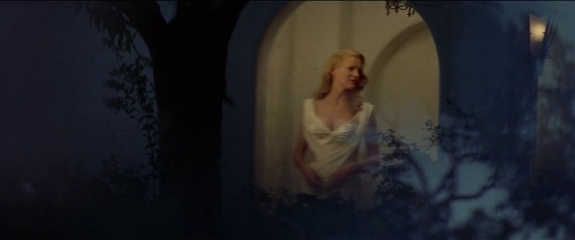}};
  \node[anchor=north west, fill=black, text=white, inner sep=1.5pt, font=\tiny\bfseries]
    at (f9.north west) {9};
  \node[inner sep=0, draw=boundarycol, line width=1pt] (f10) at (10-0.5,0)
    {\includegraphics[width=0.96\fw]{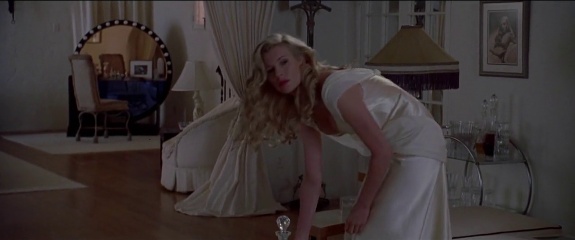}};
  \node[anchor=north west, fill=black, text=white, inner sep=1.5pt, font=\tiny\bfseries]
    at (f10.north west) {10};

\node[above text, text width=1.42\fw] at ([yshift=3pt]f1.north west)
{\newscene\slugtext{1}{int. city hall detective bureau -- night}\\[1pt]
 \catmontage~\justification{A new Los Angeles aftermath montage begins with Exley's bloody
 return to City Hall.}};

\node[above text, text width=1.9\fw] at ([xshift=-0.5\fw,yshift=3pt]f3.north west)
{\slugtext{3}{ext. orange grove (anaheim) -- day}\\[1pt]
 \catmontage~\justification{The Anaheim orange-grove development image continues the same
 Los Angeles montage.}};

\node[above text, text width=1.9\fw] at ([xshift=-0.5\fw,yshift=3pt]f5.north west)
{\slugtext{5}{ext. 1736 wilcox (lynn bracken's) -- night}\\[1pt]
 \catmontage~\justification{Bud watching Lynn from his car is an emotional beat within the
 ongoing montage.}};

\node[above text, text width=1.9\fw] at ([xshift=-0.5\fw,yshift=3pt]f7.north west)
{\slugtext{7}{int. victory motel -- room 5 -- night}\\[1pt]
 \catmontage~\justification{The Victory Motel strong-arm session continues the montage
 despite its violence.}};

\node[above text, text width=1.9\fw] at ([xshift=-0.5\fw,yshift=3pt]f9.north west)
{\slugtext{9}{int. bud's packard -- 1736 wilcox (lynn's) -- dawn}\\[1pt]
 \catmontage~\justification{Bud watching Lynn at dawn concludes the montage as the song
 ends.}};

\node[below text, text width=1.9\fw] at ([xshift=-0.5\fw,yshift=-3pt]f2.south west)
{\slugtext{2}{ext. city hall steps -- day}\\[1pt]
 \catmontage~\justification{Exley's medal ceremony remains part of the montage of public
 consequences and image-making.}};

\node[below text, text width=1.9\fw] at ([xshift=-0.5\fw,yshift=-3pt]f4.south west)
{\slugtext{4}{int. city hall -- city council chamber -- day}\\[1pt]
 \catmontage~\justification{The council-chamber blackmail payoff continues the same montage
 thread around Patchett's influence.}};

\node[below text, text width=1.9\fw] at ([xshift=-0.5\fw,yshift=-3pt]f6.south west)
{\slugtext{6}{int. beverly hills house -- night}\\[1pt]
 \catmontage~\justification{The Beverly Hills party with Patchett and his look-alike women
 remains in the same montage.}};

\node[below text, text width=1.9\fw] at ([xshift=-0.5\fw,yshift=-3pt]f8.south west)
{\slugtext{8}{ext. victory motel -- night}\\[1pt]
 \catmontage~\justification{Bud fleeing the Victory Motel is still part of the same montage
 progression.}};

\node[below text, text width=1.45\fw] at ([xshift=-0.5\fw,yshift=-3pt]f10.south west)
{\newscene\slugtext{10}{int. 1736 wilcox (lynn's) -- living room -- dawn}\\[1pt]
 \catnarrative~\justification{After the montage ends, Lynn cleaning up and answering the
 knock begins a new real-time scene.}};

\end{tikzpicture}

\caption{
Example of screenplay scene segmentation in \emph{L.A.\ Confidential}.
\textbf{\textcolor{slugcol}{Input (slug lines):}}
Ten numbered screenplay slug lines spanning day and night across Los Angeles.
\textbf{\textcolor{categorycol}{Model predictions (categories):}}
The model assigns each slug line a structural category.
\textbf{\textcolor{justcol}{Model explanations (justifications):}}
Headings 2--9 do not start new scenes because they continue the aftermath montage, which
runs under a single song, whereas heading 10 starts a new scene that plays out in real time.
\textbf{\textcolor{boundarycol}{Segmentation decision:}}
The model groups slug lines 1--9 into a single scene and identifies slug line 10 as the start
of a new scene, matching human annotation to within one shot. A location-based rule would
split the montage eight times. Frames are shown in screenplay order. The film reorders the
montage, showing heading 4 before heading 3, and it stages the groundbreaking of heading 3 as
a freeway project rather than an orange grove. Five screenplay headings whose scenes do not
appear in the film are omitted.
}
\label{fig:sceneseg-laconfidential}
\end{figure*}

The first unit of each screenplay is always treated as a scene boundary, while units without a valid boundary decision are treated as continuations. Consecutive units between boundaries are grouped into scenes. To preserve long-range narrative context, we process each screenplay in a single request whenever possible (median length $\approx$53K tokens). Screenplays exceeding our 100K-token input budget are split into consecutive chunks with a 10-unit overlap. \Cref{fig:sceneseg-bigfish,fig:sceneseg-laconfidential} illustrate representative segmentation decisions.

\begin{figure*}[h]
\centering
\begin{tcolorbox}[promptbox, colback=sysblue!4, colframe=sysblue,
                  title={System prompt}]
\setlength{\columnsep}{12pt}
\setlist{nosep, leftmargin=*, itemsep=1pt}
\begin{multicols}{2}

You are an expert script supervisor and AI data annotator. Your task is to segment a movie
script into distinct narrative scenes by analyzing screenplay headings (sluglines) in the
context of the surrounding script text.

\smallskip
\textbf{Definition of a Scene.} A scene is a continuous span of dramatic action occurring
in continuous time, centered on the same immediate dramatic situation and typically in the
same location.

\smallskip
\textbf{Step 1: Assign a Category.} First, label each slug with exactly ONE category
describing the dominant form of the scene it heads. Choose ONLY from the closed list below.
Do not invent new categories. Because a scene can plausibly fit more than one category
(e.g.\ a montage that contains dialogue), apply the categories in PRIORITY ORDER and assign
the FIRST one that applies:
\begin{enumerate}
  \item \textit{montage} --- A series of brief shots that compress time or space, often
        spanning multiple locations or moments (frequently signaled by ``MONTAGE'' or
        ``SERIES OF SHOTS'').
  \item \textit{intercut} --- Cross-cutting between two or more threads that form one
        connected sequence (e.g.\ a phone call between two locations, parallel simultaneous
        action). Signaled by ``INTERCUT'', ``CROSS-CUT'', or ``CONTINUOUS'' cutting between
        settings.
  \item \textit{action} --- Driven primarily by physical action: fights, chases, escapes,
        stunts, or movement-heavy sequences with little sustained conversation.
  \item \textit{dialogue} --- Driven primarily by conversation between characters.
  \item \textit{transition} --- A dream, flashback, fantasy, or other shift in the
        framing/reality of the narrative rather than a normal continuation of the present
        timeline.
  \item \textit{narrative} --- DEFAULT / catch-all. A standard scene that advances the plot
        in a linear fashion and is not clearly dominated by any category above (e.g.\ a mix
        of light action and conversation, or a plot beat that is neither a full dialogue
        nor an action sequence). Use this whenever none of categories 1--5 clearly applies.
\end{enumerate}
The category you assign in this step tells you which override to check in Step 3
(montage $\rightarrow$ Montage Override, intercut $\rightarrow$ Intercut Override,
action $\rightarrow$ Action-Specific Exception).

\smallskip
\textbf{Step 2: Apply the Default Rule.} Classify the slugline as a NEW SCENE (``yes'') if
there is a change in ANY of the following:
\begin{enumerate}
  \item Location --- the primary setting changes.
  \item Time --- a meaningful discontinuity in time occurs (e.g., LATER, FLASHBACK).
  \item Dramatic Situation --- the immediate objective, conflict, or focus changes.
\end{enumerate}

\smallskip
\textbf{Step 3: Apply the Overrides.} If an override applies, do NOT create a scene
boundary (``no'') even if the default rule would normally create one.
\begin{enumerate}
  \item \textbf{Montage Override.} Treat an entire montage as a single scene. Create a new
        scene only after the montage clearly ends and a new dramatic situation begins.
  \item \textbf{Intercut Override.} Treat intercut or cross-cut sequences as a single scene
        when they depict one connected dramatic sequence. Examples: phone conversations,
        simultaneous rescue operations, coordinated attacks, parallel actions serving the
        same immediate objective. Do not create scene boundaries between the intercut
        portions. Create a new scene only after the connected sequence clearly ends.
  \item \textbf{Action-Specific Intercut Exception.} For action, fighting, and chase
        sequences only, do not create a new scene merely because the script returns to a
        thread that was shown earlier. Mark the slugline as ``yes'' only when the returned
        thread has become a sustained dramatic unit of its own, meaning it contains one or
        more of the following:
        \begin{itemize}
          \item \textit{Sustained dialogue:} at least one full back-and-forth exchange that
                continues beyond a brief reaction, shout, or single line.
          \item \textit{Independent dramatic goal:} the thread now has its own immediate
                objective, conflict, or obstacle, separate from the surrounding action.
          \item \textit{Meaningful development:} the thread introduces a new decision,
                revelation, reversal, escalation, or tactical shift.
          \item \textit{Extended continuation:} the thread runs long enough to function as
                a distinct local beat rather than a momentary cutaway.
          \item \textit{Distinct resumption after absence:} the script returns to the
                thread after a long interruption and the thread now plays as its own scene.
        \end{itemize}
        \textit{What does not count:} a brief cut back to the thread; a single shout,
        reaction, or command; a short action beat; a momentary camera or location return;
        a quick pickup of the same fight or chase without new dramatic development.\\
        \textit{Important distinction:} Brief action return or action beat = continuation
        (``no''). Returned action thread with sustained dialogue or its own dramatic focus
        = new scene (``yes'').
\end{enumerate}
\textit{Note:} The category from Step 1 is a descriptive label. Selecting the montage or
intercut category does not by itself force a ``no''; the corresponding override applies
only when its conditions above are actually met.

\smallskip
\textbf{Output Format.} You must output the results in valid YAML format containing a
single primary key \texttt{final\_output}. Under \texttt{final\_output}, each slug number
maps to an object with exactly three keys, IN THIS ORDER: \texttt{category} (one label from
the closed list above), \texttt{analysis} (a brief 1-sentence diagnostic explaining your
boundary logic), and \texttt{boundary} (the strict yes/no token). Always keep this order so
you name the category, reason, then decide the boundary. Do not add markdown headers,
markdown code blocks, or conversational filler outside of the raw YAML structure.

\smallskip

\textbf{Example}\\
\textit{Input:}
\begin{lstlisting}[style=promptex]
--- SEGMENT THESE ---
=== SLUG [40] ===
EXT. CITY STREETS - DAY (MONTAGE)
A series of quick shots showing Detective Miller chasing leads across town.
1. Miller questions a street vendor.
2. Miller reviews security footage in a tech kiosk.
The montage speeds up, showing faces blurring past...
=== SLUG [41] ===
INT. POLICE STATION - NIGHT
Miller sits heavily at his desk, staring at a corkboard. His partner, Jones, walks in.
JONES: "We got a hit on the fingerprint."
MILLER: "Tell me it's him."
They walk together out the door and into—
=== SLUG [42] ===
INT. CORRIDOR - CONTINUOUS
They keep walking briskly down the narrow hallway, not breaking their conversation.
JONES: "Matches a guy named Smith. Left a partial on the glass."
We DISSOLVE from the bright hallway lights to a spinning disco ball in—
=== SLUG [43] ===
INT. NIGHTCLUB - NIGHT
The music blasts over a packed dance floor.
\end{lstlisting}
\textit{Output:}
\begin{lstlisting}[style=promptex]
final_output:
  40:
    category: montage
    analysis: "A MONTAGE of quick shots across town; starts the evaluation chunk as a new scene."
    boundary: yes
  41:
    category: dialogue
    analysis: "The city-wide montage expired because the script returned to a specific room with real-time character dialogue."
    boundary: yes
  42:
    category: dialogue
    analysis: "No new dramatic situation arises; characters move seamlessly into the adjacent hallway continuing the same conversation."
    boundary: no
  43:
    category: narrative
    analysis: "A standard plot-advancing scene with no dialogue or action focus; a visual DISSOLVE between distinct locations dictates a new scene boundary."
    boundary: yes
\end{lstlisting}

\end{multicols}
\end{tcolorbox}

\vspace{-2pt}
\begin{tcolorbox}[promptbox, colback=userorange!6, colframe=userorange!90!black,
                  title={User message}]
For each of the following \texttt{\{n\_slugs\}} screenplay slugs, assign its category,
write a brief 1-sentence analysis explaining your reasoning, then classify it as a scene
boundary (yes) or a continuation (no). Output your evaluation strictly in the defined YAML
format structure (category, analysis, boundary per slug), containing nothing else.

\smallskip
\texttt{--- SEGMENT THESE ---}\\
\texttt{\{chunk\_text\}}
\end{tcolorbox}

\caption{Prompt for script segmentation. The system message (blue) defines a scene, gives
the three-step decision procedure and the output format, and includes one worked example.
The user message (orange) holds the screenplay units: \texttt{\{chunk\_text\}} lists each
unit's full text under a \texttt{=== SLUG [$i$] ===} header, and \texttt{\{n\_slugs\}} is
the number of units.}
\label{fig:seg_prompt}
\end{figure*}

\subsection{Video Processing}
\label{sec:videoproc}
\paragraph{Shot detection.}
We formulate scene segmentation as boundary prediction over shots and therefore first divide each film into shots. For the 100 MovieNet films, we use the released shot lists and keyframes, which also serve as the basis for the human annotations, \datasetname\ labels, and prior baselines. For the remaining films, we apply the shot detector released by MovieNet  with default settings to maintain consistency across the dataset. Following MovieNet, we represent each shot with three keyframes sampled at its quarter points. We decode these frames from the video and resize them to a height of 240 pixels while preserving the aspect ratio, matching MovieNet's released keyframes.

Because MovieNet's detector relies heavily on hue and saturation changes, it misses most cuts in black-and-white footage. For the 17 black-and-white films, we instead use PySceneDetect's content detector with luminance-only detection (\texttt{luma\_only}), using default settings without additional tuning.

\begin{figure*}[h]
\centering\scriptsize
\setlength{\tabcolsep}{3pt}
\begin{tabular}{@{}p{0.32\textwidth}p{0.32\textwidth}p{0.32\textwidth}@{}}
\includegraphics[width=\linewidth]{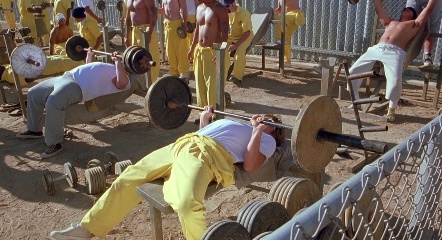} &
\includegraphics[width=\linewidth]{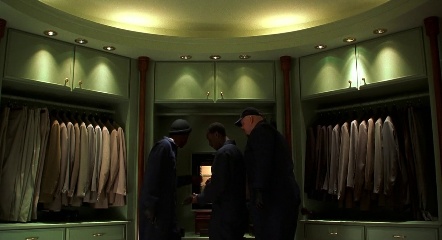} &
\includegraphics[width=\linewidth]{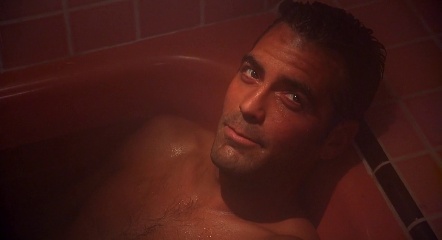} \\
\textit{Inmates in a prison yard are engaged in various physical activities, with some
lifting weights and others resting or observing.} &
\textit{Three men are gathered in a room filled with hanging suits, seemingly engaged in a
serious conversation. The lighting is subdued, casting a somber mood over the scene.} &
\textit{A shirtless man is seen in a bathtub, surrounded by red-tiled walls. The lighting
casts a warm hue over the scene, highlighting the man's features and the texture of the
tiles.} \\
\end{tabular}
\caption{Keyframe captions generated by MiniCPM-V-2.6 for three shots of
\textit{Out of Sight} (1998). Captions describe setting, people, and lighting.}
\label{fig:caption_examples}
\end{figure*}

\subsection{Alignment of Scripts and Videos}

\label{app:alignment}
\paragraph{Shot descriptions.}
We caption the three keyframes of each shot using MiniCPM-V-2.6~\cite{yao2024minicpmvgpt4vlevelmllm} with greedy decoding and the prompt \emph{``Caption this movie frame in one or two sentences. Output only the caption text, no introduction.''} Figure~\ref{fig:caption_examples} shows examples. Each shot is also assigned the subtitle sentences whose time spans overlap it, with sentences spanning multiple shots repeated for each, following MovieNet's annotation procedure.

For the MovieNet films, we use the subtitles already synchronized to their shots. For the remaining films, we obtain human-written subtitles from SubDL. Because these subtitles may correspond to different releases, their timestamps can exhibit constant offsets or substantial drift due to frame-rate differences. We therefore retain the subtitle text but realign its timing using the film's audio. WhisperX~\cite{bain2022whisperx} first transcribes each film. Rare word 4-grams occurring exactly once in both the subtitles and transcript serve as anchors, from which we fit an offset curve to account for constant shifts, gradual drift, and discontinuities caused by differences between releases. Each subtitle cue is then shifted according to this curve and, where matching words are found, snapped to their timestamps in the transcript.

\paragraph{LLM alignment.}
The anchors described in \Cref{app:script-filtering} divide each film into windows of shots and corresponding screenplay units. We greedily merge consecutive windows while keeping the estimated length within 200K tokens. Adjacent windows overlap by two shots and two screenplay units to provide context at their boundaries. Each window is processed by GPT-5.5 with medium reasoning effort using the prompt in \Cref{fig:align_prompt}. The model receives indexed shots with their three captions and subtitles, alongside indexed screenplay units with their slug lines and full text, and returns one screenplay-unit index per shot. The resulting assignments may map non-adjacent shots to the same unit; the scene generation step in \Cref{sec:postprocessing} converts them into a contiguous scene partition.

\begin{figure*}[t]
\centering
\begin{tcolorbox}[promptbox, colback=sysblue!4, colframe=sysblue, title={System message}]
\setlength{\columnsep}{12pt}
\setlist{nosep, leftmargin=*, itemsep=1pt}
\begin{multicols}{2}
You are a film alignment expert. Your task: assign every video shot in a window to the
screenplay slug line it belongs to.

\smallskip
\textbf{Inputs.}\\
SHOTS --- a consecutive window of video shots. Each shot contains:
\begin{itemize}
  \item A 4-digit zero-padded shot number.
  \item Caption 1 / 2 / 3 --- image descriptions for three keyframes sampled from the shot.
  \item Subtitles --- dialogue spoken during the shot (may be absent).
\end{itemize}
SLUGS --- an ordered list of screenplay slug entries. Each entry has:
\begin{itemize}
  \item A slug index and an INT./EXT. slugline (location + time of day).
  \item The raw screenplay text beneath it: action lines and dialogue.
\end{itemize}

\smallskip
\textbf{What a slug is.} A slug (scene heading) marks one continuous scene at a single
location and time. Many consecutive shots can belong to the same slug.

\smallskip
\textbf{How to decide.} Use all available evidence, in rough priority order:
\begin{enumerate}
  \item DIALOGUE MATCH --- if subtitle text closely matches a line in the slug's screenplay
        text, that shot almost certainly belongs to that slug.
  \item VISUAL MATCH --- the captions should describe the same setting, objects, or
        characters mentioned in the slug's action lines.
  \item MONOTONE --- slug assignments must be non-decreasing. Once shot N is assigned to
        slug K, every subsequent shot must be assigned to K or higher. Never go backward
        through the slug list.
  \item VALID SLUGS ONLY --- only assign slug indices that appear in the list provided. Do
        not invent intermediate slug numbers or skip entries.
\end{enumerate}

\columnbreak
\textbf{Output format.} One line per shot, in ascending shot order:
\texttt{XXXX: Y}\\
\texttt{XXXX} --- zero-padded 4-digit shot index\\
\texttt{Y} --- slug index (a plain integer from the slug list)

\smallskip
Example (slug indices 42--46 in this chunk):
\begin{lstlisting}[style=promptex]
0081: 42
0082: 42
0083: 43
0084: 44
0085: 44
0086: 45
0087: 46
\end{lstlisting}
CRITICAL: use the exact integer shown in the [N] brackets of each slug heading. Do NOT use
1-based positions. Do NOT invent numbers outside the provided range.

\smallskip
Return ONLY those lines --- no headers, no explanations, no markdown, no blank lines between
entries.
\end{multicols}
\end{tcolorbox}

\vspace{-2pt}
\begin{tcolorbox}[promptbox, colback=userorange!6, colframe=userorange!90!black,
                  title={User message}]
\texttt{\{shots\_text\}}\quad\texttt{\{slugs\_text\}}

\smallskip
Valid slug indices for this chunk: \texttt{\{slug\_range\}}

\smallskip
Assign every shot above to one of the slug indices listed above (use the number shown in
the [N] bracket of each slug heading). Output one line per shot: \texttt{shot\_idx: slug\_idx}


\end{tcolorbox}
\caption{Prompt for shot-to-script alignment. The system message (blue) describes the inputs,
the evidence to use, and the output format. The user message (orange) holds one window: each
shot with its three keyframe captions and subtitles, then each screenplay unit with its index,
slug line, and text. The bottom of the orange box illustrates this format.}
\label{fig:align_prompt}
\end{figure*}

\subsection{Alignment Post-processing}
\label{sec:postprocessing}

The initial shot-to-unit alignment may assign shots belonging to the same narrative scene to disjoint video intervals. We map each predicted slug-line unit to its scene label and refine the assignments so that each scene occupies a single contiguous shot interval. 
\paragraph{Local alignment refinement.}
For each fragmented scene, we define a repair region spanning its first to last assigned shot, extended by two shots on either side. Overlapping regions are merged, while shots outside these regions retain their original assignments. Within each region, candidate scenes comprise those already assigned to its shots, those immediately preceding or following the region, and those associated with dialogue matches within three shots.

For each shot $t$ and candidate scene $k$, we compute a score by weighing the following evidence:
\begin{itemize}
    \item \textbf{LLM assignment :} The aligner (\Cref{app:alignment}) assigns $t$ to a screenplay unit belonging to $k$.
    \item \textbf{Dialogue match:} A subtitle sentence at $t$ matches a screenplay sentence in $k$, according to the order-consistent dialogue matches (anchors) ($J \geq 0.3$).
    \item \textbf{Nearby dialogue match:} Such a match to $k$ occurs within three shots of $t$.
    \item \textbf{Neighbour agreement:} Each of the up to six neighbouring shots within three shots of $t$ that the aligner assigns to $k$.
    \item \textbf{Current label :} The current scene label of $t$ is $k$, favouring unchanged assignments in ties.
\end{itemize}

The weights favour direct dialogue evidence while preserving locally consistent assignments. We then use a CP-SAT solver to maximise the total score, subject to the constraint that each scene occupies a single contiguous interval.

\paragraph{Final annotation generation.}
Screenplay slug lines without assigned shots are discarded. The remaining assignments define contiguous scene intervals, with boundaries placed at the final shot of each scene. Post-processing changes only 0.1\% of shot assignments and converges within two iterations, indicating that the initial LLM alignment already largely satisfies temporal contiguity.

\section{Scene Segmentation Methods and Reproduction Details}
\label{app:reproduction}

We reproduce six scene segmentation baselines: BaSSL \citep{mun2022boundary}, SceneVLM \citep{berman2026scenevlmmultimodalvideoscene}, ShotCoL \citep{SHOTCol}, MEGA \citep{sadoughi2023megamultimodalalignmentaggregation}, TranS4mer \citep{islam2023efficient}, and LGSS \citep{rao2020localtoglobalapproachmultimodalmovie}. For each, we summarise the method, our implementation, and any deviations from the original setup.

\paragraph{BaSSL.}
BaSSL \citep{mun2022boundary} learns contextual relations between neighbouring shots through boundary-aware self-supervised pretraining. Each shot is encoded by a ResNet-50 \cite{He2015} applied to its three key frames, giving a 2048-d shot feature. A contextual relation network (CRN), a two-layer Transformer encoder with 768-d hidden states, then processes a 17-shot window centred on the candidate shot. A linear boundary head reads the CRN's output token at the centre position. During pretraining, pseudo-boundaries are found with dynamic time warping and used in four tasks: shot-scene matching, contextual group matching, pseudo-boundary prediction, and masked shot modelling. We use the official implementation and initialise from the authors' 40-epoch checkpoint, pretrained on 1,000 MovieNet movies. Following the original training procedure, we fine-tune the CRN and boundary head on the 318 movies of MovieNet-SSeg. Our reproduction achieves 0.5726 AP, closely matching the reported 0.5740 on MovieNet-SSeg. The input to the boundary head, the 768-d centre-shot output of the CRN, serves as BaSSL's shot embedding in Section~\ref{sec:fusion}.

\paragraph{SceneVLM.}
SceneVLM \citep{berman2026scenevlmmultimodalvideoscene} casts scene segmentation as visual question answering with Qwen2.5-VL-7B \cite{qwen2.5-VL}. Each shot is represented by sampled frames, its subtitles, and actor metadata, interleaved in a single prompt. The model sees a 20-shot context and must answer, for each of the central 10 shots, whether a new scene begins there. It does so with a constrained \texttt{Yes}/\texttt{No} token at a fixed answer position per shot. As no public implementation is available, we reimplement the method following the paper and fine-tune with LoRA for four epochs. Following the original work, boundary confidence is the softmax over the \texttt{Yes} and \texttt{No} logits at that position. We obtain 0.6456 AP, compared with the reported 0.6680 on MovieNet-SSeg. We also note a discrepancy between the MovieNet-SSeg annotations released by the MovieNet authors and those linked by the BaSSL authors: fewer than 1\% of labels differ, yet the choice of version shifts SceneVLM's AP by approximately 2 points. The 3584-d decoder hidden state at the shot's answer position, from which the \texttt{Yes}/\texttt{No} logits are read, serves as SceneVLM's shot embedding in Section~\ref{sec:fusion}.

\paragraph{ShotCoL.}
ShotCoL \citep{SHOTCol} learns shot representations by contrastive learning. The most visually similar neighbouring shot is the positive, and randomly sampled shots are the negatives. The original protocol freezes the pretrained encoder and trains an MLP on the concatenated features of the four shots surrounding each candidate boundary. We instead adopt the reimplementation released with BaSSL \citep{mun2022boundary}. It keeps nearest-neighbour positive sampling for pretraining a ResNet-50 shot encoder (2048-d). It then fine-tunes the same CRN and boundary head as BaSSL (a two-layer, 768-d Transformer over a 17-shot window) on the frozen features. ShotCoL and BaSSL therefore differ only in how the shot encoder is pretrained. We obtain 0.5163 AP on the test set of MovieNet-SSeg, consistent with the 0.5117 reported by the BaSSL authors for the same reimplementation. The input to the boundary head, the 768-d centre-shot output of the CRN, serves as BaSSL's shot embedding in Section~\ref{sec:fusion}.

\paragraph{MEGA.}
MEGA \citep{sadoughi2023megamultimodalalignmentaggregation} fuses several shot-level feature streams over a 17-shot window. For scene segmentation it uses three visual streams: BaSSL, Places, and CLIPmovie. Each stream is projected to 768-d and processed by its own transformer blocks. An alignment positional encoding keeps the streams temporally registered, and a small set of bottleneck fusion tokens exchanges information between streams at the same temporal position. The three 768-d stream outputs at the centre shot are concatenated and passed to a linear boundary head. We reimplement MEGA following the architecture and training procedure described in the paper. $CLIP_{movie}$ is obtained by fine-tuning CLIP ViT-B/32 \cite{radford2021learningtransferablevisualmodels} on an IMDb-derived dataset (1.6M images from 31.3K titles), so we substitute the standard pretrained CLIP ViT-B/32 and keep all other components unchanged. Our reproduction achieves 0.5456 AP on the test set of MovieNet-SSeg, compared with 0.5859 reported for the full model. MEGA's shot embedding in \Cref{sec:fusion} is the head's input: the 2304-d ($3\times768$) concatenation of the fused streams at the centre shot.

\paragraph{TranS4mer.}
TranS4mer \citep{islam2023efficient} models short- and long-range temporal dependencies over a window of 25 neighbouring shots, with three key frames sampled per shot. Its shot encoder is a ViT-S whose blocks are replaced by S4A blocks. Each S4A block combines self-attention over the patch tokens of a shot (intra-shot modelling) with a state-space layer across the shots of the window (inter-shot modelling). The encoder is pretrained with BaSSL's self-supervised pretext tasks. The paper describes an end-to-end model whose per-shot tokens feed the boundary head directly. The official code released by the authors instead follows BaSSL's two-stage protocol. The pretrained encoder is run once over each 25-shot window to produce 384-d shot tokens, which are cached and kept frozen. Only a BaSSL-style CRN (a two-layer, 768-d Transformer) and the boundary head are fine-tuned on top of them. The end-to-end path is not functional in the released code, so we follow the two-stage protocol. The released code also departs from the paper's stated settings (window length, frames per shot, pretraining epochs and losses, and fine-tuning hyperparameters); we restore the paper's values where they are given. The paper specifies Gated S4 (GS4) \cite{mehta2022longrangelanguagemodeling} for the inter-shot module and reports 0.6078 AP on the test set of MovieNet-SSeg, but the released GS4 option instantiates no inter-shot module at all. Our implementation of GS4 following the paper was numerically unstable during training, so we use the S4 variant and obtain 0.5015 AP on MovieNet-SSeg. The shot embedding used in \Cref{sec:fusion} is the 768-d centre-shot output of the CRN.

\paragraph{LGSS.}
LGSS \citep{rao2020localtoglobalapproachmultimodalmovie} adopts a three-stage local-to-global design. At clip level, a Boundary Network (BNet) compares the two shots on either side of each candidate boundary to capture local transitions. At segment level, a Bi-LSTM runs over sequences of 10 BNet outputs. At movie level, a global optimisation refines the predicted boundaries. The original model uses place, cast, action, and audio features. We build on the official implementation. The released place features are no longer available, so we regenerate them from key frames with a Places365-pretrained ResNet-50 \cite{zhou2017places}, following the original specification. The pretrained extractors for the other modalities are also unavailable, so we use the place-only variant. We keep the architecture and training configuration fixed and tune the learning rate on the validation set. LGSS's shot embedding used in \Cref{sec:fusion} is the 1024-d Bi-LSTM output (two directions of 512) that its boundary classifier reads.

\section{Multimodal Scene Segmentation}
\label{sec:fusion}
\begin{figure*}[t]
\centering
\setlength{\tabcolsep}{3pt}
\renewcommand{\arraystretch}{1.1}

\newcommand{\ssmrowlabel}[1]{%
    \adjustbox{valign=c}{%
        \rotatebox[origin=c]{90}{\small #1}%
    }%
}


\begin{tabular}{@{}c@{\hspace{2pt}}ccccc@{}}

&
\small \emph{Apocalypse Now} &
\small \emph{The Exotic Marigold Hotel} &
\small \emph{Vertigo} &
\small \emph{Twelve Monkeys} &
\small \emph{The Pianist} \\[3pt]

\ssmrowlabel{Visual} &

\adjustbox{valign=c}{\includegraphics[width=0.175\textwidth]{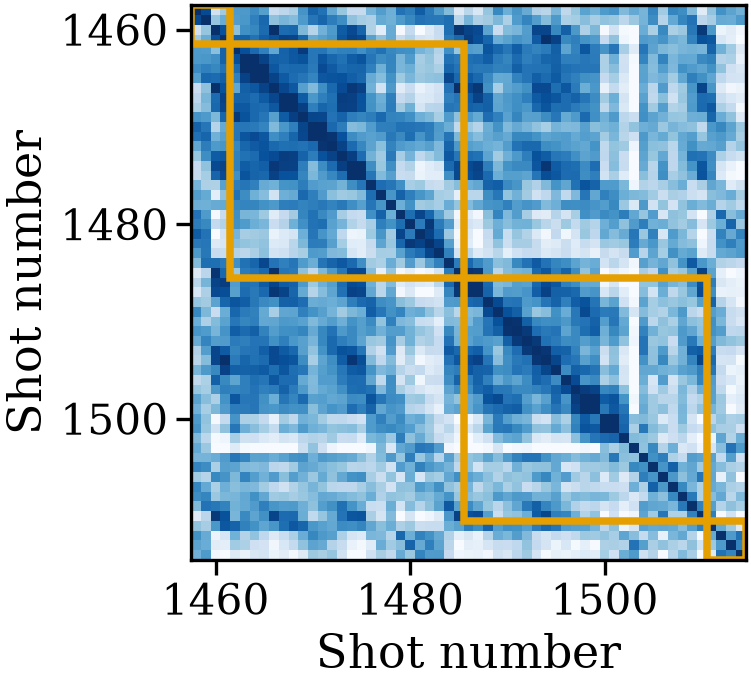}} &

\adjustbox{valign=c}{\includegraphics[width=0.175\textwidth]{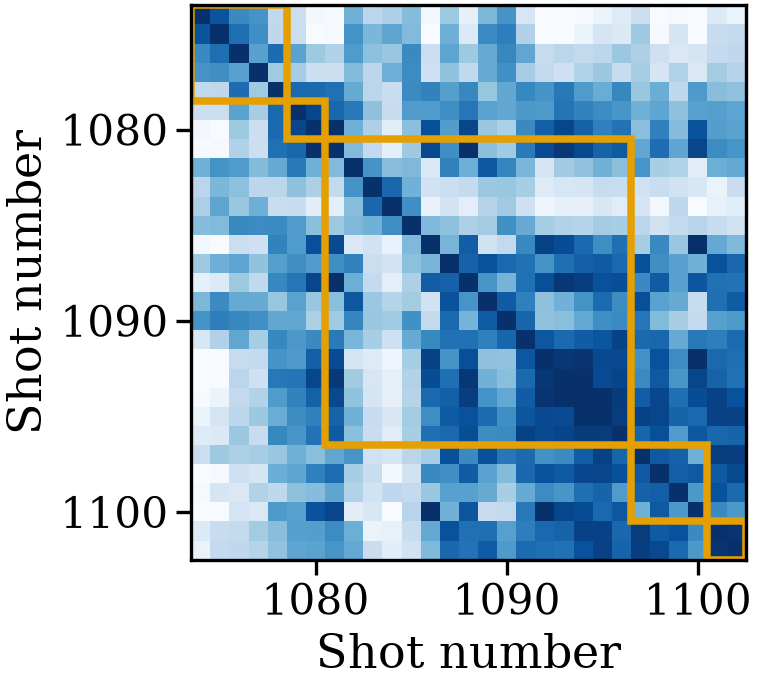}} &

\adjustbox{valign=c}{\includegraphics[width=0.175\textwidth]{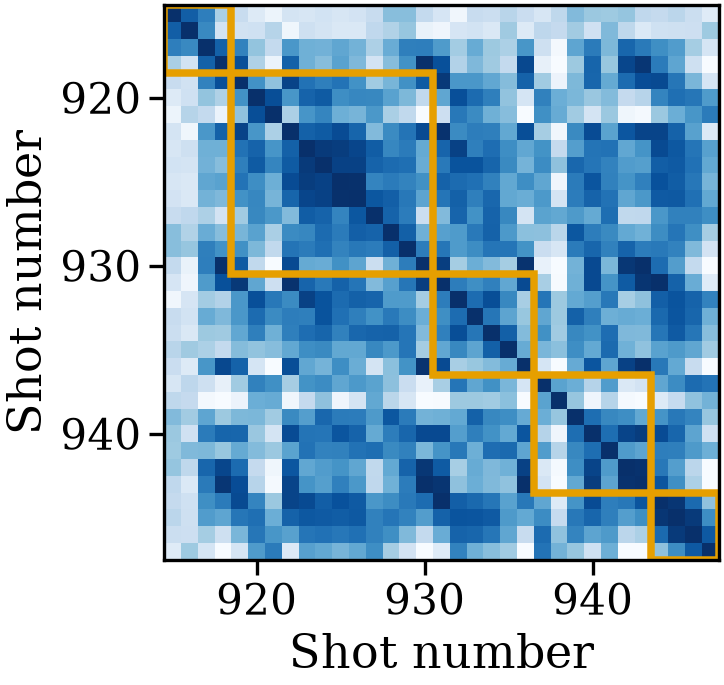}} &

\adjustbox{valign=c}{\includegraphics[width=0.175\textwidth]{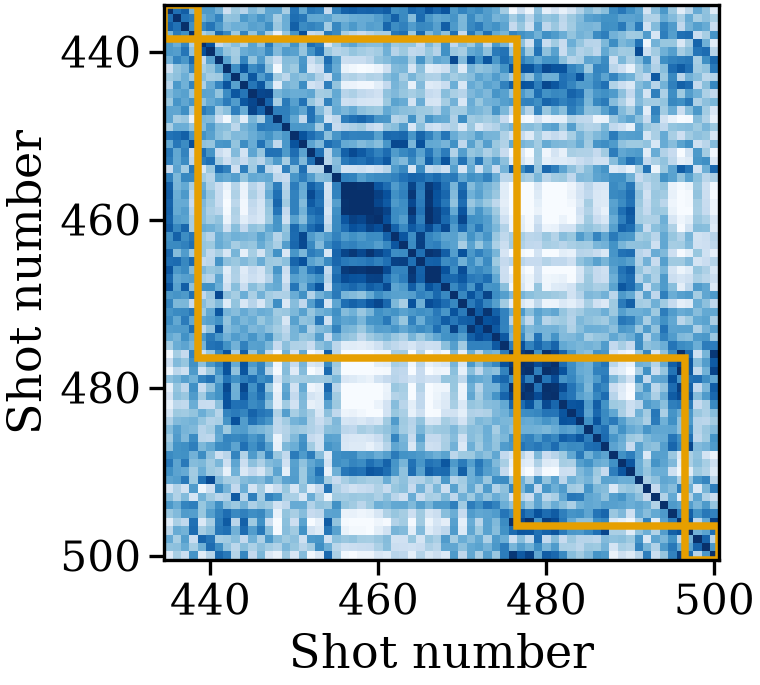}} &

\adjustbox{valign=c}{\includegraphics[width=0.175\textwidth]{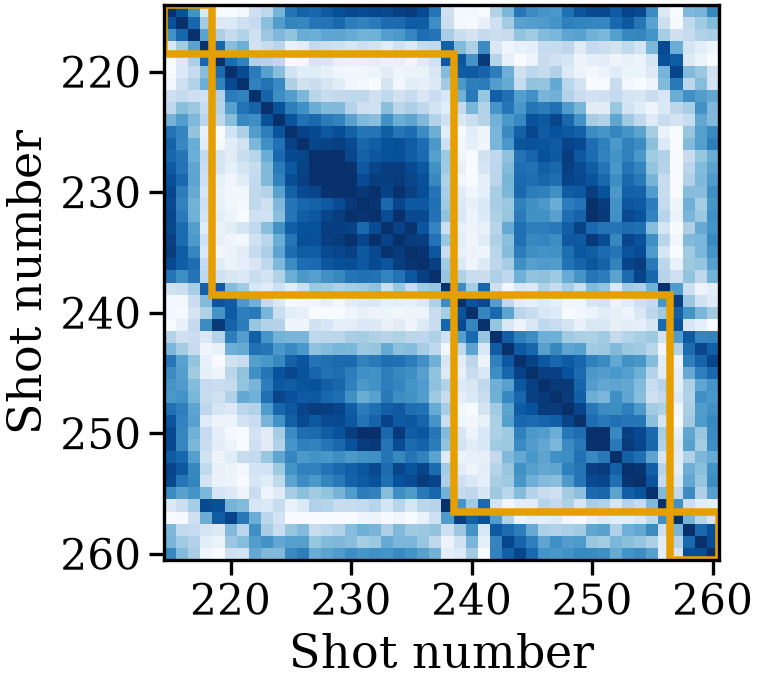}} \\[5pt]

\ssmrowlabel{Audio} &

\adjustbox{valign=c}{\includegraphics[width=0.175\textwidth]{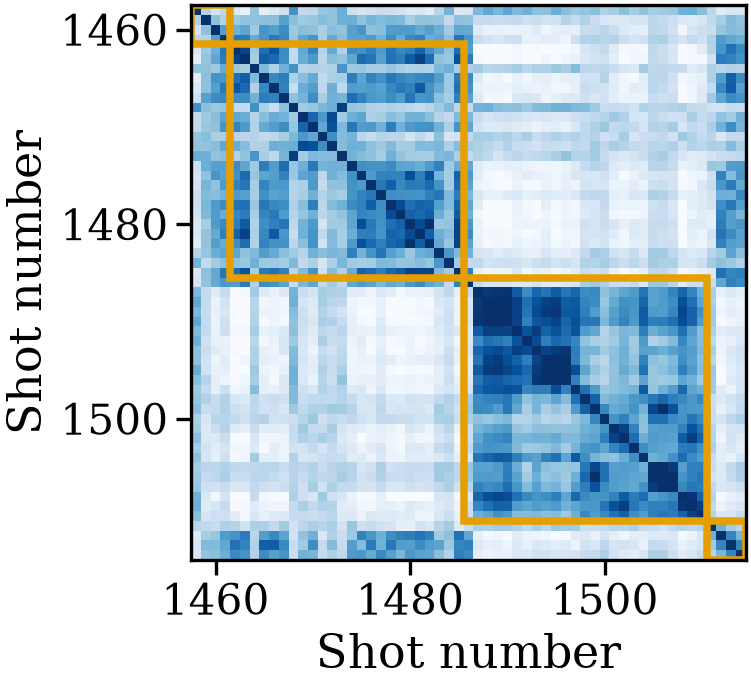}} &

\adjustbox{valign=c}{\includegraphics[width=0.175\textwidth]{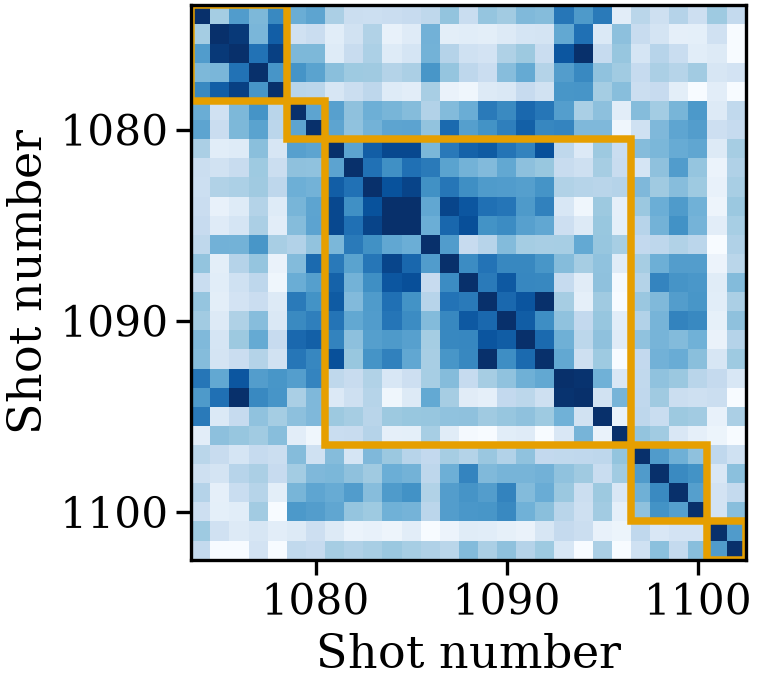}} &

\adjustbox{valign=c}{\includegraphics[width=0.175\textwidth]{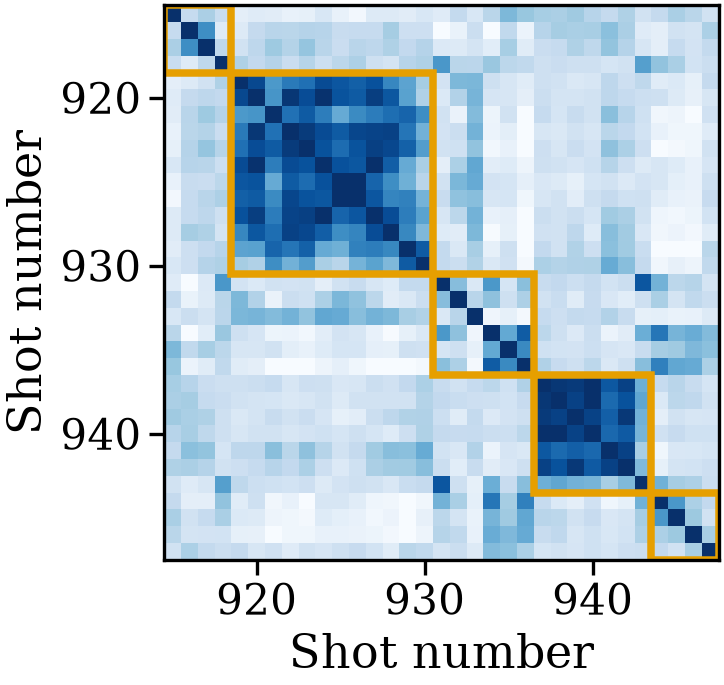}} &

\adjustbox{valign=c}{\includegraphics[width=0.175\textwidth]{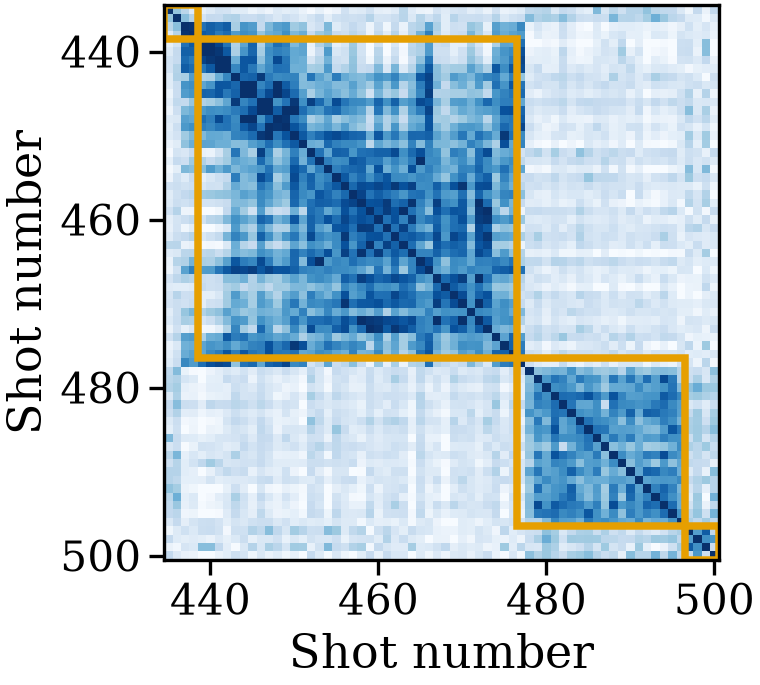}} &

\adjustbox{valign=c}{\includegraphics[width=0.175\textwidth]{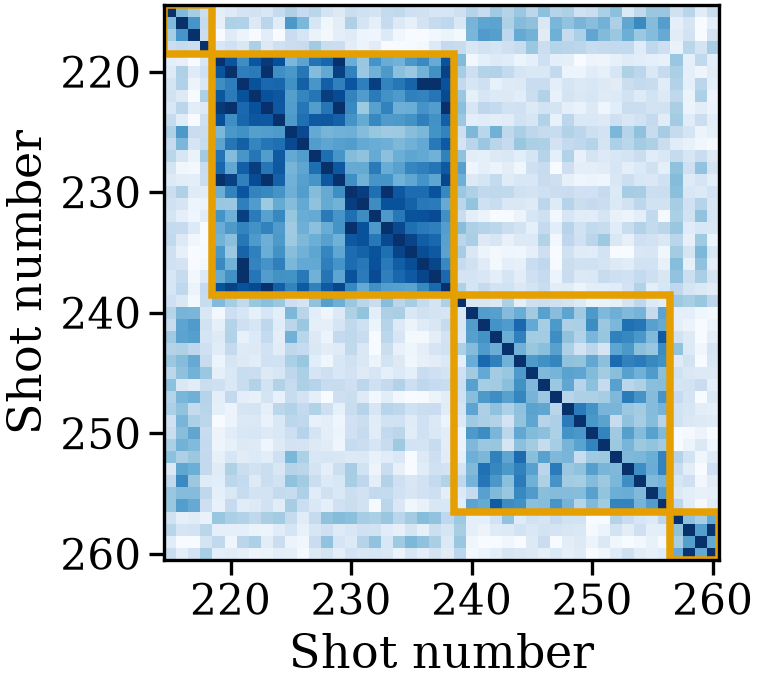}} \\

\end{tabular}

\caption{
Shot self-similarity matrices for five montage sequences,
computed using visual (BaSSL) and audio (PE-AV) embeddings.
Orange boxes indicate ground-truth montage boundaries.
Visual similarity extends both within and beyond the montage,
making its boundaries less distinguishable.
In contrast, audio similarity is more concentrated within
the montage, providing clearer boundary cues.
}
\label{fig:ssm_montage_comparison}
\end{figure*}

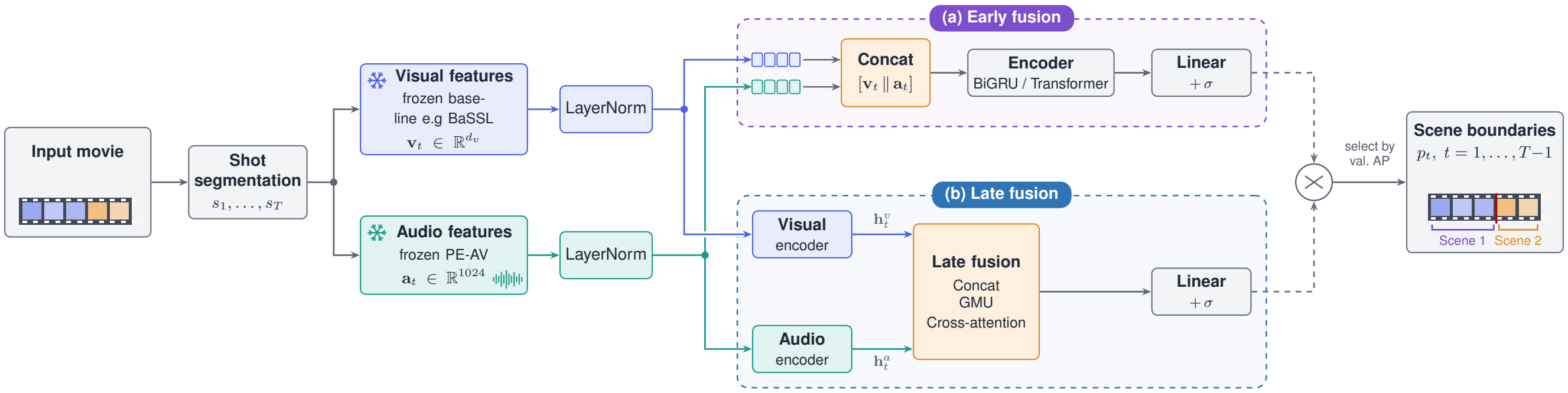
\begin{figure*}[ht]
  \centering
  \resizebox{\textwidth}{!}{%
\begin{tikzpicture}[node distance=6mm and 7mm]

\node[neu, minimum width=28mm, minimum height=21mm, text depth=12mm] (movie) {\textbf{Input movie}};
\figFilm{($(movie.south west)+(0.29,0.25)$)}{5}{visC!55,visC!35,visC!45,fusC!55,fusC!35}

\node[neu, right=of movie, minimum width=22mm, minimum height=14mm] (shots)
  {\textbf{Shot}\\\textbf{segmentation}\\[1pt]$s_1,\dots,s_T$};

\coordinate (split) at ($(shots.east)+(5mm,0)$);
\node[vis, minimum width=32mm, minimum height=15mm, anchor=west, text width=27mm]
  (vfeat) at ($(split)+(5mm,14mm)$)
  {\hspace*{4mm}\textbf{Visual features}\\[1pt]
   {\footnotesize frozen baseline e.g BaSSL}\\[2pt]$\mathbf{v}_t\in\mathbb{R}^{d_v}$};
\figSnow{($(vfeat.north west)+(0.33,-0.33)$)}{visC}

\node[aud, minimum width=32mm, minimum height=15mm, anchor=west, text width=27mm]
  (afeat) at ($(split)+(5mm,-14mm)$)
  {\hspace*{4mm}\textbf{Audio features}\\[1pt]
   {\footnotesize frozen PE-AV}\\[2pt]$\mathbf{a}_t\in\mathbb{R}^{1024}$};
\figSnow{($(afeat.north west)+(0.33,-0.33)$)}{audC}
\figWave{($(afeat.south east)+(-0.66,0.30)$)}{audC}

\node[vis, right=6mm of vfeat, minimum width=17mm] (vln) {LayerNorm};
\node[aud, right=6mm of afeat, minimum width=17mm] (aln) {LayerNorm};

\draw[nline] (movie) -- (shots);
\draw[neuC!90!black, line width=0.9pt] (shots.east) -- (split);
\node[dot=neuC!90!black] at (split) {};
\draw[nline] (split) |- (vfeat.west);
\draw[nline] (split) |- (afeat.west);
\draw[vline] (vfeat) -- (vln);
\draw[aline] (afeat) -- (aln);

\coordinate (vdot) at ($(vln.east)+(6mm,0)$);
\coordinate (adot) at ($(aln.east)+(10mm,0)$);

\coordinate (E0) at ($(vln.east|-split)+(19mm,21mm)$);
\node[fus, minimum width=17mm, minimum height=13mm, anchor=west] (cat) at ($(E0)+(17mm,0)$)
  {\textbf{Concat}\\[2pt]$[\mathbf{v}_t\,\|\,\mathbf{a}_t]$};
\figTokens{($(E0)+(0,0.12)$)}{visF}{visC}{4}
\figTokens{($(E0)+(0,-0.40)$)}{audF}{audC}{4}
\coordinate (vtok) at ($(E0)+(0,0.25)$);
\coordinate (atok) at ($(E0)+(0,-0.27)$);
\draw[neuC!90!black, line width=0.8pt, ->] ($(E0)+(0.98,0.25)$) -- ($(cat.west)+(0,0.25)$);
\draw[neuC!90!black, line width=0.8pt, ->] ($(E0)+(0.98,-0.27)$) -- ($(cat.west)+(0,-0.27)$);

\node[neu, right=of cat, minimum width=23mm] (enc) {\textbf{Encoder}\\{\footnotesize BiGRU / Transformer}};
\node[neu, right=of enc, minimum width=19mm] (lin1) {\textbf{Linear}\\{\footnotesize $+\,\sigma$}};
\draw[nline] (cat) -- (enc);
\draw[nline] (enc) -- (lin1);

\coordinate (L0) at ($(vln.east|-split)+(19mm,-21mm)$);
\node[vis, anchor=west, minimum width=19mm] (venc) at ($(L0)+(0,11mm)$)
  {\textbf{Visual}\\{\footnotesize encoder}};
\node[aud, anchor=west, minimum width=19mm] (aenc) at ($(L0)+(0,-11mm)$)
  {\textbf{Audio}\\{\footnotesize encoder}};
\node[fus, minimum width=24mm, minimum height=26mm, text width=22mm] (late)
  at ($(L0)+(43mm,0)$)
  {\textbf{Late fusion}\\[3pt]
   {\footnotesize Concat\\ GMU\\ Cross-attention}};
\node[neu, minimum width=19mm] (lin2) at (lin1 |- late) {\textbf{Linear}\\{\footnotesize $+\,\sigma$}};

\draw[vline] (venc.east) -- (venc.east -| late.west);
\draw[aline] (aenc.east) -- (aenc.east -| late.west);
\node[sub, anchor=south] at ($(venc.east)!0.5!(venc.east -| late.west)$) {$\mathbf{h}^{v}_t$};
\node[sub, anchor=north] at ($(aenc.east)!0.5!(aenc.east -| late.west)$) {$\mathbf{h}^{a}_t$};
\draw[nline] (late) -- (lin2);

\draw[visC, line width=0.9pt] (vln.east) -- (vdot);
\node[dot=visC] at (vdot) {};
\draw[vline] (vdot) |- (vtok);

\draw[audC, line width=0.9pt] (aln.east) -- (adot);
\node[dot=audC] at (adot) {};
\draw[aline] (adot) |- (atok);
\draw[aline] (adot) |- (aenc.west);
\draw[vline, preaction={draw=white, line width=3.2pt, -}] (vdot) |- (venc.west);
\node[dot=visC] at (vdot) {};

\begin{scope}[on background layer]
  \coordinate (Etop) at ($(E0)+(0,0.75)$); \coordinate (Ebot) at ($(E0)+(0,-0.75)$);
  \node[panel=earC, fit=(E0)(cat)(lin1)(Etop)(Ebot)] (Ep) {};
  \node[panel=latC, fit=(venc)(aenc)(late)(lin2)] (Lp) {};
\end{scope}
\node[pill=earC] at (Ep.north) {(a) Early fusion};
\node[pill=latC] at (Lp.north) {(b) Late fusion};

\node[circle, draw=neuC!90!black, fill=white, line width=0.8pt, minimum size=7mm,
      align=center, inner sep=0pt]
  (sel) at ($(Ep.east)!0.5!(Lp.east)+(9mm,0)$) {};
\draw[neuC!90!black, line width=0.8pt] ($(sel.center)+(-0.17,0.12)$) -- ($(sel.center)+(0.17,-0.12)$)
  ($(sel.center)+(-0.17,-0.12)$) -- ($(sel.center)+(0.17,0.12)$);
\node[sub, align=center, right=1mm of sel, anchor=south west, yshift=2mm, font=\sffamily\scriptsize]
  {select by\\val.\ AP};

\draw[dline] (lin1.east) -| (sel.north);
\draw[dline] (lin2.east) -| (sel.south);

\node[neu, right=14mm of sel, minimum width=30mm, minimum height=27mm, text depth=16mm]
  (out) {\textbf{Scene boundaries}\\[1pt]$p_t,\; t=1,\dots,T{-}1$};
\figFilm{($(out.south west)+(0.42,0.62)$)}{5}{visC!55,visC!35,visC!45,fusC!55,fusC!35}
\draw[nline] (sel) -- (out);

\coordinate (fb) at ($(out.south west)+(0.42,0.55)$);
\draw[earC, line width=0.9pt] ($(fb)+(0.08,0)$) -- ++(0,-0.1) -- ($(fb)+(1.26,-0.1)$) -- ++(0,0.1);
\draw[fusC, line width=0.9pt] ($(fb)+(1.36,0)$) -- ++(0,-0.1) -- ($(fb)+(2.10,-0.1)$) -- ++(0,0.1);
\node[font=\sffamily\scriptsize, text=earC] at ($(fb)+(0.67,-0.30)$) {Scene 1};
\node[font=\sffamily\scriptsize, text=fusC] at ($(fb)+(1.73,-0.30)$) {Scene 2};
\draw[red!70!black, line width=1.1pt] ($(fb)+(1.31,0.02)$) -- ++(0,0.58);

\end{tikzpicture}%
  }
  \caption{ \textbf{Early- and late-fusion architectures for multimodal scene segmentation.}
  Frozen visual and PE-AV audio shot features are independently normalised, then fused
  either (a) before a shared encoder or (b) after modality-specific encoders. Each encoder
  is a BiGRU or a Transformer; the encoder type and fusion variant are selected by
  validation AP.}
  \label{fig:fusion}
\end{figure*}

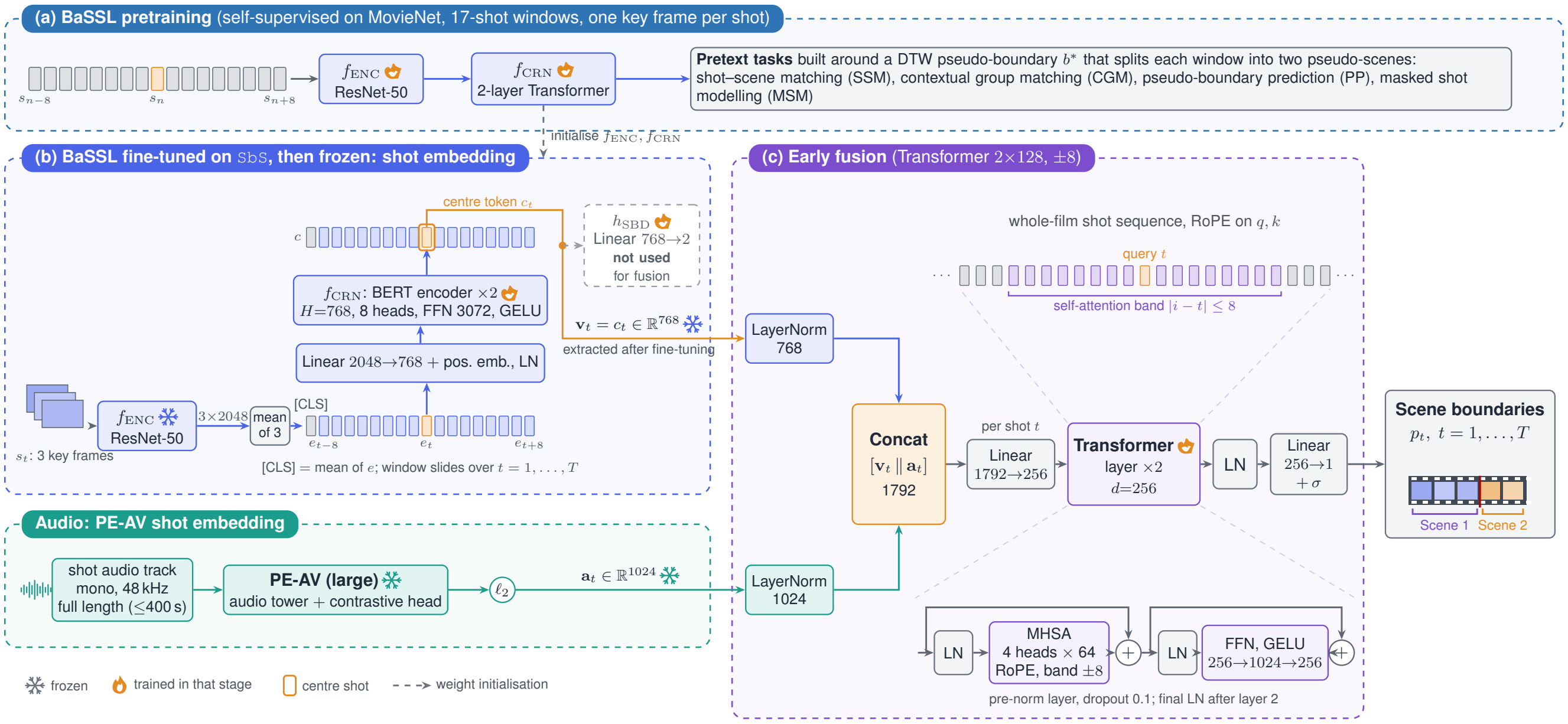
\begin{figure*}[!tp]
  \centering
  \resizebox{\textwidth}{!}{%
\begin{tikzpicture}[
  tok/.style={draw=#1, fill=#1!22, line width=0.5pt, rounded corners=0.8pt,
              minimum width=2.2mm, minimum height=4.2mm, inner sep=0pt},
  stok/.style={draw=#1, fill=#1!22, line width=0.45pt, rounded corners=0.6pt,
              minimum width=1.7mm, minimum height=3.6mm, inner sep=0pt},
  tl/.style={font=\sffamily\scriptsize, text=figtxt!80, inner sep=1pt},
  op/.style={circle, draw=neuC!90!black, fill=white, line width=0.7pt,
             inner sep=0pt, minimum size=4.6mm, font=\sffamily\small},
  ear/.style={box=earC, fill=earF, draw=earC},
  off/.style={box=neuC, fill=white, draw=neuC!70, dashed, text=figtxt!75},
  hd/.style={neu, align=left, text width=60mm, minimum height=7.5mm,
             font=\sffamily\scriptsize, inner sep=2.5pt},
]

\foreach \i in {0,...,16}{
  \ifnum\i=8 \def\tc{fusC}\else\def\tc{neuC}\fi
  \node[tok=\tc] (pa\i) at ({0.45+\i*0.28},9.35) {};
}
\node[tl, below=0.5mm of pa0] {$s_{n-8}$};
\node[tl, below=0.5mm of pa8] {$s_n$};
\node[tl, below=0.5mm of pa16] {$s_{n+8}$};

\node[vis, minimum width=19mm] (penc) at (6.6,9.35)
  {$f_{\mathrm{ENC}}$\,\icoFlame{fusC}\\{\footnotesize ResNet-50}};
\draw[nline] ($(pa16.east)+(0.08,0)$) -- (penc.west);

\node[vis, minimum width=22mm] (pcrn) at (9.75,9.35)
  {$f_{\mathrm{CRN}}$\,\icoFlame{fusC}\\{\footnotesize 2-layer Transformer}};
\draw[vline] (penc) -- (pcrn);

\node[neu, align=left, text width=148mm, font=\sffamily\footnotesize] (ptask) at (19.95,9.35)
  {\textbf{Pretext tasks} built around a DTW pseudo-boundary $b^*$ that splits each window into two pseudo-scenes:\\
   shot--scene matching (SSM), contextual group matching (CGM), pseudo-boundary prediction (PP), masked shot modelling (MSM)};
\draw[vline] (pcrn) -- (ptask);
\foreach \k/\c in {0/visC!55,1/visC!35,2/visC!45}{
  \draw[fill=\c, draw=figtxt!70, line width=0.5pt] ({0.3+\k*0.14},{3.25-\k*0.14}) rectangle ++(0.75,0.5);
}
\node[tl, anchor=north west] at (0.05,2.6) {$s_t$: 3 key frames};

\node[vis, minimum width=18mm] (benc) at (2.5,3.0)
  {$f_{\mathrm{ENC}}$\,\icoSnow{visC}\\{\footnotesize ResNet-50}};
\draw[nline] (1.45,3.0) -- (benc.west);

\node[neu, minimum height=7mm, inner sep=1.5pt, font=\sffamily\scriptsize] (bavg) at (4.75,3.0) {mean\\of 3};
\draw[vline] (benc.east) -- (bavg);
\node[tl, above=0.3mm] at ($(benc.east)!0.5!(bavg.west)$) {$3{\times}2048$};

\foreach \i in {0,...,17}{
  \ifnum\i=0 \def\tc{neuC}\else\ifnum\i=9 \def\tc{fusC}\else\def\tc{visC}\fi\fi
  \node[stok=\tc] (bi\i) at ({5.5+\i*0.235},3.0) {};
}
\draw[vline] (bavg.east) -- ($(bi0.west)+(-0.06,0)$);
\node[tl, above=0.4mm of bi0] {[CLS]};
\node[tl, below=0.4mm of bi1] {$e_{t-8}$};
\node[tl, below=0.4mm of bi9] {$e_t$};
\node[tl, below=0.4mm of bi17] {$e_{t+8}$};
\node[tl, anchor=north] at (7.5,2.38) {[CLS] $=$ mean of $e$; window slides over $t=1,\dots,T$};

\node[vis, minimum width=44mm, minimum height=7mm, font=\sffamily\footnotesize] (bemb) at (7.5,4.15)
  {Linear $2048{\to}768$ $+$ pos.\ emb., LN};
\node[vis, minimum width=44mm, minimum height=9mm, font=\sffamily\footnotesize] (bcrn) at (7.5,5.3)
  {\textbf{$f_{\mathrm{CRN}}$}: BERT encoder $\times2$\,\icoFlame{fusC}\\$H{=}768$, 8 heads, FFN 3072, GELU};
\draw[vline] ($(bi9.north)+(0,0.02)$) -- (bemb.south -| bi9);
\draw[vline] (bemb) -- (bcrn);

\foreach \i in {0,...,17}{
  \ifnum\i=0 \def\tc{neuC}\else\ifnum\i=9 \def\tc{fusC}\else\def\tc{visC}\fi\fi
  \node[stok=\tc] (bo\i) at ({5.5+\i*0.235},6.45) {};
}
\draw[vline] (bcrn.north -| bo9) -- ($(bo9.south)+(0,-0.02)$);
\draw[fusC, line width=0.9pt, rounded corners=1.5pt] ($(bo9.south west)+(-0.05,-0.05)$) rectangle ($(bo9.north east)+(0.05,0.05)$);
\node[tl, left=0.5mm of bo0] {$c$};

\coordinate (bx) at (10.1,6.95);
\coordinate (bsplit) at (10.1,6.3);
\draw[fusC, line width=0.9pt] (bo9.north) |- (bx) -- (bsplit);
\node[tl, above, text=fusC] at (8.75,6.95) {centre token $c_t$};
\node[dot=fusC] at (bsplit) {};
\node[off, text width=19mm, font=\sffamily\footnotesize] (bsbd) at (11.55,6.3)
  {$h_{\mathrm{SBD}}$\,\icoFlame{fusC}\\Linear $768{\to}2$\\{\scriptsize \textbf{not used} for fusion}};
\draw[neuC!70, line width=0.8pt, dashed, ->] (bsplit) -- (bsbd.west);


\draw[dline] (pcrn.south) -- (pcrn.south |- 0,7.9);
\node[tl, anchor=west] at ($(pcrn.south |- 0,8.3)+(0.1,0)$) {initialise $f_{\mathrm{ENC}}, f_{\mathrm{CRN}}$};

\figWave{(0.2,0.0)}{audC}
\node[aud, minimum width=21mm, font=\sffamily\footnotesize] (adec) at (2.05,0.0)
  {shot audio track\\mono, 48\,kHz\\full length ($\le$400\,s)};
\node[aud, minimum width=30mm] (apeav) at (5.95,0.0)
  {\textbf{PE-AV (large)}\,\icoSnow{audC}\\{\footnotesize audio tower $+$ contrastive head}};
\node[op, draw=audC] (al2) at (9.0,0.0) {\footnotesize$\ell_2$};
\draw[aline] (adec) -- (apeav);
\draw[aline] (apeav) -- (al2);

\figSnow{(0.45,-1.75)}{neuC}
\node[tl, anchor=west] at (0.7,-1.75) {frozen};
\figFlame{(2.0,-1.75)}{fusC}
\node[tl, anchor=west] at (2.22,-1.75) {trained in that stage};
\draw[fusC, line width=0.9pt, rounded corners=1.5pt] (5.0,-1.93) rectangle (5.22,-1.57);
\node[tl, anchor=west] at (5.3,-1.75) {centre shot};
\draw[dline] (7.0,-1.75) -- (7.7,-1.75);
\node[tl, anchor=west] at (7.75,-1.75) {weight initialisation};

\node[vis, minimum width=16mm, font=\sffamily\footnotesize] (lnv) at (14.25,4.6) {LayerNorm\\768};
\node[aud, minimum width=16mm, font=\sffamily\footnotesize] (lna) at (14.25,0.0) {LayerNorm\\1024};
\draw[draw=fusC, line width=0.9pt, ->] (bsplit) |- (lnv.west);
\draw[aline] (al2) -- (lna);
\node[tl, above=0.6mm, font=\sffamily\footnotesize, text=figtxt] at ($(al2.east)!0.5!(lna.west)$) {$\mathbf{a}_t\in\mathbb{R}^{1024}$\,\icoSnow{audC}};
\node[tl, above=0.6mm, font=\sffamily\footnotesize, text=figtxt] at (11.5,4.6) {$\mathbf{v}_t=c_t\in\mathbb{R}^{768}$\,\icoSnow{visC}};
\node[tl, below=0.6mm] at (11.5,4.6) {extracted after fine-tuning};

\node[fus, minimum width=17mm, minimum height=22mm] (cat) at (16.25,2.3)
  {\textbf{Concat}\\[2pt]$[\mathbf{v}_t\,\|\,\mathbf{a}_t]$\\[2pt]{\footnotesize 1792}};
\draw[vline] (lnv.east) -| (cat.north);
\draw[aline] (lna.east) -| (cat.south);

\node[neu, minimum width=16mm, font=\sffamily\footnotesize] (proj) at (18.3,2.3) {Linear\\$1792{\to}256$};
\node[ear, minimum width=20mm, minimum height=15mm] (tf) at (20.55,2.3)
  {\textbf{Transformer}\,\icoFlame{fusC}\\{\footnotesize layer $\times2$}\\{\footnotesize $d{=}256$}};
\node[neu, minimum width=8mm] (fln) at (22.4,2.3) {LN};
\node[neu, minimum width=14mm, font=\sffamily\footnotesize] (cls) at (23.75,2.3) {Linear\\$256{\to}1$\\$+\,\sigma$};
\draw[nline] (cat) -- (proj);
\draw[nline] (proj) -- (tf);
\draw[nline] (tf) -- (fln);
\draw[nline] (fln) -- (cls);
\node[tl, above=0.6mm of proj] {per shot $t$};

\foreach \i in {0,...,22}{
  \pgfmathtruncatemacro{\dd}{abs(\i-11)}
  \ifnum\i=11 \def\tc{fusC}\else\ifnum\dd<9 \def\tc{earC}\else\def\tc{neuC}\fi\fi
  \node[stok=\tc] (ab\i) at ({17.45+\i*0.3},5.75) {};
}
\node[tl, left=0.6mm of ab0] {$\cdots$};
\node[tl, right=0.6mm of ab22] {$\cdots$};
\node[tl, above=0.4mm of ab11, text=fusC] {query $t$};
\draw[earC, line width=0.7pt] ($(ab3.south west)+(0,-0.1)$) -- ++(0,-0.08) -- ($(ab19.south east)+(0,-0.18)$) -- ++(0,0.08);
\node[tl, text=earC, anchor=north] at ($(ab11.south)+(0,-0.22)$) {self-attention band $|i-t|\le 8$};
\node[tl, anchor=south, font=\sffamily\footnotesize] at (20.75,6.55)
  {whole-film shot sequence, RoPE on $q,k$};
\draw[earC!35, dashed, line width=0.5pt] (tf.north west) -- ($(ab0.south west)+(0,-0.05)$);
\draw[earC!35, dashed, line width=0.5pt] (tf.north east) -- ($(ab22.south east)+(0,-0.05)$);

\node[neu, minimum width=7mm, minimum height=8mm, font=\sffamily\footnotesize] (iln1) at (17.25,-1.15) {LN};
\node[ear, minimum width=21mm, minimum height=10mm, font=\sffamily\footnotesize] (imha) at (19.0,-1.15)
  {MHSA\\4 heads $\times$ 64\\RoPE, band $\pm8$};
\node[op] (iadd1) at (20.45,-1.15) {$+$};
\node[neu, minimum width=7mm, minimum height=8mm, font=\sffamily\footnotesize] (iln2) at (21.35,-1.15) {LN};
\node[ear, minimum width=18mm, minimum height=10mm, font=\sffamily\footnotesize] (iffn) at (22.95,-1.15)
  {FFN, GELU\\$256{\to}1024{\to}256$};
\node[op] (iadd2) at (24.35,-1.15) {$+$};
\coordinate (iin) at (16.6,-1.15);
\draw[nline] (iin) -- (iln1);
\draw[nline] (iln1) -- (imha);
\draw[nline] (imha) -- (iadd1);
\draw[nline] (iadd1) -- (iln2);
\draw[nline] (iln2) -- (iffn);
\draw[nline] (iffn) -- (iadd2);
\draw[nline] (16.75,-1.15) |- (19.0,-0.32) -| (iadd1.north);
\draw[nline] (20.85,-1.15) |- (22.95,-0.32) -| (iadd2.north);
\node[tl, anchor=north] at (20.55,-1.85) {pre-norm layer, dropout 0.1; final LN after layer 2};
\draw[earC!35, dashed, line width=0.5pt] (tf.south west) -- (16.55,-0.15);
\draw[earC!35, dashed, line width=0.5pt] (tf.south east) -- (24.6,-0.15);

\node[neu, minimum width=31mm, minimum height=27mm, text depth=16mm] (out) at (26.7,2.3)
  {\textbf{Scene boundaries}\\[1pt]$p_t,\; t=1,\dots,T$};
\figFilm{($(out.south west)+(0.43,0.62)$)}{5}{visC!55,visC!35,visC!45,fusC!55,fusC!35}
\draw[nline] (cls) -- (out);
\coordinate (fb) at ($(out.south west)+(0.43,0.55)$);
\draw[earC, line width=0.9pt] ($(fb)+(0.08,0)$) -- ++(0,-0.1) -- ($(fb)+(1.26,-0.1)$) -- ++(0,0.1);
\draw[fusC, line width=0.9pt] ($(fb)+(1.36,0)$) -- ++(0,-0.1) -- ($(fb)+(2.10,-0.1)$) -- ++(0,0.1);
\node[font=\sffamily\scriptsize, text=earC] at ($(fb)+(0.67,-0.30)$) {Scene 1};
\node[font=\sffamily\scriptsize, text=fusC] at ($(fb)+(1.73,-0.30)$) {Scene 2};
\draw[red!70!black, line width=1.1pt] ($(fb)+(1.31,0.02)$) -- ++(0,0.58);

\begin{scope}[on background layer]
  \draw[latC, dashed, line width=0.8pt, rounded corners=6pt, fill=latC!4] (-0.1,8.4) rectangle (28.4,10.45);
  \draw[visC, dashed, line width=0.8pt, rounded corners=6pt, fill=visC!4] (-0.1,1.75) rectangle (12.8,7.9);
  \draw[audC, dashed, line width=0.8pt, rounded corners=6pt, fill=audC!4] (-0.1,-1.05) rectangle (12.8,1.2);
  \draw[earC, dashed, line width=0.8pt, rounded corners=6pt, fill=earC!4] (13.2,-2.35) rectangle (24.75,7.9);
\end{scope}
\node[pill=latC, anchor=west] at (0.2,10.45) {(a) BaSSL pretraining \textmd{(self-supervised on MovieNet, 17-shot windows, one key frame per shot)}};
\node[pill=visC, anchor=west] at (0.2,7.9) {(b) BaSSL fine-tuned on \datasetname{}, then frozen: shot embedding};
\node[pill=audC, anchor=west] at (0.2,1.2) {Audio: PE-AV shot embedding};
\node[pill=earC, anchor=west] at (13.5,7.9) {(c) Early fusion \textmd{(Transformer $2{\times}128$, $\pm8$)}};

\end{tikzpicture}%
  }
  \caption{\textbf{BaSSL with audiovisual early fusion, as selected for \datasetname.}
  (a)~BaSSL pretrains $f_{\mathrm{ENC}}$ and $f_{\mathrm{CRN}}$ end-to-end on unlabelled MovieNet with four pretext tasks built around DTW pseudo-boundaries.
  (b)~BaSSL is fine-tuned on \datasetname{} with scene-boundary labels ($f_{\mathrm{ENC}}$ frozen; $f_{\mathrm{CRN}}$ and the boundary head $h_{\mathrm{SBD}}$ trained). After fine-tuning, the whole model is frozen and the input of $h_{\mathrm{SBD}}$, the 768-d CRN output at the centre shot, is extracted as the visual embedding $\mathbf{v}_t$. Each shot's audio is embedded with the frozen PE-AV audio tower as $\mathbf{a}_t$.
  (c)~The two embeddings are layer-normalised separately, concatenated, projected to $d{=}256$ and passed through a two-layer pre-norm Transformer over the film's shot sequence, in which each shot attends to the shots within $\pm8$ of it. A linear layer followed by a sigmoid gives the boundary probability $p_t$. Only (c) is trained at fusion time.}
  \label{fig:bassl-fusion}
\end{figure*}

\begin{figure*}[!tp]
  \centering
  \resizebox{\textwidth}{!}{%
\begin{tikzpicture}[
  tok/.style={draw=#1, fill=#1!22, line width=0.5pt, rounded corners=0.8pt,
              minimum width=2.2mm, minimum height=4.2mm, inner sep=0pt},
  stok/.style={draw=#1, fill=#1!22, line width=0.45pt, rounded corners=0.6pt,
              minimum width=1.7mm, minimum height=3.6mm, inner sep=0pt},
  tl/.style={font=\sffamily\scriptsize, text=figtxt!80, inner sep=1pt},
  op/.style={circle, draw=neuC!90!black, fill=white, line width=0.7pt,
             inner sep=0pt, minimum size=4.6mm, font=\sffamily\small},
  ear/.style={box=earC, fill=earF, draw=earC},
  off/.style={box=neuC, fill=white, draw=neuC!70, dashed, text=figtxt!75},
  slab/.style={draw=visC, fill=white, line width=0.5pt, rounded corners=1pt,
               minimum width=79mm, minimum height=3.6mm, inner sep=0pt,
               font=\sffamily\scriptsize},
  small/.style={neu, minimum height=4.6mm, inner sep=2pt, font=\sffamily\scriptsize},
]

\node[small] (psys) at (0.55,4.0) {System};
\node[small] (ptask) at (1.45,4.0) {Task};
\foreach \i in {0,...,19}{
  \ifnum\i<5 \def\tf{10}\else\ifnum\i>14 \def\tf{10}\else\def\tf{55}\fi\fi
  \node[tok=neuC, fill=neuC!\tf] (pa\i) at ({2.25+\i*0.23},4.0) {};
}
\foreach \j in {0,...,9}{
  \node[stok=fusC] (an\j) at ({7.15+\j*0.19},4.0) {};
}
\draw[fusC, line width=0.9pt, rounded corners=1.5pt] ($(an4.south west)+(-0.05,-0.05)$) rectangle ($(an4.north east)+(0.05,0.05)$);
\node[tl, below=0.5mm of pa0] {shot 1};
\node[tl, below=0.5mm of pa19] {shot 20};
\node[tl, below=0.5mm, text=fusC] at ($(an0.south)!0.5!(an9.south)$) {answers};
\draw[neuC!90!black, line width=0.7pt] ($(pa5.north west)+(0,0.1)$) -- ++(0,0.08) -- ($(pa14.north east)+(0,0.18)$) -- ++(0,-0.08);
\node[tl, anchor=south] at ($(pa9.north)!0.5!(pa10.north)+(0,0.22)$) {focus: central 10 shots};

\draw[neuC, fill=neuF, line width=0.6pt, rounded corners=3pt] (0.15,1.75) rectangle (11.55,3.05);
\draw[neuC, dashed, line width=0.6pt, ->] ($(pa9.south)+(0,-0.03)$) -- (pa9.south |- 0,3.05);
\node[tl, anchor=west, font=\sffamily\footnotesize, text=figtxt] at (0.3,2.7) {shot block $t$:};
\foreach \x in {1.95,2.45,2.95}{
  \draw[fill=visC!40, draw=figtxt!70, line width=0.5pt] (\x,2.55) rectangle ++(0.42,0.3);
  \node[fill=white, inner sep=0.3pt, font=\sffamily\tiny, anchor=north west] at (\x+0.02,2.84) {$t$};
}
\node[vis, minimum height=5mm, inner sep=2pt, font=\sffamily\footnotesize] (venc) at (5.2,2.7)
  {Vision encoder\,\icoSnow{visC}};
\draw[vline] (3.45,2.7) -- (venc.west);
\node[tl, anchor=west, font=\sffamily\scriptsize, text=figtxt] (stxt) at (0.3,2.1)
  {subtitles, actor IDs};
\node[neu, minimum height=5mm, inner sep=2pt, font=\sffamily\footnotesize] (vtok) at (5.2,2.1) {Tokenizer};
\draw[nline] ($(stxt.east)+(0.1,0)$) -- (vtok.west);

\foreach \k in {0,...,12}{
  \ifnum\k=0 \def\tc{neuC}\else\ifnum\k<7 \def\tc{visC}\else\def\tc{neuC}\fi\fi
  \node[stok=\tc] (sb\k) at ({7.4+\k*0.18},2.4) {};
}
\coordinate (smerge) at (6.95,2.4);
\draw[visC, line width=0.9pt] (venc.east) -| (smerge);
\draw[neuC!90!black, line width=0.9pt] (vtok.east) -| (smerge);
\draw[nline] (smerge) -- ($(sb0.west)+(-0.05,0)$);
\node[tl, above=0.3mm, text=visC] at ($(sb1.north)!0.5!(sb6.north)$) {3 frames};
\node[tl, below=0.3mm] at ($(sb7.south)!0.5!(sb12.south)$) {subs + actors};
\node[tl, below=0.3mm] at (sb0.south) {$\langle t\rangle$};
\node[tl, anchor=west, align=left] at ($(sb12.east)+(0.12,0)$) {one\\sequence};

\draw[visC, fill=visF, line width=0.7pt, rounded corners=3pt] (1.2,4.85) rectangle (9.5,7.9);
\node[font=\sffamily\footnotesize] at (5.35,8.3)
  {\textbf{LLM decoder}\,\icoFlame{fusC}\ {\scriptsize Qwen2.5-VL-7B, 28 layers, fine-tuned with LoRA (next-token loss)}};
\node[slab] (L1) at (5.35,5.2) {layer 1};
\node[tl] at (5.35,5.78) {$\vdots$};
\node[slab, draw=fusC, line width=1.1pt] (L20) at (5.35,6.35) {\textbf{layer 20}};
\node[tl] at (5.35,6.93) {$\vdots$};
\node[slab] (L28) at (5.35,7.5) {layer 28};
\draw[nline] (ptask.north) -- (ptask.north |- 0,4.85);
\draw[fusC, line width=0.7pt, densely dotted] ($(an4.north)+(0,0.05)$) -- (an4.north |- L28.north);
\node[dot=fusC] at (an4 |- L20) {};
\node[dot=fusC] at (an4 |- L28) {};

\node[off, text width=25mm, font=\sffamily\footnotesize] (lmh) at (11.35,7.5)
  {LM head: \texttt{Yes}/\texttt{No}\\{\scriptsize \textbf{not used} for fusion}};
\draw[neuC!70, line width=0.8pt, dashed, ->] (an4 |- L28) -- (lmh.west |- L28);

\figWave{(0.2,0.0)}{audC}
\node[aud, minimum width=21mm, font=\sffamily\footnotesize] (adec) at (2.05,0.0)
  {shot audio track\\mono, 48\,kHz\\full length ($\le$400\,s)};
\node[aud, minimum width=30mm] (apeav) at (5.95,0.0)
  {\textbf{PE-AV (large)}\,\icoSnow{audC}\\{\footnotesize audio tower $+$ contrastive head}};
\node[op, draw=audC] (al2) at (9.0,0.0) {\footnotesize$\ell_2$};
\draw[aline] (adec) -- (apeav);
\draw[aline] (apeav) -- (al2);

\figSnow{(0.45,-1.75)}{neuC}
\node[tl, anchor=west] at (0.7,-1.75) {frozen};
\figFlame{(2.0,-1.75)}{fusC}
\node[tl, anchor=west] at (2.22,-1.75) {trained in that stage};
\draw[fusC, line width=0.9pt, rounded corners=1.5pt] (5.0,-1.93) rectangle (5.22,-1.57);
\node[tl, anchor=west] at (5.3,-1.75) {answer token of shot $t$};
\draw[neuC!70, line width=0.8pt, dashed] (7.85,-1.93) rectangle (8.35,-1.57);
\node[tl, anchor=west] at (8.45,-1.75) {not used for fusion};

\node[vis, minimum width=10mm, font=\sffamily\footnotesize] (lnv) at (13.95,6.35) {LN\\3584};
\node[vis, font=\sffamily\footnotesize] (pv) at (15.6,6.35) {Linear\\$3584{\to}512$};
\node[ear, text width=30mm, font=\sffamily\footnotesize] (tfv) at (18.35,6.35)
  {\textbf{Transformer}\,\icoFlame{fusC}\\{\scriptsize 1 layer, $d{=}512$, 8 heads}\\{\scriptsize FFN 2048, $+$ final LN}};
\draw[vline] (lnv) -- (pv);
\draw[vline] (pv) -- (tfv);

\node[aud, minimum width=10mm, font=\sffamily\footnotesize] (lna) at (13.95,0.0) {LN\\1024};
\node[aud, font=\sffamily\footnotesize] (pa) at (15.6,0.0) {Linear\\$1024{\to}512$};
\node[ear, text width=30mm, font=\sffamily\footnotesize] (tfa) at (18.35,0.0)
  {\textbf{Transformer}\,\icoFlame{fusC}\\{\scriptsize 1 layer, $d{=}512$, 8 heads}\\{\scriptsize FFN 2048, $+$ final LN}};
\draw[aline] (lna) -- (pa);
\draw[aline] (pa) -- (tfa);

\draw[draw=fusC, line width=0.9pt, ->] (an4 |- L20) -- (lnv.west);
\node[tl, above=0.6mm, font=\sffamily\footnotesize, text=figtxt] at (11.2,6.35)
  {$\mathbf{v}_t=\mathbf{h}^{(20)}_t\in\mathbb{R}^{3584}$\,\icoSnow{visC}};
\node[tl, below=0.6mm, align=center] at (11.2,6.35) {answer token of $s_t$\\layer 20 (chosen on val.)};
\draw[aline] (al2) -- (lna);
\node[tl, above=0.6mm, font=\sffamily\footnotesize, text=figtxt] at ($(al2.east)!0.5!(lna.west)$)
  {$\mathbf{a}_t\in\mathbb{R}^{1024}$\,\icoSnow{audC}};

\foreach \i in {0,...,22}{
  \pgfmathtruncatemacro{\dd}{abs(\i-11)}
  \ifnum\i=11 \def\tc{fusC}\else\ifnum\dd<9 \def\tc{earC}\else\def\tc{neuC}\fi\fi
  \node[stok=\tc] (ab\i) at ({15.0+\i*0.3},8.05) {};
}
\node[tl, left=0.6mm of ab0] {$\cdots$};
\node[tl, right=0.6mm of ab22] {$\cdots$};
\node[tl, above=0.4mm of ab11, text=fusC] {query $t$};
\node[tl, anchor=east, font=\sffamily\footnotesize] at ($(ab0.west)+(-0.45,0)$) {shots};
\draw[earC, line width=0.7pt] ($(ab3.south west)+(0,-0.1)$) -- ++(0,-0.08) -- ($(ab19.south east)+(0,-0.18)$) -- ++(0,0.08);
\node[tl, text=earC, anchor=north] at ($(ab11.south)+(0,-0.22)$) {self-attention band $|i-t|\le 8$, RoPE on $q,k$ (both encoders)};
\draw[earC!35, dashed, line width=0.5pt] (tfv.north west) -- ($(ab0.south west)+(0,-0.05)$);
\draw[earC!35, dashed, line width=0.5pt] (tfv.north east) -- ($(ab22.south east)+(0,-0.05)$);

\node[vis, font=\sffamily\footnotesize] (thv) at (21.95,4.9) {$\tanh(W_v\mathbf{h}_v)$};
\node[fus, font=\sffamily\footnotesize] (gz) at (21.95,3.2) {gate\\{\scriptsize $z=\sigma(W_z[\mathbf{h}_v;\mathbf{h}_a])$}};
\node[aud, font=\sffamily\footnotesize] (tha) at (21.95,1.5) {$\tanh(W_a\mathbf{h}_a)$};
\node[op] (mv) at (23.6,4.9) {$\odot$};
\node[op] (ma) at (23.6,1.5) {$\odot$};
\node[op] (gsum) at (24.45,3.2) {$+$};

\coordinate (hv) at (20.25,6.35);
\draw[visC, line width=0.9pt] (tfv.east) -- (hv) -- (20.25,3.35);
\node[dot=visC] at (20.25,4.9) {};
\draw[vline] (20.25,4.9) -- (thv.west);
\draw[vline] (20.25,3.35) -- (gz.west |- 0,3.35);
\node[tl, above, text=visC] at ($(tfv.east)!0.5!(hv)$) {$\mathbf{h}_v$};
\coordinate (ha) at (20.5,0.0);
\draw[audC, line width=0.9pt] (tfa.east) -- (ha) -- (20.5,3.05);
\node[dot=audC] at (20.5,1.5) {};
\draw[aline] (20.5,1.5) -- (tha.west);
\draw[aline] (20.5,3.05) -- (gz.west |- 0,3.05);
\node[tl, below, text=audC] at ($(tfa.east)!0.5!(ha)$) {$\mathbf{h}_a$};

\draw[vline] (thv) -- (mv);
\draw[aline] (tha) -- (ma);
\coordinate (gj) at (23.6,3.2);
\draw[fusC, line width=0.9pt] (gz.east) -- (gj);
\node[dot=fusC] at (gj) {};
\draw[fusC, line width=0.9pt, ->] (gj) -- (mv.south);
\draw[fusC, line width=0.9pt, ->] (gj) -- (ma.north);
\node[tl, text=fusC, anchor=west] at (23.65,4.05) {$z$};
\node[tl, text=fusC, anchor=west] at (23.65,2.35) {$1{-}z$};
\draw[nline] (mv.east) -| (gsum.north);
\draw[nline] (ma.east) -| (gsum.south);

\node[neu, minimum width=13mm, font=\sffamily\footnotesize] (cls) at (25.75,3.2) {Linear\\$512{\to}1$\\$+\,\sigma$};
\draw[nline] (gsum) -- (cls);
\node[tl, above] at ($(gsum.east)!0.5!(cls.west)$) {$\mathbf{h}$};

\begin{scope}[on background layer]
  \draw[fusC, dashed, line width=0.7pt, rounded corners=5pt, fill=fusC!5] (20.75,0.95) rectangle (24.85,5.6);
\end{scope}
\node[pill=fusC, font=\sffamily\scriptsize\bfseries, anchor=west] at (20.95,5.6) {Gated Multimodal Unit};

\node[neu, minimum width=31mm, minimum height=27mm, text depth=16mm] (out) at (28.65,3.2)
  {\textbf{Scene boundaries}\\[1pt]$p_t,\; t=1,\dots,T$};
\figFilm{($(out.south west)+(0.43,0.62)$)}{5}{visC!55,visC!35,visC!45,fusC!55,fusC!35}
\draw[nline] (cls) -- (out);
\coordinate (fb) at ($(out.south west)+(0.43,0.55)$);
\draw[earC, line width=0.9pt] ($(fb)+(0.08,0)$) -- ++(0,-0.1) -- ($(fb)+(1.26,-0.1)$) -- ++(0,0.1);
\draw[fusC, line width=0.9pt] ($(fb)+(1.36,0)$) -- ++(0,-0.1) -- ($(fb)+(2.10,-0.1)$) -- ++(0,0.1);
\node[font=\sffamily\scriptsize, text=earC] at ($(fb)+(0.67,-0.30)$) {Scene 1};
\node[font=\sffamily\scriptsize, text=fusC] at ($(fb)+(1.73,-0.30)$) {Scene 2};
\draw[red!70!black, line width=1.1pt] ($(fb)+(1.31,0.02)$) -- ++(0,0.58);

\begin{scope}[on background layer]
  \draw[visC, dashed, line width=0.8pt, rounded corners=6pt, fill=visC!4] (-0.1,1.5) rectangle (12.8,9.3);
  \draw[audC, dashed, line width=0.8pt, rounded corners=6pt, fill=audC!4] (-0.1,-1.05) rectangle (12.8,1.2);
  \draw[earC, dashed, line width=0.8pt, rounded corners=6pt, fill=earC!4] (13.15,-1.05) rectangle (26.75,9.3);
\end{scope}
\node[pill=visC, anchor=west] at (0.2,9.3) {(a) SceneVLM fine-tuned on \datasetname{}, then frozen: shot embedding};
\node[pill=audC, anchor=west] at (0.2,1.2) {Audio: PE-AV shot embedding};
\node[pill=earC, anchor=west] at (13.45,9.3) {(b) Late fusion with GMU \textmd{(Transformer $1{\times}256$ per modality, $\pm8$)}};

\end{tikzpicture}%
  }
  \caption{\textbf{SceneVLM with audiovisual late fusion, as selected for \datasetname.}
  (a)~SceneVLM prompts Qwen2.5-VL-7B with a 20-shot window and answers \texttt{Yes}/\texttt{No} for each of the central 10 shots. Each shot block holds the visual tokens of three frames tagged with the shot ID, followed by the text tokens of the shot's subtitles and actor IDs. SceneVLM is fine-tuned on \datasetname{} with LoRA and then frozen. Windows slide with stride 10, so each shot falls in exactly one focus window. The visual embedding $\mathbf{v}_t$ is the 3584-d hidden state after decoder layer 20 (selected on validation from layers 8--28) at the position of shot $t$'s answer token. SceneVLM's own \texttt{Yes}/\texttt{No} prediction is not used. Each shot's audio is embedded with the frozen PE-AV audio tower as $\mathbf{a}_t$.
  (b)~Each modality is layer-normalised, projected to $d{=}512$ and encoded by its own one-layer transformer over the film's shot sequence, in which each shot attends to the shots within $\pm8$ of it. A Gated Multimodal Unit combines the two outputs with a per-shot, per-channel gate $z$, and a linear layer followed by a sigmoid gives the boundary probability $p_t$. Only (b) is trained at fusion time, with a weighted binary cross-entropy loss.}
  \label{fig:scenevlm-fusion}
\end{figure*}
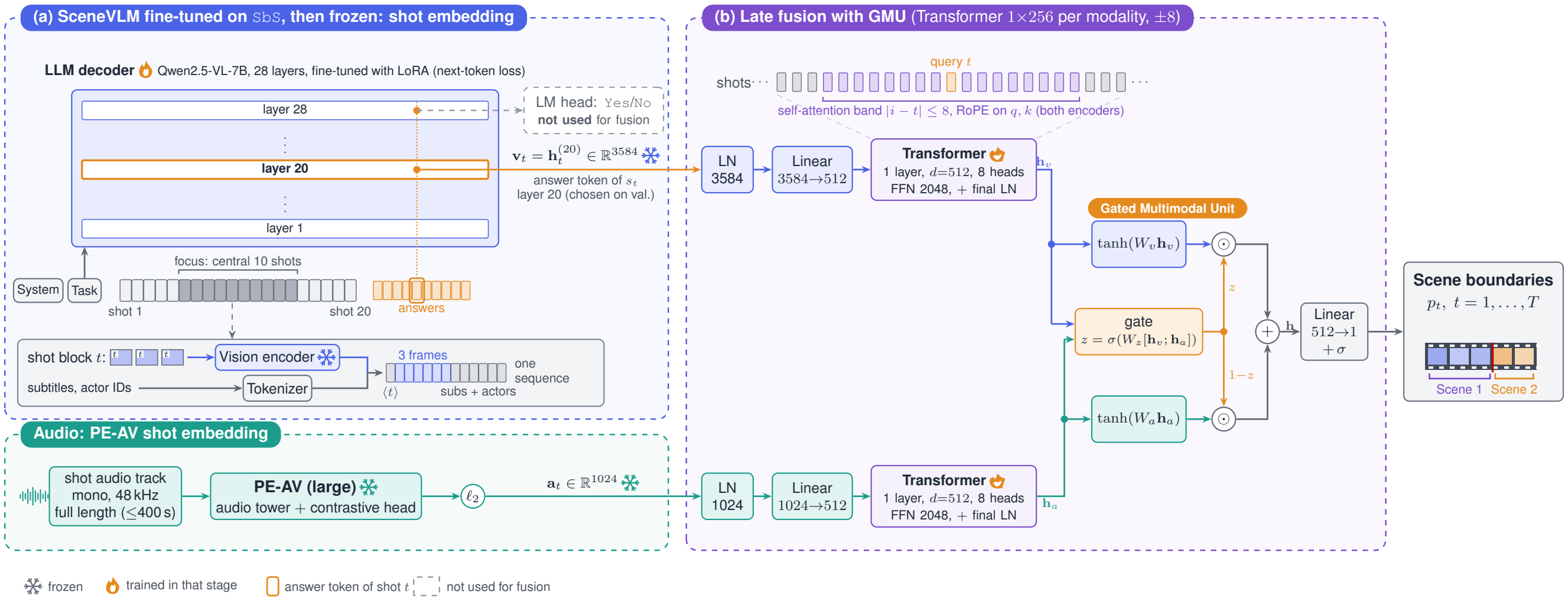

\Cref{fig:ssm_montage_comparison} gives further examples in which visual information alone is misleading and audio reveals scene continuity. Inside each montage, visual similarity between shots is fragmented and suggests several scene boundaries, while audio similarity stays concentrated and indicates a single scene. We described in the main paper how we can exploit such cues by fusing audio with BaSSL and SceneVLM. Here we give the full protocol, which we apply unchanged to the other scene segmentation methods: ShotCoL, TranS4mer, LGSS and MEGA. To isolate the contribution of audio, both modalities enter as frozen, shot-aligned embeddings, and only the fusion model is trained (\Cref{fig:fusion}, \Cref{fig:bassl-fusion}, \Cref{fig:scenevlm-fusion}).

\def\ssmdir{image/montage_fusion_examples}

\paragraph{Visual embeddings.}
For each method we use the representation that its boundary classifier reads (\Cref{app:reproduction}), extracted for every shot from that method's checkpoint trained on the same experiment. For ShotCoL and TranS4mer this is the 768-d CRN output at the centre shot. For LGSS it is the 1024-d Bi-LSTM output, and for MEGA the 2304-d concatenation of its three fused streams at the centre shot. \Cref{fig:bassl-fusion} traces the full pipeline for BaSSL, from pretraining to the extraction point of its 768-d embedding and the early-fusion configuration selected for it on \datasetname. \Cref{fig:scenevlm-fusion} does the same for SceneVLM, whose 3584-d embedding is read after decoder layer 20 at each shot's answer token and fused with audio through a Gated Multimodal Unit.

\paragraph{Audio embeddings.}
Audio is represented with the audio tower of PE-AV (large). We decode each shot's audio track to mono at 48\,kHz, PE-AV's native rate, and embed it at full length in a single forward pass, with no windowing or padding to a fixed duration. We take the 1024-d output of the audio contrastive head and $\ell_2$-normalise it. Shots longer than the model's 400\,s position range (21 of 135k shots, almost all end credits) are cropped to their first 400\,s.

\paragraph{Fusion strategies.}
Before fusion, the visual and audio embeddings of each shot pass through a separate LayerNorm per modality. Each fusion strategy is built around a temporal encoder that runs over the film's shot sequence, either a BiGRU or a Transformer (described below). We compare four strategies:
(i) \emph{early}: the normalised audio and visual embeddings are concatenated and fed to a single temporal encoder;
(ii) \emph{late}: each modality has its own temporal encoder, and the outputs $h_v, h_a \in \mathbb{R}^{d}$ are concatenated;
(iii) \emph{GMU}: the per-modality encoder outputs are combined with a gated multimodal unit, $h = z \odot \tanh(W_v h_v) + (1 - z) \odot \tanh(W_a h_a)$ with $z = \sigma(W_z [h_v; h_a])$, so the gate is computed per channel and per shot;
(iv) \emph{cross-attention}: the per-modality encoder outputs are combined by one pre-norm cross-attention block per direction (video queries attending to audio keys and values, and audio to video). Each block is followed by a feed-forward network, both sublayers have residual connections, and the outputs of the two directions are concatenated. Rotary position embeddings over the shot index let attention depend on the audio--video offset, and attention is restricted to a band of $\pm W$ shots, with $W \in \{4, 16\}$ searched.
In every case a linear layer maps the fused representation to a per-shot boundary logit. Every strategy is evaluated with both temporal encoders and compared with a \emph{video-only} control, which applies the same encoder to the visual embeddings alone and is selected by the same procedure.

\paragraph{Temporal encoders.}
We consider two alternative temporal encoders, a BiGRU and a transformer. Both output $d = 2h$ dimensions per shot, so the fusion layers and classifier are the same for either encoder. For both, we search depth $\in \{1, 2\}$ and $h \in \{128, 256\}$.

The BiGRU has $h$ hidden units per direction. In late fusion, each modality has its own BiGRU, so the classifier receives a $4h$-dimensional input.

The Transformer has width $d$, chosen per architecture based on validation set. Inputs are first linearly projected to $d$. Each layer is pre-norm, with $d/64$ attention heads, a $4d$ GELU feed-forward network, dropout 0.1, and RoPE on queries and keys. A final LayerNorm follows the last layer. We also search the attention range: the whole film, $\pm 8$ shots (the window of BaSSL's CRN), or $\pm 32$ shots. Each shot always attends to itself, and padded positions are masked. With cross-attention fusion, this range and the cross-attention band are searched jointly. The best set of fusion and encoder for each scene segmentation method is described in \Cref{tab:fusion-hparams}.

We train with AdamW (weight decay $10^{-2}$, gradient-norm clipping at 1.0) for up to 200 epochs, with early stopping on validation AP. We keep the epoch with the best validation AP. The BiGRU uses a learning rate of $10^{-3}$ and no dropout. The Transformer uses $3 \times 10^{-4}$, with linear warm-up over the first five epochs and a constant rate after that. 

\begin{table}[ht]
\centering
\small
\setlength{\tabcolsep}{4pt}
\caption{
Selected PE-AV fusion configurations for each method and
training set, chosen by validation AP on \textit{Test-Human}
averaged over three seeds.
GRU denotes BiGRU and TF denotes Transformer;
encoder configurations are given as depth $\times h$,
where $h$ is the BiGRU hidden size per direction
and Transformer width is $2h$.
Enc.\ and Cross indicate self-attention and
cross-attention ranges ($\pm$ shots), respectively;
\emph{all} denotes full-film attention and
``--'' indicates not applicable.
}
\begin{tabular}{lllcc}
\toprule
 & & & \multicolumn{2}{c}{Band ($\pm$shots)} \\
\cmidrule(lr){4-5}
Method & Fusion & Encoder & Enc. & Cross \\
\midrule
\multicolumn{5}{l}{\texttt{MN-SSeg-100}} \\
BaSSL     & cross-attn & GRU $2{\times}128$ & --  & 4  \\
ShotCoL   & cross-attn & GRU $1{\times}128$ & --  & 16 \\
TranS4mer & early      & GRU $1{\times}256$ & --  & -- \\
LGSS      & cross-attn & GRU $2{\times}256$ & --  & 4  \\
MEGA      & cross-attn & TF $2{\times}256$  & all & 4  \\
SceneVLM  & late       & TF $1{\times}256$  & 8   & -- \\
\midrule
\multicolumn{5}{l}{\texttt{\datasetname-100}} \\
BaSSL     & early      & GRU $2{\times}256$ & --  & -- \\
ShotCoL   & early      & GRU $2{\times}256$ & --  & -- \\
TranS4mer & early      & TF $2{\times}256$  & 8   & -- \\
LGSS      & GMU        & TF $2{\times}128$  & 32  & -- \\
MEGA      & early      & TF $2{\times}256$  & all & -- \\
SceneVLM  & GMU        & GRU $1{\times}256$ & --  & -- \\
\midrule
\multicolumn{5}{l}{\texttt{\datasetname}} \\
BaSSL     & early      & TF $2{\times}128$  & 8   & -- \\
ShotCoL   & GMU        & GRU $2{\times}128$ & --  & -- \\
TranS4mer & early      & TF $2{\times}256$  & 8   & -- \\
LGSS      & early      & GRU $2{\times}128$ & --  & -- \\
MEGA      & GMU        & TF $2{\times}256$  & 8   & -- \\
SceneVLM  & GMU        & TF $1{\times}256$  & 8   & -- \\
\bottomrule
\end{tabular}

\label{tab:fusion-hparams}
\end{table}

\section{Downstream Tasks}
\paragraph{Hierarchical long-video reasoning}
 Instead of the closed-source models used by the authors of HAVEN \cite{yin2026hierarchicallongvideounderstanding}, we run an open-source implementation with DeepSeek-R1-0528 \cite{deepseekai2025deepseekr1incentivizingreasoningcapability} for reasoning and Qwen3-VL-32B-Instruct \cite{qwen3technicalreport} for visual inspection. Qwen3-VL-32B-Instruct also generates the segment captions and scene-level descriptions. Despite these changes, our implementation remains competitive: on LVBench it exceeds the overall accuracy of every agentic and RAG-based baseline reported by the HAVEN authors except DVD \citep{zhang2025deepvideodiscoveryagentic}. We keep the implementation and model configuration fixed in all experiments, so that the only difference between settings is the scene segmentation.

\paragraph{Clip classification.}
This section gives additional details for the LVU \cite{lvu2021} probing experiments. We probe five scene segmentation methods trained on each label set, keeping the encoder frozen throughout, so that differences between label sets reflect the information captured by each encoder rather than task-specific fine-tuning.

\emph{Shot features.} Shots are detected with the same detector described in \Cref{sec:videoproc}. For each shot we extract the representation that the model's boundary classifier reads: the contextual relation network output for BaSSL, ShotCoL and TranS4mer (768-d), the Bi-LSTM output for LGSS, and, for SceneVLM, the final-layer hidden state at the boundary-decision token (3584-d).

\emph{Probe and tuning.} The two-hidden-layer MLP probe is tuned separately for each encoder, label set and task, because suitable settings differ widely between, for example, a 768-d CRN embedding and a 3584-d SceneVLM state. We search the learning rate, optimiser, batch size, dropout, weight decay and hidden width (256--1024) with a 40-trial Bayesian search, selecting on validation accuracy.

\emph{Evaluation.} We report test accuracy at the best validation epoch, averaged over five seeds. To prevent leakage, we remove from the validation and test splits all LVU clips drawn from the  Movienet-SSeg-100 and \datasetname\ -100 training films. 

\section{Annotation Protocol}
\label{app:annotation}

\paragraph{Instructions and procedure.}
Three annotators independently re-annotate every film in \textit{Test-Human}. Before starting, they are given the scene definition, together with examples and common mistakes (\Cref{fig:movienet_qualitative}). Each annotator labels whole films, so every decision is made with full-film temporal context. To limit fatigue, each annotator labels at most one film per day. Annotating a film takes about 10 minutes longer than its running time.

\paragraph{Reconciliation.}
We reconcile the three annotations by majority vote at each shot transition. A transition is labelled a scene boundary if at least two annotators mark it, and a non-boundary if none do. Transitions marked by exactly one annotator are labelled ambiguous ($-1$) and excluded from all evaluation metrics, ensuring that uncertain boundaries neither reward nor penalise any method. Overall, \textbf{1.7\%} of all shot transitions are labelled ambiguous, corresponding to \textbf{29\%} of transitions marked as boundaries by at least one annotator.

\section{Additional Results}

\subsection{Evaluation of Annotation Quality}
\begin{figure*}[p]
    \centering

    {\small\textit{Vertigo (1958)}}\\[-1pt]
    \includegraphics[width=0.9\linewidth]{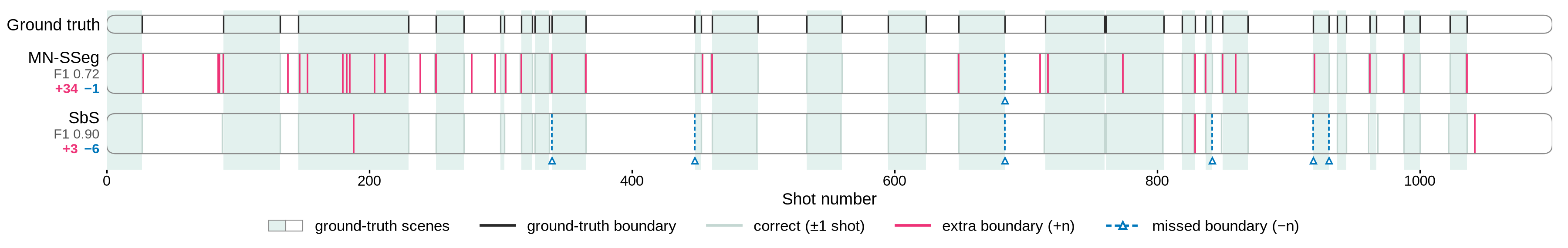}\\[4pt]
    {\small\textit{Lincoln (2012)}}\\[-1pt]
    \includegraphics[width=0.9\linewidth]{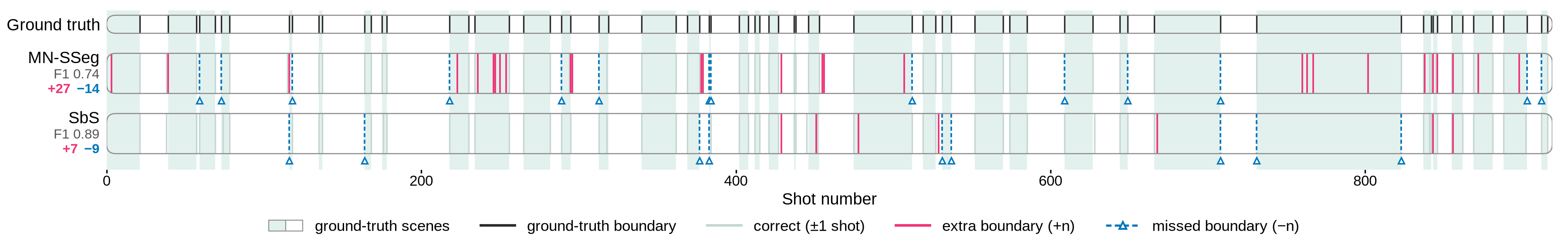}\\[4pt]
    {\small\textit{L.A. Confidential (1997)}}\\[-1pt]
    \includegraphics[width=0.9\linewidth]{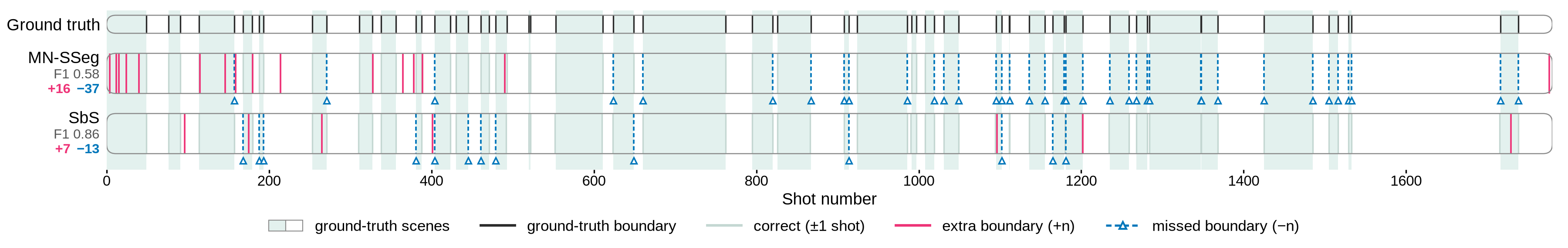}\\[4pt]
    {\small\textit{Mr. Brooks (2007)}}\\[-1pt]
    \includegraphics[width=0.9\linewidth]{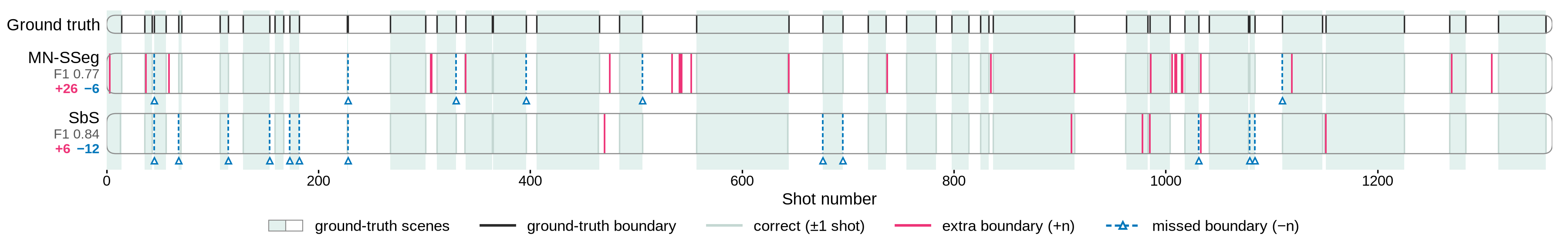}\\[4pt]
    {\small\textit{The Best Exotic Marigold Hotel (2011)}}\\[-1pt]
    \includegraphics[width=0.9\linewidth]{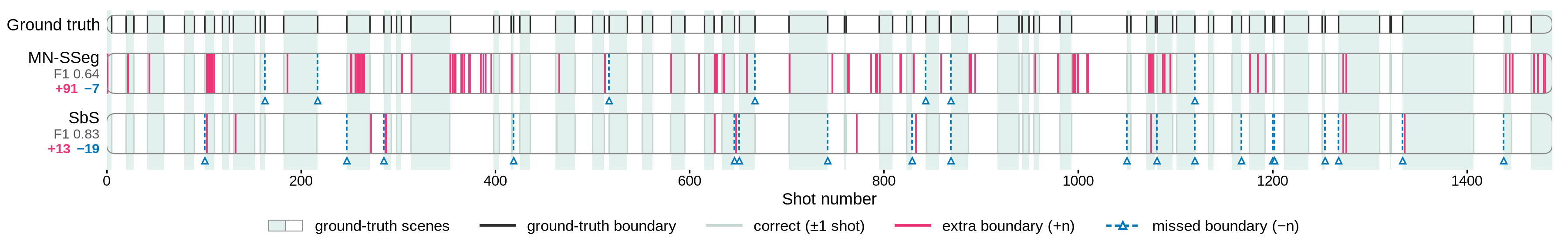}\\[4pt]
    {\small\textit{Pretty Woman (1990)}}\\[-1pt]
    \includegraphics[width=0.9\linewidth]{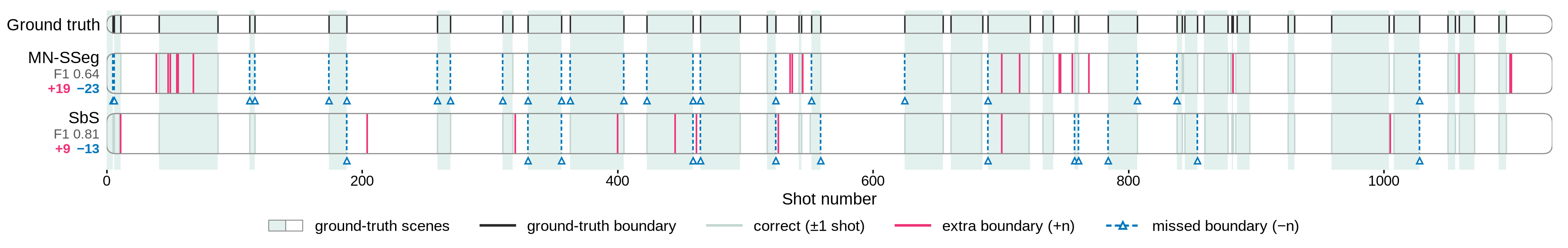}\\[4pt]
    {\small\textit{Apocalypse Now (1979)}}\\[-1pt]
    \includegraphics[width=0.9\linewidth]{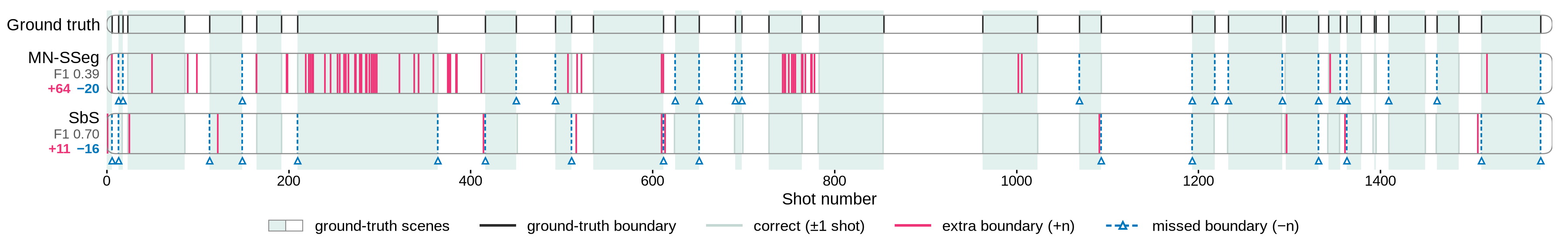}\\[4pt]

\caption{\textbf{Comparison of MovieNet-SSeg and \datasetname\ scene annotations against \textit{Test-Human} across seven films.}
\datasetname\ aligns better with human annotations across all films, achieving higher $F_1$ scores and fewer extra boundaries. MovieNet-SSeg also misses many boundaries in films such as \textit{L.A. Confidential} and \textit{Pretty Woman}. Shaded blocks represent \textit{Test-Human} scenes, with black lines marking their boundaries, solid pink lines indicating extra boundaries, and dashed blue lines indicating missed boundaries.}

    \label{fig:scene_strips_more}
\end{figure*}

\Cref{fig:scene_strips_more} compares \datasetname\ and MovieNet-SSeg annotations with \textit{Test-Human} on seven further films. In all seven, MovieNet-SSeg contains more spurious boundaries than \datasetname and typically split a single scene into several short segments.

\subsection{Script-to-Shot Alignment: Evaluation Details}
\label{app:alignment_validation}

\paragraph{Evaluation protocol.}
We evaluate on 49 of the 50 Script-to-Shot \cite{cho2026scripttoshot} films, excluding \textit{tt0065724}, whose script--shot mappings are missing. We use the screenplay units provided by the benchmark rather than our own parser, so that the results measure alignment alone, independent of screenplay parsing. Baseline results in \Cref{tab:benchmarkalignment} are taken from \citet{cho2026scripttoshot} and were computed on all 50 films; for Qwen3-VL+BM25 we report their result with fusion weight $\alpha = 0.7$.

\paragraph{Metric validation.}
The official evaluation code is not available, so we reimplement mSIoU, BndF1, IoU-d and IoU-nd. To validate our implementation, we re-run the BM25+Drop-DTW baseline on our 49-film set (\Cref{tab:benchmarkalignment}). Our implementation reproduces the published mSIoU almost exactly (0.398 vs.\ 0.399). The other metrics differ slightly: BndF1 and IoU-nd are about 0.02 lower, and IoU-d is 0.01 higher. We attribute these gaps to the excluded film and to details of the original metric implementation that are not specified. These gaps are an order of magnitude smaller than the margins between our methods and the baselines in \Cref{tab:benchmarkalignment}.

\begin{table}[ht]
\centering
\caption{\textbf{Evaluation of alignment between video and script on Script-to-Shot benchmark. Our multimodal script--video alignment sets a new state of the art on Script-to-Shot~\citep{cho2026scripttoshot}.} IoU-d and IoU-nd are scene IoU for scenes with and without dialogue. $^\dagger$Results reported by \citet{cho2026scripttoshot}. The middle row re-runs BM25+Drop-DTW with our reimplemented metrics on our 49-film set, to validate the metrics.}
\label{tab:benchmarkalignment}
\vspace{-3pt}
\setlength{\tabcolsep}{2.5pt}
\small
\begin{tabular}{lcccc}
\toprule
Method &  mSIoU & BndF1 & IoU-d & IoU-nd \\
\midrule
BM25+Drop-DTW$^\dagger$  & 0.399 & 0.543 & 0.505 & 0.190 \\
Qwen3-VL+BM25$^\dagger$ & 0.599 & 0.690 & 0.654 & 0.496 \\
\midrule
BM25+Drop-DTW (reproduced) & 0.398 & 0.520 & 0.515 & 0.170 \\
\midrule
Ours (GPT-5.5)           & 0.656 & 0.788 & 0.728 & 0.512 \\
Ours (Astra)             & \textbf{0.697} & \textbf{0.810} & \textbf{0.754} & \textbf{0.584} \\
\bottomrule
\end{tabular}
\vspace{-4pt}
\end{table}

\subsection{Evaluation of Scene Segmentation Methods}

We complement the average precision (AP) results in the main paper with two further metrics for the same scene segmentation methods in \Cref{tab:baseline_endsceneapp}. First, we report boundary $F_1$ with a one-shot tolerance, at two decision thresholds: a fixed threshold of 0.5, as in the original papers, and a threshold tuned on the validation set. Second, we report mean intersection over union (mIoU) between predicted and ground-truth scenes. $F_1$ measures how accurately individual boundaries are detected, whereas mIoU measures scene-level overlap, so a boundary displaced by a few shots can still give a largely correct segmentation.

\begin{table}[ht]
\centering
\caption{\textbf{Scene segmentation results on \textit{Test-Human} with best results for almost every
method, metric and setting under \datasetname\  supervision.} Each pair reports mIoU/$F_1$ against
the reconciled reference, in percentages.
Superscript $0.5$ denotes a fixed decision threshold of 0.5,
and $*$ a threshold selected on the validation set.
AP is threshold-independent.
The better of each pair of training sets is highlighted.
(a)~Matched-film setting: the same 100 films and splits,
trained with MovieNet-SSeg or \datasetname\ annotations.
(b)~Full-dataset setting: the complete MovieNet-SSeg and
\datasetname\ datasets, which differ in film content and scale.}
\label{tab:baseline_endsceneapp}

\small
\setlength{\tabcolsep}{3pt}
\renewcommand{\arraystretch}{1.08}

\begin{tabular}{llccc}
\toprule
\textbf{Method} & \textbf{Train}
& $\mathrm{mIoU}^{0.5}/F_1^{0.5}$
& $\mathrm{mIoU}^{*}/F_1^{*}$
& \textbf{AP} \\
\midrule
\multicolumn{5}{l}{\textbf{(a) Matched-film setting: 100 identical films}} \\
\midrule
\multirow{2}{*}{BaSSL}
& MN-SSeg-100 & 45.2/40.2 & 55.7/55.8 & 58.2 \\
& \datasetname-100
  & \textcolor{best}{49.6/45.9}
  & \textcolor{best}{60.6/62.7}
  & \textcolor{best}{62.6} \\
\midrule
\multirow{2}{*}{ShotCoL}
& MN-SSeg-100 & 34.5/26.8 & 47.8/47.2 & 37.8 \\
& \datasetname-100
  & \textcolor{best}{37.4/31.4}
  & \textcolor{best}{48.5/47.7}
  & \textcolor{best}{38.4} \\
\midrule
\multirow{2}{*}{TranS4mer}
& MN-SSeg-100 & 43.3/38.8 & 52.9/54.2 & 51.9 \\
& \datasetname-100
  & \textcolor{best}{45.1/41.2}
  & \textcolor{best}{57.3/59.2}
  & \textcolor{best}{55.9} \\
\midrule
\multirow{2}{*}{MEGA}
& MN-SSeg-100 & 38.2/31.8
  & 49.3/\textcolor{best}{49.6}
  & \textcolor{best}{36.3} \\
& \datasetname-100
  & \textcolor{best}{39.6/34.2}
  & \textcolor{best}{49.4}/48.2
  & 35.4 \\
\midrule
\multirow{2}{*}{LGSS}
& MN-SSeg-100 & 39.9/33.8 & 46.1/43.9 & 32.0 \\
& \datasetname-100
  & \textcolor{best}{49.4/47.8}
  & \textcolor{best}{51.9/51.7}
  & \textcolor{best}{43.2} \\
\midrule
\multirow{2}{*}{SceneVLM}
& MN-SSeg-100 & 58.0/60.5 & 58.0/60.5 & 55.1 \\
& \datasetname-100
  & \textcolor{best}{68.1/71.8}
  & \textcolor{best}{67.7/71.7}
  & \textcolor{best}{64.4} \\
\midrule
\multicolumn{5}{l}{\textbf{(b) Full-dataset setting}} \\
\midrule
\multirow{2}{*}{BaSSL}
& MN-SSeg & 47.0/41.8 & 55.5/55.2 & 59.7\\
& \datasetname
  & \textcolor{best}{49.4/45.8}
  & \textcolor{best}{64.5/67.8}
  & \textcolor{best}{65.9} \\
\midrule
\multirow{2}{*}{ShotCoL}
& MN-SSeg & 40.6/34.0 & 53.1/52.9 & 49.3 \\
& \datasetname
  & \textcolor{best}{44.4/39.5}
  & \textcolor{best}{60.2/62.8}
  & \textcolor{best}{57.8} \\
\midrule
\multirow{2}{*}{TranS4mer}
& MN-SSeg & 44.5/39.7 & 55.0/55.1 & 57.4 \\
& \datasetname
  & \textcolor{best}{47.2/44.3}
  & \textcolor{best}{61.7/64.1}
  & \textcolor{best}{61.9} \\
\midrule
\multirow{2}{*}{MEGA}
& MN-SSeg & 44.8/40.0 & 52.3/52.6 & 48.8 \\
& \datasetname
  & \textcolor{best}{46.1/41.9}
  & \textcolor{best}{59.4/62.2}
  & \textcolor{best}{55.7} \\
\midrule
\multirow{2}{*}{LGSS}
& MN-SSeg & 37.0/29.9 & 48.7/47.6 & 37.6 \\
& \datasetname
  & \textcolor{best}{49.1/46.8}
  & \textcolor{best}{54.4/55.9}
  & \textcolor{best}{50.4} \\
\midrule
\multirow{2}{*}{SceneVLM}
& MN-SSeg & 58.8/60.4 & 57.3/58.1 & 49.4 \\
& \datasetname
  & \textcolor{best}{68.1/71.6}
  & \textcolor{best}{69.2/73.4}
  & \textcolor{best}{65.2} \\
\bottomrule
\end{tabular}
\end{table}

\datasetname\ supervision gives the best $F_1$, mIoU and AP for every method in the full-dataset setting, at both thresholds.

\subsection{Generalisability to Other Datasets and Domains}
\label{app:moviechat}

We evaluate zero-shot transfer of the scene segmentation methods, all trained on films, to MovieChat-SSeg \cite{cho2026video}, which also covers TV shows and documentaries. \Cref{tab:moviechat_transfer_scenevlm} breaks down the results for SceneVLM by content type, and \Cref{tab:moviechat_transfer_all} gives pooled results for the other methods. For SceneVLM, training on \datasetname-100 gives the best results in every domain. The gain over MN-SSeg-100 is largest on documentaries (+7.4 mIoU and +6.8 $F_1$), the domain furthest from the training films.

\begin{table}[ht]
\centering
\small
\setlength{\tabcolsep}{3pt}
\renewcommand{\arraystretch}{1.05}
\caption{\textbf{Zero-shot transfer of SceneVLM to MovieChat-SSeg, pooled and per content type (Movie: 531 videos, TV: 252, Documentary: 217)}. mIoU and $F_1$ (\%)  at the decision threshold selected on the source validation set, with no target-domain fine-tuning. Highlighted values are the best per column.}
\label{tab:moviechat_transfer_scenevlm}
\resizebox{\linewidth}{!}{%
\begin{tabular}{@{}l ccc ccc ccc ccc@{}}
\toprule
& \multicolumn{3}{c}{\textbf{All}} & \multicolumn{3}{c}{\textbf{Movie}}
& \multicolumn{3}{c}{\textbf{TV}} & \multicolumn{3}{c}{\textbf{Documentary}} \\
\cmidrule(lr){2-4}\cmidrule(lr){5-7}\cmidrule(lr){8-10}\cmidrule(l){11-13}
\textbf{Train} & mIoU & $F_1$ & AP & mIoU & $F_1$ & AP & mIoU & $F_1$ & AP & mIoU & $F_1$ & AP \\
\midrule
MN-SSeg          & 56.5 & 54.1 & 39.1 & 57.0 & 56.1 & 42.7 & 61.5 & 59.0 & 44.5 & 49.9 & 41.8 & 24.0 \\
MN-SSeg-100      & 56.9 & 55.1 & 49.7 & 56.9 & 56.2 & 51.1 & 60.9 & 59.3 & 56.0 & 51.6 & 45.1 & 33.8 \\
\datasetname-100 & \textcolor{best}{61.0} & \textcolor{best}{57.3} & \textcolor{best}{51.8}
                 & \textcolor{best}{59.9} & \textcolor{best}{56.4} & \textcolor{best}{53.5}
                 & \textcolor{best}{66.2} & \textcolor{best}{63.2} & \textcolor{best}{58.4}
                 & \textcolor{best}{59.0} & \textcolor{best}{51.9} & \textcolor{best}{38.0} \\


\bottomrule
\end{tabular}}
\end{table}

\begin{table}[ht]
\centering
\small
\setlength{\tabcolsep}{3pt}
\renewcommand{\arraystretch}{1.05}
\caption{\textbf{Zero-shot transfer of five scene segmentation methods on MovieChat-SSeg with training on \datasetname\ yielding better generalisation.} Each cell reports mIoU/$F_1$ (\%) and without target-domain fine-tuning. Both training sets contain the same 100 films with different annotations; highlighted values are the better of the two. Training on \datasetname-100 gives a higher $F_1$ for all five methods, and a higher mIoU for four of the five.}
\label{tab:moviechat_transfer_all}
\resizebox{\linewidth}{!}{%
\begin{tabular}{@{}lccccc@{}}
\toprule
\textbf{Train} & \textbf{BaSSL} & \textbf{ShotCoL} & \textbf{TranS4mer} & \textbf{MEGA} & \textbf{LGSS} \\
\midrule
MN-SSeg-100      & 47.8/42.0 & 39.4/32.2 & 34.4/27.8 & \textcolor{best}{37.3}/29.8 & 40.5/33.4 \\
\datasetname-100 & \textcolor{best}{53.0}/\textcolor{best}{51.1}
                 & \textcolor{best}{42.5}/\textcolor{best}{38.3}
                 & \textcolor{best}{40.0}/\textcolor{best}{35.7}
                 & 36.1/\textcolor{best}{30.3}
                 & \textcolor{best}{46.8}/\textcolor{best}{42.6} \\
\bottomrule
\end{tabular}}
\end{table}

\subsection{Multimodal Scene Segmentation Results}
\label{app:audio_results}

\Cref{tab:audio_fusion} complements the AP results in the main paper with segment-level mIoU$^*$ and
boundary-level $F_1^*$, both evaluated at thresholds
tuned on validation. Adding audio improves all three
metrics for BaSSL, ShotCoL, TranS4mer, and LGSS across
all training settings.
For example, on \datasetname-100, TranS4mer's
mIoU$^*$ increases from 57.3 to 63.9 and
$F_1^*$ from 59.2 to 67.0.
SceneVLM shows a different pattern: audio improves
AP by 1.7--4.1 points, while mIoU$^*$ and $F_1^*$
remain within approximately one point of the
original model.

\begin{table}[ht]
\centering
\scriptsize
\setlength{\tabcolsep}{3pt}
\caption{\textbf{Evaluation of scene segmentation methods with and without PE-AV audio on \textit{Test-Human} with best results with audio.} Audio improves all three metrics for four of the five methods in every training setting, and AP for all five. R: original model; V+A: video with audio. Each cell reports mIoU$^*$/$F_1^*$/AP (\%), where $^*$ denotes a threshold tuned for $F_1$ on validation. Highlighted values are the better of R and V+A for each metric.}
\label{tab:audio_fusion}
\resizebox{\columnwidth}{!}{%
\begin{tabular}{llccc}
\toprule
Model & Input & MN-SSeg-100 & \datasetname-100
& \datasetname \\
\midrule
\multirow{2}{*}{BaSSL}
 & R
 & 55.7/55.8/58.2
 & 60.6/62.7/62.5
 & 64.5/67.8/65.9 \\
 & +A
 & \textcolor{best}{58.9/60.4/61.7}
 & \textcolor{best}{65.0/68.8/67.2}
 & \textcolor{best}{68.1/72.0/70.5} \\
\midrule
\multirow{2}{*}{ShotCoL}
 & R
 & 47.8/47.2/37.8
 & 48.5/47.7/38.4
 & 60.2/62.8/57.8 \\
 & +A
 & \textcolor{best}{51.1/51.5/44.2}
 & \textcolor{best}{55.4/56.7/48.6}
 & \textcolor{best}{63.4/67.4/61.2} \\
\midrule
\multirow{2}{*}{TranS4mer}
 & R
 & 52.9/54.2/51.9
 & 57.3/59.2/55.9
 & 61.7/64.1/61.9 \\
 & +A
 & \textcolor{best}{61.0/64.2/61.6}
 & \textcolor{best}{63.9/67.0/63.9}
 & \textcolor{best}{67.2/70.7/70.3} \\
\midrule
\multirow{2}{*}{LGSS}
 & R
 & 46.0/43.9/32.0
 & 51.9/51.7/43.2
 & 54.4/55.9/50.4 \\
 & +A
 & \textcolor{best}{51.1/52.0/42.6}
 & \textcolor{best}{58.2/60.3/54.7}
 & \textcolor{best}{62.2/65.5/60.5} \\
\midrule
\multirow{2}{*}{SceneVLM}
 & R
 & 58.0/\textcolor{best}{60.5}/55.1
 & \textcolor{best}{67.7}/\textcolor{best}{71.7}/64.4
 & \textcolor{best}{69.2}/\textcolor{best}{73.4}/65.2 \\
 & +A
 & \textcolor{best}{58.4}/60.0/\textcolor{best}{59.2}
 & 67.3/71.4/\textcolor{best}{66.1}
 & 68.3/72.4/\textcolor{best}{66.9} \\
\bottomrule
\end{tabular}}
\end{table}

\subsection{Audio Ablation}
\label{app:audio_ablation}

The audio-enhanced models (+A) differ from their
original counterparts (R) in two respects: they
incorporate audio and replace the original boundary
classifier with a trained fusion head.
To isolate the contribution of audio,
\Cref{tab:peav_music_ablation} compares R with
a matched visual-only control (V), which applies
the same head to the frozen visual embeddings,
and two audio variants on \datasetname-100.
The replacement head alone improves BaSSL,
TranS4mer, and LGSS, has mixed effects on ShotCoL,
and slightly reduces SceneVLM's mIoU$^*$ and $F_1^*$.
Adding audio to this matched control improves all
three metrics for every method, confirming that
the gains are not solely due to the replacement
classifier. Both the separated music stem and
full soundtrack improve performance, with the
full soundtrack performing best for BaSSL,
ShotCoL, and LGSS, while music-only audio
slightly outperforms it for TranS4mer.
For SceneVLM, the full soundtrack achieves the
highest AP, although the original model which already includes the spoken dialogues retains
higher mIoU$^*$ and $F_1^*$.

\begin{table}[ht]
\centering
\scriptsize
\setlength{\tabcolsep}{3pt}
\renewcommand{\arraystretch}{1.05}
\caption{\textbf{Ablation of the fusion head and audio source on \textit{Test-Human}, with \datasetname-100 supervision.} Columns add one component at a time: R is the original model; V replaces its boundary classifier with our fusion head on frozen shot embeddings (visual only except for SceneVLM); +A$_{\mathrm{music}}$ and +A$_{\mathrm{mix}}$ add PE-AV embeddings of the separated music stem or the full soundtrack. Either audio source improves over V for every method and metric, with the full soundtrack generally best. Fusion is selected by validation AP (mean over 3 seeds). Each cell reports mIoU$^*$/$F_1^*$/AP (\%), where $^*$ denotes a threshold tuned for $F_1$ on validation. Highlighted values are the best per method and metric.}
\label{tab:peav_music_ablation}
\resizebox{\columnwidth}{!}{%
\begin{tabular}{lcccc}
\toprule
Model & R & V & +A$_{\mathrm{music}}$ & +A \\
\midrule
BaSSL
 & 60.6/62.7/62.5
 & 61.8/64.5/62.6
 & 64.9/68.6/65.9
 & \textcolor{best}{65.0/68.8/67.2} \\
\midrule
ShotCoL
 & 48.5/47.7/38.4
 & 48.3/46.9/39.0
 & 54.7/56.1/45.3
 & \textcolor{best}{55.4/56.7/48.6} \\
\midrule
TranS4mer
 & 57.3/59.2/55.9
 & 60.9/63.1/59.7
 & \textcolor{best}{64.8/67.5/64.1}
 & 63.9/67.0/63.9 \\
\midrule
LGSS
 & 51.9/51.7/43.2
 & 53.6/54.2/47.5
 & 55.8/57.9/52.6
 & \textcolor{best}{58.2/60.3/54.7} \\
\midrule
SceneVLM
 & \textcolor{best}{67.7}/\textcolor{best}{71.7}/64.4
 & 66.8/71.0/64.5
 & 67.3/71.2/65.5
 & 67.3/71.4/\textcolor{best}{66.1} \\
\bottomrule
\end{tabular}}
\end{table}

\subsection{Results on the \datasetname\ Test Set}
\label{app:es_test}

\begin{table*}[ht]
\centering
\scriptsize
\setlength{\tabcolsep}{2.5pt}
\renewcommand{\arraystretch}{1.15}
\caption{\textbf{Evaluation of scene segmentation methods on the 75-film \datasetname\ test set with supervision and audio trends similar to those observed on \textit{Test-Human}} (a)~Effect of supervision: training on the same 100 films with MN-SSeg-100 or \datasetname-100 annotations. (b)~Effect of audio: full-dataset \datasetname\ training without and with PE-AV full-soundtrack fusion (+A). The trends match those on \textit{Test-Human}. All values are in \%. mIoU$^*$ and $F_1^*$ use a threshold tuned for $F_1$ on validation; AP is threshold-independent. Highlighted values are the better result within each comparison.}
\label{tab:peav_es75}
\resizebox{\textwidth}{!}{%
\begin{tabular}{l*{6}{ccc}}
\toprule
& \multicolumn{3}{c}{BaSSL}
& \multicolumn{3}{c}{ShotCoL}
& \multicolumn{3}{c}{TranS4mer}
& \multicolumn{3}{c}{MEGA}
& \multicolumn{3}{c}{LGSS}
& \multicolumn{3}{c}{SceneVLM} \\
\cmidrule(lr){2-4}\cmidrule(lr){5-7}\cmidrule(lr){8-10}
\cmidrule(lr){11-13}\cmidrule(lr){14-16}\cmidrule(lr){17-19}
Training
& mIoU$^*$ & $F_1^*$ & AP
& mIoU$^*$ & $F_1^*$ & AP
& mIoU$^*$ & $F_1^*$ & AP
& mIoU$^*$ & $F_1^*$ & AP
& mIoU$^*$ & $F_1^*$ & AP
& mIoU$^*$ & $F_1^*$ & AP \\
\midrule
\multicolumn{19}{l}{\textbf{(a) Effect of supervision: 100 matched training films}} \\
\midrule
MN-SSeg-100
& 51.2 & 49.4 & 44.8
& 44.7 & 42.8 & 31.2
& 49.2 & 47.7 & 39.8
& 47.0 & \textcolor{best}{45.5} & \textcolor{best}{33.3}
& 44.8 & 42.9 & 29.6
& 55.6 & 55.7 & 47.5 \\
\datasetname-100
& \textcolor{best}{55.2} & \textcolor{best}{54.8} & \textcolor{best}{47.8}
& \textcolor{best}{45.5} & \textcolor{best}{43.1} & \textcolor{best}{33.1}
& \textcolor{best}{52.9} & \textcolor{best}{52.4} & \textcolor{best}{43.4}
& \textcolor{best}{47.3} & 45.1 & 32.5
& \textcolor{best}{49.4} & \textcolor{best}{48.0} & \textcolor{best}{37.9}
& \textcolor{best}{63.7} & \textcolor{best}{65.0} & \textcolor{best}{58.5} \\
\midrule
\multicolumn{19}{l}{\textbf{(b) Effect of audio: full-dataset training}} \\
\midrule
\datasetname
& 59.4 & 59.3 & 52.0
& 56.3 & 56.1 & 47.0
& 57.6 & 57.6 & 49.3
& 57.3 & 57.6 & 48.9
& 52.4 & 51.5 & 44.5
& \textcolor{best}{66.9} & \textcolor{best}{67.8} & 61.8 \\
\datasetname\ (+A)
& \textcolor{best}{62.8} & \textcolor{best}{63.1} & \textcolor{best}{57.6}
& \textcolor{best}{59.6} & \textcolor{best}{60.2} & \textcolor{best}{51.3}
& \textcolor{best}{62.9} & \textcolor{best}{63.5} & \textcolor{best}{57.3}
& \textcolor{best}{59.7} & \textcolor{best}{60.1} & \textcolor{best}{52.8}
& \textcolor{best}{59.6} & \textcolor{best}{60.2} & \textcolor{best}{54.3}
& 65.9 & 67.0 & \textcolor{best}{62.8} \\
\bottomrule
\end{tabular}%
}
\end{table*}

The results on the 75-film \datasetname\ test set (\Cref{tab:peav_es75}) corroborate those on the independently annotated \textit{Test-Human} (\Cref{tab:baseline_endsceneapp,tab:audio_fusion}). Training on \datasetname-100 instead of MN-SSeg-100 improves AP for the same five methods on both test sets, with MEGA again the exception. Audio fusion improves all three metrics for every method except SceneVLM, which again gains only in AP. Under full-dataset \datasetname\ supervision, SceneVLM, BaSSL and TranS4mer are the three strongest methods on both test sets, under all three metrics, with and without audio. Their order varies slightly: SceneVLM ranks first in mIoU$^*$ and $F_1^*$ throughout, while in AP it ranks first on the 75-film test set but behind BaSSL and TranS4mer on \textit{Test-Human}.

Absolute scores, particularly AP, are lower on the 75-film test set. This partly reflects the exclusion of ambiguous ($-1$) boundaries from \textit{Test-Human}, which removes the hardest cases from its evaluation. We find no sign that the 75-film test set favours models trained with \datasetname\ supervision, although it is annotated automatically in the same way as the \datasetname\ training data: the gains from \datasetname\ supervision are, if anything, slightly smaller on this test set than on \textit{Test-Human}.

\subsection{Results of Downstream Tasks}
\subsubsection{Clip Classification}
\label{sec:lvu}

We evaluate the transferability of scene segmentation representations on four LVU classification tasks: scene location, way of speaking, writer, and genre. 
These tasks probe different aspects of the learned representations. Location and way of speaking relate directly to cues used in scene segmentation, while writer and genre classification assess whether the representations also capture broader narrative and stylistic characteristics. Our goal is not to establish state-of-the-art performance on LVU, but to assess whether training with \datasetname\ yields more transferable representations than MovieNet-SSeg supervision. Each result is compared with two controls: a constant predictor, and the same protocol applied to random features. Together they show how much of a score the protocol achieves without any learned representation; results that do not beat both are marked ``--'' in \Cref{tab:lvu}.

\Cref{tab:lvu} reports the full results. Training with \datasetname\ improves writer classification for all five methods, with gains of up to 9.0 percentage points for BaSSL and 8.2 points for SceneVLM. Improvements also extend to other tasks: SceneVLM improves across all four, while LGSS gains 17.7 points in scene location classification. Overall, these results suggest that \datasetname\ supervision improves the transferability of scene segmentation representations, particularly for higher-level stylistic attributes, without explicitly optimizing for these downstream tasks.

\begin{table}[ht]
\centering
\small
\setlength{\tabcolsep}{3pt}
\renewcommand{\arraystretch}{1.05}
\caption{\textbf{Evaluation of learned shot representations on semantic LVU tasks.} Representations learned with \datasetname-100 supervision outperform those learned with MN-SSeg-100 in most cases, with the largest gains for SceneVLM. All tasks report top-1 accuracy (\%). Highlighted values are the better of the two training sets for each method and task; ties are not highlighted. ``--'' marks results that do not outperform both control baselines.}
\label{tab:lvu}
\begin{tabular}{llcccc}
\toprule
\textbf{Method} & \textbf{Train} & \textbf{Location} & \textbf{Speaker} & \textbf{Writer} & \textbf{Genre} \\
\midrule
\multirow{2}{*}{BaSSL}
 & MN-SSeg-100      & 39.2 & -- & 14.6 & \textcolor{best}{46.5} \\
 & \datasetname-100 & 39.2 & -- & \textcolor{best}{23.6} & 44.9 \\
\midrule
\multirow{2}{*}{ShotCoL}
 & MN-SSeg-100      & 43.0 & 32.6 & 18.5 & 43.3 \\
 & \datasetname-100 & 43.0 & \textcolor{best}{33.1} & \textcolor{best}{22.9} & \textcolor{best}{46.0} \\
\midrule
\multirow{2}{*}{TranS4mer}
 & MN-SSeg-100      & \textcolor{best}{44.3} & 36.0 & 22.3 & 47.4 \\
 & \datasetname-100 & 41.8 & \textcolor{best}{36.5} & \textcolor{best}{28.0} & \textcolor{best}{47.6} \\
\midrule
\multirow{2}{*}{LGSS}
 & MN-SSeg-100      & 32.9 & \textcolor{best}{31.5} & 21.0 & \textcolor{best}{48.7} \\
 & \datasetname-100 & \textcolor{best}{50.6} & 30.9 & \textcolor{best}{21.7} & 47.8 \\
\midrule
\multirow{2}{*}{SceneVLM}
 & MN-SSeg-100      & 35.4 & 37.1 & 35.7 & 52.4 \\
 & \datasetname-100 & \textcolor{best}{46.8} & \textcolor{best}{41.6} & \textcolor{best}{43.9} & \textcolor{best}{55.8} \\
\bottomrule
\end{tabular}
\end{table}

\subsubsection{Computational Film Analysis}
\label{app:film_analysis}
\begin{figure}[ht]
    \centering
    \includegraphics[width=\columnwidth]{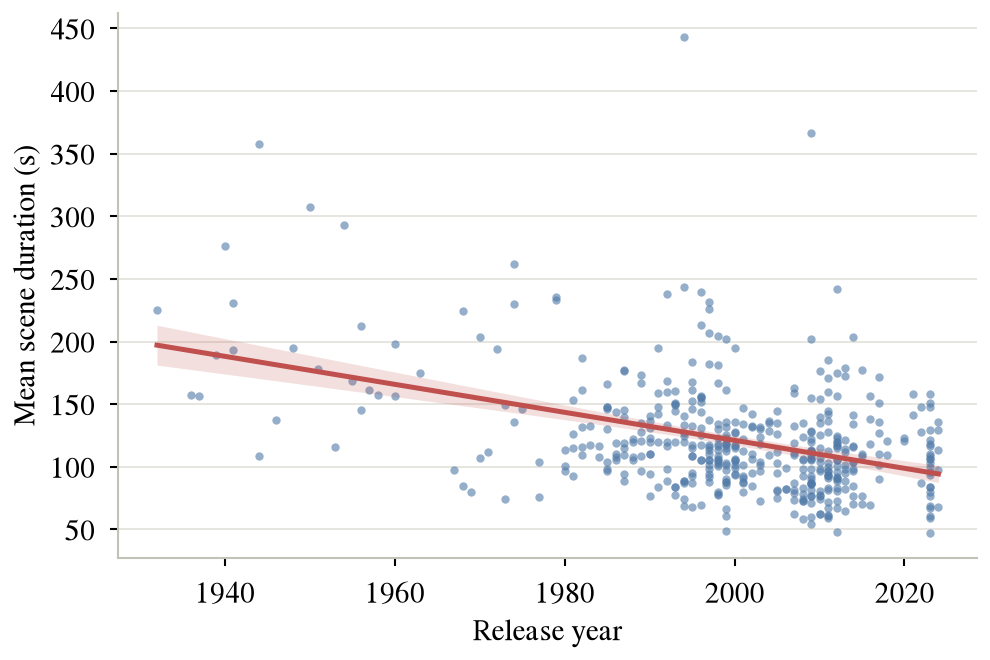}
    \caption{\textbf{Historical trends in scene duration.} Mean scene duration per film in \datasetname\ against release year. Each point is one film; the red line is a linear fit, with its 95\% confidence band shaded. Mean scene duration decreases over time, suggesting a shift towards shorter narrative scenes.}
    \label{fig:scene_duration_trend}
\end{figure}
Scene annotations at the scale of \datasetname\ make it possible to study film structure quantitatively. As an example, \Cref{fig:scene_duration_trend} plots the mean scene duration of each film against its release year. Mean scene duration falls from roughly 200\,s for films from the 1930s to roughly 100\,s for recent films, suggesting that narrative scenes have become shorter over time, in line with the well-documented decrease in shot length in film studies. Although films before 1980 are sparse, the decrease does not depend on them: it is also visible among the densely sampled films released after 1980.

\clearpage

{
    \small
    \bibliographystyle{ieeenat_fullname}
    \bibliography{main}
}


\end{document}